\documentclass[10pt,twocolumn,letterpaper]{article}
\PassOptionsToPackage{table,xcdraw}{xcolor}
\usepackage{genesispi}
\usepackage{graphicx}
\usepackage{amsmath,amssymb}
\usepackage{booktabs,multirow,tabularx,makecell,array,colortbl,pifont}
\usepackage{subcaption}
\usepackage{xspace}
\usepackage{placeins}
\usepackage{etoc}
\usepackage{float}

\usepackage{amsmath,amsfonts,bm}

\def\eqref#1{equation~\ref{#1}}

\def\1{\bm{1}}

\DeclareMathAlphabet{\mathsfit}{\encodingdefault}{\sfdefault}{m}{sl}
\SetMathAlphabet{\mathsfit}{bold}{\encodingdefault}{\sfdefault}{bx}{n}

\newcommand{\best}[1]{\textbf{#1}}
\newcommand{\snd}[1]{\underline{#1}}
\definecolor{gpblue}{HTML}{2F5F98}
\definecolor{gppurple}{HTML}{6A4FA3}
\definecolor{gppink}{HTML}{B23A64}
\definecolor{gpgray}{HTML}{5A5A5A}
\definecolor{famgrd}{HTML}{2F6DB5}
\definecolor{famqa}{HTML}{D2691E}
\definecolor{famego}{HTML}{2E8B57}
\definecolor{famnav}{HTML}{6A4FA3}
\definecolor{gporange}{HTML}{D2691E}
\definecolor{gphead}{HTML}{EAE1F5}
\definecolor{gpgroup}{HTML}{F8F5FC}
\definecolor{gpours}{HTML}{EDE3F8}
\newcommand{\caphead}[2]{\textcolor{#1}{\textbf{#2}}}

\newcommand{\oursrow}{\rowcolor{gpours}}
\newcommand{\grouphead}[1]{\textcolor{gpblue}{\textit{#1}}}
\newcommand{\ours}[1]{\textbf{#1}}

\usepackage{microtype}

\newif\ifshownotes
\shownotesfalse
\AtBeginEnvironment{table}{\arrayrulecolor{gpaccent!80!black}}
\AtBeginEnvironment{table*}{\arrayrulecolor{gpaccent!80!black}}

\usepackage[breaklinks,colorlinks,allcolors=gplink]{hyperref}
\title{\textcolor{gpaccent}{GenesisPi}: Bidirectional Attention and Multi-Teacher\\
Distillation for Embodied Spatial Reasoning}
\author{%
\begin{minipage}{\linewidth}
\centering
\fontsize{9.2}{12}\selectfont\rmfamily\bfseries\color{gptext}
Fan Yang\textsuperscript{1,3,*,\textdaggerdbl}\quad
Yipu Wang\textsuperscript{2,3,4,*,\textdaggerdbl}\quad
Han Wang\textsuperscript{4,*,\textdaggerdbl}\quad
Shurong Zheng\textsuperscript{1,3,4,*,\textdaggerdbl}\quad
Zhaowen Li\textsuperscript{3,*}\\[3pt]
Yidong Ma\textsuperscript{6}\quad
Jiang Shao\textsuperscript{5}\quad
Hao Wu\textsuperscript{6}\quad
Chaoyang Zhao\textsuperscript{1,3,\textdagger}\quad
Ming Tang\textsuperscript{1,3}\\[3pt]
Feng-Long Xie\textsuperscript{6}\quad
Xu Tang\textsuperscript{6}\quad
Feilong Chen\textsuperscript{3,6,\textdagger}\quad
Xiaolong Zheng\textsuperscript{2,3,4}\quad
Jinqiao Wang\textsuperscript{1,3,4,\textdagger}\\[8pt]
\fontsize{8.2}{10.8}\selectfont\rmfamily\mdseries\color{gptext}
\textsuperscript{1}Foundation Model Research Center, Institute of Automation, Chinese Academy of Sciences, China\\[3pt]
\textsuperscript{2}State Key Laboratory of Multimodal Artificial Intelligence Systems, Institute of Automation, Chinese Academy of Sciences\\[3pt]
\mbox{\textsuperscript{3}Institute of Automation, Chinese Academy of Sciences, China}\quad
\mbox{\textsuperscript{4}University of Chinese Academy of Sciences, China}\\[3pt]
\mbox{\textsuperscript{5}Northwestern Polytechnical University, China}\qquad
\mbox{\textsuperscript{6}Xiaohongshu Inc., China}
\end{minipage}%
}
\hypersetup{
  pdftitle={GenesisPi: Bidirectional Attention and Multi-Teacher Distillation for Embodied Spatial Reasoning},
  pdfauthor={Fan Yang, Yipu Wang, Han Wang, Shurong Zheng, Zhaowen Li, Yidong Ma, Jiang Shao, Hao Wu, Chaoyang Zhao, Ming Tang, Feng-Long Xie, Xu Tang, Feilong Chen, Xiaolong Zheng, Jinqiao Wang}
}

\begin{document}
\maketitle
\etocdepthtag.toc{mtmain}
\section{Introduction}
\label{sec:introduction}

Large vision-language models (LVLMs) are increasingly used for embodied spatial reasoning, from localization to navigation and planning (Fig.~\ref{fig:teaser}, left and right). Their responses interleave language with visual grounding primitives such as keypoints, 2D and 3D boxes, and trajectories (Fig.~\ref{fig:teaser}, top center). Autoregressive LVLMs emit these primitives as ordinary token sequences, one coordinate at a time. This has two consequences. Each coordinate is committed before the model has formed representations for the rest of its primitive, so the first corner of a box is fixed before the box has been modeled as a whole, and the number of sequential decoding steps grows with primitive length, from four for a 2D box to nine for a 3D box and \(2N\) for a trajectory of \(N\) waypoints.

Recent methods address both issues by treating a primitive as a block. LocateAnything~\citep{locany} decodes box coordinates in parallel, GroundAnything~\citep{groundanything} denoises them blockwise, and VFlash~\citep{vflash} drafts complete primitives with a lightweight head. All of them obtain intra-primitive interaction by editing the attention mask, which presumes that every layer exposes an attention matrix. Current foundation models no longer satisfy this assumption. Hybrid backbones interleave linear-attention layers with full attention~\citep{jamba,minimax01,qwen35,kimi_linear}; Qwen3.5, on which GenesisPi is built, places three Gated DeltaNet layers before every full-attention layer, and a linear-attention layer stores the past in a recurrent state that has no mask to edit. On such a backbone, mask editing makes a quarter of the layers bidirectional within each primitive and leaves the remaining three quarters causal. This raises the question we study: \textbf{\textit{how can each coordinate access its complete primitive inside a recurrent state, while generation between primitives and language remains causal?}}

We answer this question with Primitive Bidirectional Attention (PBA). In full-attention layers, PBA lets the coordinate positions of a primitive attend to each other through the mask. In Gated DeltaNet layers~\citep{gateddeltanet}, the target is for each coordinate position to read the state at the end of its primitive, which already contains every coordinate of that primitive. Because the query is not part of the state recurrence and the per-head gates are scalars, this readout can be rewritten exactly as a read of the current causal state with a transformed query, plus a correction from the writes that follow within the primitive. PBA adds no parameters and runs on the unmodified kernel. Building on PBA, adaptive parallel decoding inserts mask tokens for all coordinates of a primitive, lets these positions form joint representations over the complete primitive, predicts them in a single forward pass, and replays the selected coordinates causally before generation continues. In our experiments, PBA is \(2.9\times\) faster than autoregressive coordinate decoding and also more accurate, and its linear-attention component adds accuracy beyond what mask editing alone provides (Sec.~\ref{sec:ablation}).

A second challenge arises when one model must serve grounding, spatial question answering, egocentric interaction, and navigation. These tasks share localization knowledge but differ in output formats and rewards, so optimizing them jointly under a single reinforcement learning objective can mix conflicting signals. We instead train one GRPO~\citep{shao2024deepseekmath} teacher per task family and merge them into a single student with Spatial Multi-Teacher On-Policy Distillation (Spatial MOPD), which extends on-policy distillation~\citep{agarwal2024gkd} in two stages. A forward-KL warm-up first transfers localization knowledge from the grounding teacher, and on-policy reverse-KL distillation then routes each student rollout to the teacher of its task family. Starting from the same supervised checkpoint, Spatial MOPD outperforms both mixed-task GRPO and direct multi-teacher distillation (Sec.~\ref{sec:ablation}). Together, PBA and Spatial MOPD yield one model that covers all task families in Fig.~\ref{fig:teaser}.

Our contributions are as follows:

\begin{itemize}
 \item We show that mask-based intra-primitive bidirectionality reaches only the full-attention layers of hybrid backbones, and introduce PBA, which adds an exact, parameter-free primitive-end readout for Gated DeltaNet layers. Together with adaptive parallel decoding, PBA predicts each primitive in one parallel step.

 \item We propose Spatial MOPD, a two-stage multi-teacher on-policy distillation recipe that first transfers shared localization knowledge from a grounding teacher and then integrates task-specialized teachers on student rollouts.

 \item We present GenesisPi in 4B, 9B, and 27B variants and evaluate them on grounding, spatial reasoning, egocentric interaction, and navigation benchmarks. GenesisPi-27B averages 79.0 across ten spatial understanding and reasoning benchmarks, 6.1 points above GPT 6 Astra~\citep{gpt6astra}.
\end{itemize}

\setcounter{dbltopnumber}{1}
\begin{figure*}[t]
\centering
\includegraphics[width=\textwidth]{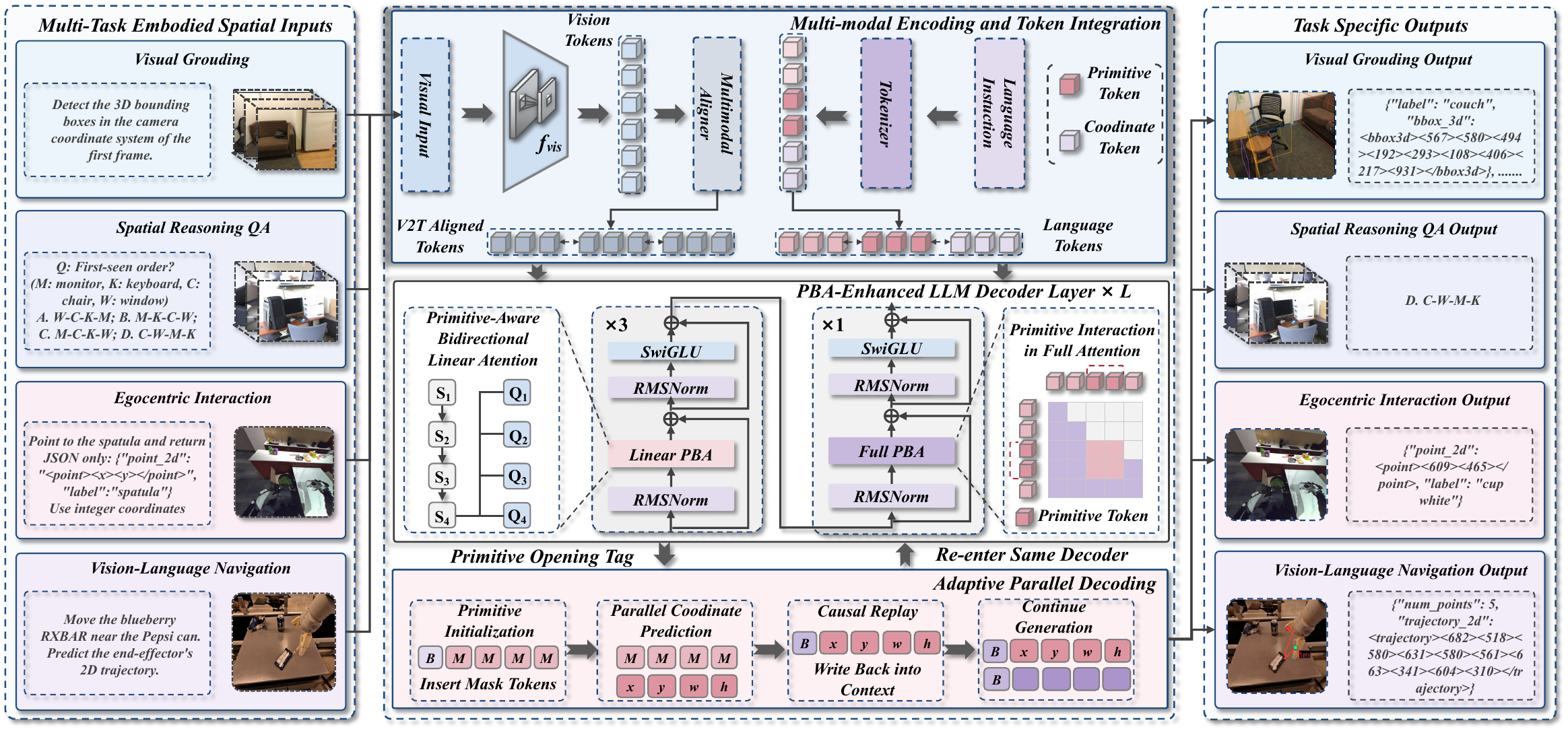}

\caption{\textbf{GenesisPi architecture.} \caphead{gpblue}{Encoding (top):} visual, language, primitive, and coordinate tokens form one interleaved sequence. \caphead{gppurple}{PBA decoder (middle):} each block stacks three Linear PBA layers and one Full PBA layer; coordinates read the primitive-end state in linear layers and attend to each other in full-attention layers. \caphead{gppink}{Adaptive parallel decoding (bottom):} mask tokens are inserted after the opening tag, predicted jointly, and replayed causally before generation continues.}
\label{fig:main}

\end{figure*}

\section{Related Work}
\label{sec:relate_work}

\textbf{Spatial grounding in vision-language models.} X-LLM~\citep{chen2023xllm} aligns frozen modality encoders with a frozen language model through trainable interfaces. Following Pix2Seq~\citep{pix2seq}, which casts detection as coordinate-token generation, multimodal LLMs~\citep{blip2,llava,qwenvl} attach explicit geometry to their outputs: Shikra~\citep{shikra}, Kosmos-2~\citep{kosmos2}, MiniGPT-v2~\citep{minigptv2}, Pink~\citep{pink}, and Qwen2.5-VL~\citep{qwen25vl} emit boxes or points as tokens, Molmo~\citep{molmo} and RoboPoint~\citep{robopoint} point to objects and affordances, Ferret~\citep{ferret} accepts points, boxes, and free-form shapes, and LISA~\citep{lisa} and GLaMM~\citep{glamm} extend the output to pixel-level masks. Seg-LLaVA~\citep{yang2026seg} represents segmentation contours with polar-coordinate points, while FOCUS~\citep{yang2026focus} connects referential segmentation with interactive image editing. A second line targets metric and relational understanding, where SpatialVLM~\citep{spatialvlm} and SpatialRGPT~\citep{spatialrgpt} synthesize large-scale spatial question-answer data, and 3D-LLM~\citep{threedllm} and LEO~\citep{leo} inject depth, point clouds, or multi-view features into the visual interface.

\textbf{Grounded multimodal reasoning.} Earlier visual-dialog models explicitly connect language to visual evidence: GoG~\citep{chen2021gog} models coreference, linguistic dependencies, and spatial object relations through a graph-over-graph architecture, while Chen et al.~\citep{chen2021learningground} learn visual-object grounding using prior and answer-conditioned posterior distributions. TraceVision~\citep{yang2026tracevision} integrates trajectory-guided description and localization into vision-language modeling. Wang et al.~\citep{wang2025towards} study cross-view point correspondence and introduce CrossPoint-Bench to evaluate fine-grained spatial correspondence. Genesis~\citep{yang2026genesis} uses visual augmentation primitives to construct visually grounded multimodal reasoning chains. These works expand the spatial representations and training signals available to vision-language models; GenesisPi focuses on parallel coordinate prediction within primitives and task-specialized teacher distillation.

\textbf{Parallel and structured decoding.} Non-autoregressive decoders predict several tokens at once~\citep{nat} and refine them iteratively, as in Mask-Predict~\citep{maskpredict} and masked or block diffusion language models~\citep{mdlm,llada,blockdiffusion,adablock}, while speculative decoding~\citep{speculative,medusa} drafts several tokens and verifies them with the base model. Grounding primitives, unlike generic text, have a length fixed by their type, which recent methods exploit. LocateAnything~\citep{locany} edits the attention mask so that the coordinates of a box attend to each other and are decoded in parallel, GroundAnything~\citep{groundanything} denoises coordinate blocks, and VFlash~\citep{vflash} drafts complete primitives with a lightweight head. All of them realize intra-primitive interaction through the attention mask. PBA keeps causal generation between primitives and language and, unlike these methods, extends intra-primitive bidirectionality to layers that have no attention matrix.

\textbf{Linear and hybrid attention.} Linear attention~\citep{lineartransformer} and state space models~\citep{mamba,mamba2} replace pairwise comparison with a fixed-size recurrent state, which gated~\citep{gla} and delta-rule~\citep{deltanet} updates make more expressive. Gated DeltaNet~\citep{gateddeltanet} combines both with scalar forgetting and writing gates. Hybrid backbones such as Jamba~\citep{jamba}, MiniMax-01~\citep{minimax01}, Qwen3.5~\citep{qwen35}, and Kimi Linear~\citep{kimi_linear} interleave such layers with full attention to raise long-sequence throughput; Qwen3.5 uses three Gated DeltaNet layers per full-attention layer. On these backbones, mask editing reaches only the full-attention layers. SANA-Video~2.0~\citep{sanavideo2} obtains intra-frame bidirectionality in hybrid linear attention, but for uniform-length frames without an autoregressive constraint. PBA instead targets variable-length primitives inside a causal decoder and computes the primitive-end readout exactly through a query rewrite.

\textbf{Embodied models and post-training.} Vision-language-action models such as RT-2~\citep{rt2} and OpenVLA~\citep{openvla} map observations and instructions to control, navigation models such as Qwen-RobotNav~\citep{qwenrobotnav} operate over egocentric streams, and recent embodied foundation models unify perception, spatial reasoning, and planning in one backbone~\citep{robobrain,rynnbrain,physbrain,hyembodied,mimoembodied,cosmos3}. These systems increasingly rely on reinforcement learning~\citep{ppo,shao2024deepseekmath,deepseekr1} or distillation~\citep{hinton2015kd} after supervised training. On-policy distillation~\citep{agarwal2024gkd,minillm} trains a student on its own samples under reverse-KL teacher supervision. Spatial MOPD extends it to multiple task-specialized teachers and adds a forward-KL grounding warm-up before task-specific distillation.

\setcounter{dbltopnumber}{2}

\section{Methodology}
\label{sec:method}

Figure~\ref{fig:main} shows GenesisPi in three parts: multimodal encoding into one interleaved sequence (top, Sec.~\ref{sec:primitive}), a decoder whose layers apply PBA (middle, Sec.~\ref{sec:pba}), and adaptive parallel decoding (bottom, Sec.~\ref{sec:decoding}).

\subsection{Preliminaries}
\label{sec:primitive}

\paragraph{Task formulation and primitive representation.}
Given visual input $I$ and a language instruction $x$, GenesisPi generates a response $y$ that interleaves language with visual grounding primitives. Following coordinate-token formulations~\citep{pix2seq,qwen25vl}, we encode normalized scalar parameters using 1,001 discrete coordinate tokens, from $0$ to $1000$, and use paired control tags to specify primitive types and boundaries. A 2D box is represented by two opposite corners $(x_1,y_1,x_2,y_2)$, while a 3D box uses its center, dimensions, and orientation $(x,y,z,w,h,l,r_1,r_2,r_3)$. A keypoint is represented by $(x_1,y_1)$, and a trajectory consists of $N$ ordered 2D waypoints $(x_1,y_1,\ldots,x_N,y_N)$, where the waypoint count $N$ is emitted before the trajectory opens. The opening tag therefore fixes the number of coordinate positions before any coordinate is generated. Each primitive forms a complete spatial output and serves as the unit of bidirectional interaction and parallel coordinate prediction.

\paragraph{Full and gated linear attention.}
Each decoder block of GenesisPi stacks three gated linear-attention layers and one full-attention layer (${\times}3$ and ${\times}1$ in Fig.~\ref{fig:main}). Full attention computes
\begin{equation}
Y=\operatorname{softmax}\left(\frac{QK^\top}{\sqrt{d_k}}+M\right)V,
\label{eq:full_attention}
\end{equation}
where $Q$, $K$, and $V$ denote queries, keys, and values, $d_k$ is the key dimension, and $M$ controls attention visibility. Gated linear attention instead accumulates sequence information through a recurrent state. GenesisPi uses Gated DeltaNet~\citep{gateddeltanet}, whose state update and output are
\begin{equation}
S_t=\alpha_t(\mathbf{I}-\beta_t k_tk_t^\top)S_{t-1}+\beta_t k_tv_t^\top,\quad o_t=q_t^\top S_t.
\label{eq:gated_delta}
\end{equation}
Here, $S_t\in\mathbb{R}^{d_k\times d_v}$ is the recurrent state and $q_t$, $k_t$, $v_t$ are the query, key, and value at position $t$. The gates $\alpha_t\in(0,1]$ and $\beta_t\in[0,1]$ are per-head scalars that control state retention and updating, respectively. The query $q_t$ reads the state to compute the output but does not participate in the state update. As in the reference implementation, $q_t$, $k_t$, and $v_t$ are produced by a short causal depthwise convolution; PBA makes the state readout bidirectional, while these local features remain causal (Appendix~\ref{app:conv}). Thus, modifying the full-attention mask does not allow gated linear-attention layers, three of every four layers in our backbone, to access subsequent positions, motivating PBA.

\begin{figure*}[t]
\centering
\includegraphics[width=\textwidth]{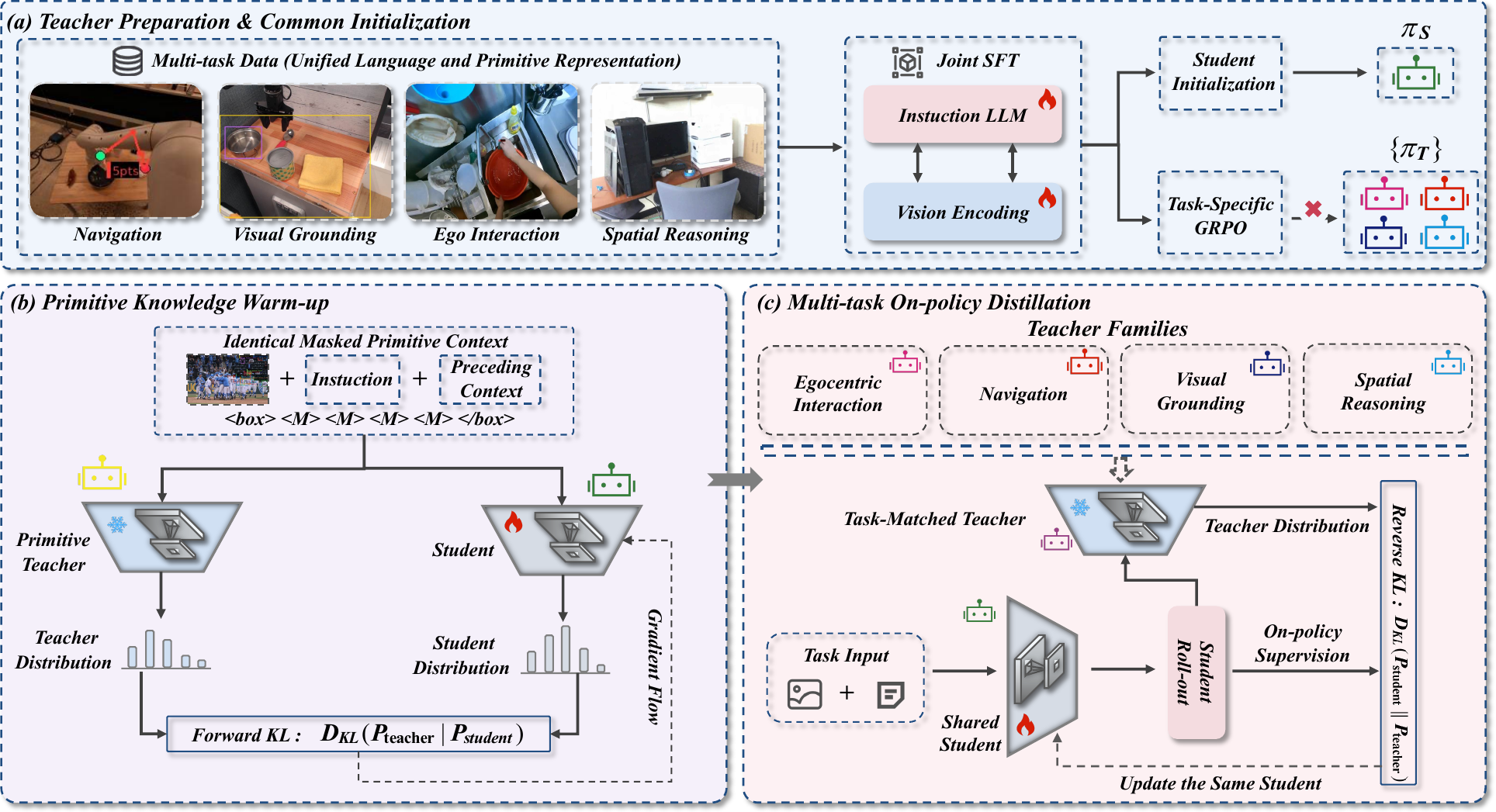}

\caption{\textbf{Spatial MOPD.} \caphead{gpblue}{(a) Initialization:} joint SFT on four task families initializes the student $\pi_S$ and the task-specific GRPO teachers $\{\pi_T\}$. \caphead{gppurple}{(b) Primitive warm-up:} on identical masked primitive contexts, the student matches the frozen grounding teacher through forward KL. \caphead{gppink}{(c) On-policy distillation:} each student rollout is supervised by its task-matched teacher through reverse KL.}
\label{fig:mopd}

\end{figure*}

\subsection{Primitive Bidirectional Attention}
\label{sec:pba}

Primitive Bidirectional Attention (PBA) lets each coordinate position use information from its complete primitive in both full-attention and gated linear-attention layers. For a primitive $\sigma$, let $s_\sigma$ and $e_\sigma$ denote its first and last coordinate positions. During prediction, the coordinates are replaced with mask tokens carrying distinct positional encodings. Each position can access the preceding context and all masked positions within the current primitive, without accessing ground-truth coordinates or subsequent responses. This preserves the causal generation order across primitives and language. During supervised training, coordinate inputs are likewise replaced in place with mask tokens while labels keep the ground-truth coordinates, so training and inference use the same masked contexts and no ground-truth coordinate is visible within its own primitive (Appendix~\ref{app:pba:train}).

\paragraph{Bidirectional interaction in full attention.}
In the Full PBA layer (Fig.~\ref{fig:main}, middle right), PBA preserves the original query, key, and value projections and modifies the attention mask to allow direct interaction among coordinate positions within the same primitive. Positions outside the primitive retain causal masking.

\paragraph{Bidirectional interaction in gated linear attention.}
In the Linear PBA layers (Fig.~\ref{fig:main}, middle left), gated linear attention propagates information through recurrent states, so modifying an attention mask alone does not enable bidirectional access. At position $t\in[s_\sigma,e_\sigma]$, standard computation reads the current state as $o_t=q_t^\top S_t$. PBA instead targets $\widetilde{o}_t=q_t^\top S_{e_\sigma}$, allowing each position to read the primitive-end state with its own query. To preserve the state recurrence in Eq.~(\ref{eq:gated_delta}), we express this readout equivalently as
\begin{equation}
\widetilde{o}_t=\widetilde{q}_{\sigma,t}^{\top}S_t+\sum_{j=t+1}^{e_\sigma}\omega_{\sigma,t,j}v_j^\top.
\label{eq:pba_readout}
\end{equation}

Here, $\widetilde{q}_{\sigma,t}$ is a transformed query that accounts for how subsequent updates act on the current state, and the scalar coefficients $\omega_{\sigma,t,j}$ add the information newly written at subsequent positions $j$. These transformations are defined as
\begin{equation}
\begin{aligned}
\widetilde{q}_{\sigma,t}&=T_{\sigma,t}^{\top}q_t,
&\omega_{\sigma,t,j}&=\beta_j q_t^\top T_{\sigma,j}k_j,\\
T_{\sigma,j}&=A_{e_\sigma}\cdots A_{j+1},
&A_j&=\alpha_j(\mathbf I-\beta_j k_jk_j^\top).
\end{aligned}
\label{eq:pba_query_weights}
\end{equation}

Here, $A_j$ is the linear transformation applied to the existing state at position $j$, and $T_{\sigma,j}$ accumulates these transformations from after position $j$ to the end of the primitive. Both are $d_k\times d_k$ matrices, with the boundary condition $T_{\sigma,e_\sigma}=\mathbf I$. Unrolling Eq.~(\ref{eq:gated_delta}) from $t$ to $e_\sigma$ shows that the two terms in Eq.~(\ref{eq:pba_readout}) exactly recover $q_t^\top S_{e_\sigma}$. Because the gates are scalars, each $A_j$ is symmetric, so $T_{\sigma,t}^{\top}q_t$ can be accumulated as a running product, and because $q_t$ does not enter the recurrence, replacing it changes no state. PBA therefore runs the unmodified chunked kernel once on the rewritten queries and adds the correction on coordinate rows. A primitive of length $m_\sigma$ costs at most $m_\sigma-1$ rank-one updates per position, introduces no learnable parameters, and needs no second, backward pass over the state. See Appendix~\ref{app:pba} for the derivation and a numerical check. Channel-wise gates, as in Kimi Delta Attention~\citep{kimi_linear}, make $A_j$ non-symmetric and would require transposed products instead.

\subsection{Adaptive Parallel Decoding}
\label{sec:decoding}

Building on PBA, we develop adaptive parallel decoding that determines the coordinate layout from the primitive type and, for trajectories, the generated waypoint count, then predicts all coordinates simultaneously. Language and control tags remain autoregressive.

\paragraph{Parallel coordinate prediction.}
Let $m_\sigma$ denote the number of coordinate tokens in primitive $\sigma$. After generating the opening tag, the decoder inserts mask tokens with distinct positional encodings at these positions (primitive initialization in Fig.~\ref{fig:main}, bottom). PBA enables bidirectional interaction within the primitive, and the model produces all position outputs in a single prediction forward pass. To prevent the generation of text or unrelated control tags, we restrict predictions to the valid coordinate vocabulary at each position:
\begin{equation}
\begin{aligned}
p_{\sigma,i}&=\operatorname{softmax}(z_{\sigma,i}+a_{\sigma,i}),\\
a_{\sigma,i}(v)&=\begin{cases}
0,& v\in\mathcal V_{\sigma,i},\\
-\infty,&\text{otherwise}.
\end{cases}
\end{aligned}
\label{eq:coordinate_constraint}
\end{equation}
Here, $i\in\{1,\ldots,m_\sigma\}$ indexes coordinate positions, $z_{\sigma,i}$ are the vocabulary logits, and $\mathcal V_{\sigma,i}$ is the set of valid coordinate tokens. The decoder takes the highest-probability valid token at each position. Coordinates are selected independently given the shared PBA representation, so consistency among them, such as $x_1<x_2$ for a box, is learned rather than enforced.

\paragraph{Causal replay and context update.}
The temporary cache from parallel prediction corresponds to masked inputs, whereas subsequent generation requires the selected coordinates as context. The decoder therefore performs causal replay (Fig.~\ref{fig:main}, bottom): it discards the temporary cache, restores the cache saved before prediction, and processes the selected coordinates causally to update the full-attention cache, gated linear-attention states, and convolution history. Replay does not predict the coordinates again. The model then processes the closing tag and continues generating language or the next primitive. Autoregressive decoding of a primitive requires $m_\sigma$ sequential forward steps. Parallel decoding requires one masked forward pass over $m_\sigma$ positions and one replay pass over the same positions, both processed in parallel, so the number of sequential steps drops from $m_\sigma$ to two and the saving grows with primitive length.

\subsection{Spatial Multi-Teacher On-Policy Distillation}
\label{sec:mopd}

We develop a two-stage Spatial Multi-Teacher On-Policy Distillation (Spatial MOPD) strategy to integrate shared localization knowledge and task-specific expertise. We first perform supervised fine-tuning on egocentric interaction, navigation, visual grounding, and spatial reasoning data using a unified language-and-primitive representation. The resulting checkpoint initializes the student and four task-specific teachers, which are further trained with GRPO~\citep{shao2024deepseekmath} (Fig.~\ref{fig:mopd}(a)). During distillation, all teachers remain frozen and only the student is updated.

\paragraph{Stage 1: Shared localization knowledge transfer.}
As shown in Fig.~\ref{fig:mopd}(b), we use the grounding teacher $\pi_{\mathrm{prim}}$, the GRPO teacher of the visual grounding family, to establish a shared localization foundation in the student $\pi_\theta$, parameterized by $\theta$. Given identical masked primitive contexts, we align their coordinate prediction distributions through forward KL divergence:
\begin{equation}
\begin{aligned}
\mathcal L_{\mathrm{prim}}&=\mathbb E_{u\sim\mathcal D_{\mathrm{prim}}}\Big[\sum_{t\in\mathcal G(u)}\\
&\qquad D_{\mathrm{KL}}\big(\pi_{\mathrm{prim}}(\cdot\mid c_t)\,\Vert\,\pi_\theta(\cdot\mid c_t)\big)\Big].
\end{aligned}
\label{eq:primitive_warmup}
\end{equation}
Here, $u$ denotes visual inputs and instructions from the primitive supervision distribution $\mathcal D_{\mathrm{prim}}$, and $\mathcal G(u)$ contains the associated coordinate prediction positions. The context $c_t$ includes the inputs, preceding context, and masked positions of the current primitive, excluding its ground-truth coordinates. The forward direction is mass-covering: the student must cover every coordinate the teacher considers plausible, which avoids dropping localization modes that later task families rely on. Because these contexts are exactly those of parallel decoding, Stage~1 directly distills the parallel coordinate distribution.

\paragraph{Stage 2: Task-specific on-policy distillation.}
The student generates responses $y_\theta=\operatorname{Decode}(\pi_\theta,u)$ using the procedure in Section~\ref{sec:decoding}. As shown in Fig.~\ref{fig:mopd}(c), the corresponding task teacher supervises these responses under identical prediction contexts through reverse KL divergence~\citep{agarwal2024gkd,minillm}:
\begin{equation}
\begin{aligned}
&\mathcal L_{\mathrm{Spatial\text{-}MOPD}}=\sum_f\rho_f\mathbb E_{u\sim\mathcal D_f}\\
&\qquad\left[\sum_{t\in\mathcal A(y_\theta)}D_{\mathrm{KL}}
\left(\pi_\theta(\cdot\mid c_t)\,\Vert\,\pi_{\phi_f}(\cdot\mid c_t)\right)\right].
\end{aligned}
\label{eq:spatial_mopd}
\end{equation}
Here, $f$ indexes task families, $\mathcal D_f$ is the task-specific distillation distribution, and $\rho_f$ is its sampling weight, with $\sum_f\rho_f=1$. The teacher $\pi_{\phi_f}$ has frozen parameters $\phi_f$. The set $\mathcal A(y_\theta)$ includes language, control-tag, and coordinate prediction positions, excluding causal replay. Coordinate positions use masked primitive contexts, while language and control-tag positions use student-generated causal prefixes. The reverse direction is mode-seeking and penalizes errors the student actually makes, such as malformed primitives, at the positions where they occur. Each rollout is supervised by exactly one teacher, so coordinate conventions of different families are never averaged. This stage integrates task-specific expertise into a single student without requiring teachers at inference time.

\section{Experiments}
\label{sec:experiments}

\begin{table*}[t]
 \centering
 \caption{
 Visual grounding primitive prediction results.
 Avg. is the unweighted arithmetic mean of the ten reported metrics.
 \best{Bold} marks the best result in each column and
 \snd{underline} marks the runner-up.
 External point-grounding results follow the micro-F1
 evaluation reported in PhysBrain 1.5~\citep{physbrain}, and RynnBrain 1.1
 3D detection results are taken from its original paper~\citep{rynnbrain}.
 }
 \label{tab:grounding}
 \footnotesize
 \setlength{\tabcolsep}{5.5pt}
 \renewcommand{\arraystretch}{1.05}
 \resizebox{\linewidth}{!}{%
 \begin{tabular}{@{}l*{10}{c}@{\hspace{7pt}}|@{\hspace{7pt}}c@{}}
 \toprule
& \multicolumn{5}{c}{\textbf{Point}}
 & \multicolumn{1}{c}{\textbf{2D Box}}
 & \multicolumn{4}{c@{\hspace{7pt}}|@{\hspace{7pt}}}{\textbf{3D Box}}
 & \\
 \cmidrule(lr){2-6}
 \cmidrule(lr){7-7}
 \cmidrule(lr){8-11}

Model
 & \shortstack{PixMo-\\Points}
 & \shortstack{RefSpatial-\\Bench}
 & RoboAfford
 & \shortstack{VABench-\\Point}
 & Where2Place
 & RefCOCO
 & ScanRefer
 & Multi3DRef
 & \shortstack{SUN\\RGB-D}
 & \shortstack{WildDet3D-\\Bench}
 & \textbf{Avg.} $\uparrow$ \\

Metric
 & micro-F1 $\uparrow$
 & micro-F1 $\uparrow$
 & micro-F1 $\uparrow$
 & micro-F1 $\uparrow$
 & micro-F1 $\uparrow$
 & Acc.@0.5 $\uparrow$
 & Acc.@0.25 $\uparrow$
 & F1@0.25 $\uparrow$
 & AP@15 $\uparrow$
 & AP$_{\mathrm{3D}}$ $\uparrow$ & \\
 \midrule

 RynnBrain 1.1 9B
 & 29.9 & \snd{63.2} & 74.0 & 15.8 & \snd{72.7}
 & 88.6 & 44.6 & 36.6 & \snd{41.1} & 23.4 & 49.0 \\

 Hy-Emb.-VLM-1.0 30A3B (thinking)
 & 55.8 & 47.4 & \snd{75.8} & 60.5 & 65.4
 & 79.3 & 41.7 & 28.5 & 36.7 & 21.4 & 51.3 \\

 MiMo Embodied 7B (thinking)
 & 51.5 & 40.0 & 71.8 & 47.7 & 63.9
 & 71.7 & 39.4 & 22.1 & 33.5 & 20.6 & 46.2 \\

 PhysBrain 1.5 8B
 & 62.2 & 50.9 & \best{80.4} & \best{65.2} & 72.1
 & 72.6 & 43.9 & 33.6 & 37.3 & 25.4 & 54.4 \\
 \midrule

 \oursrow \ours{GenesisPi-4B}
 & 50.2 & 52.3 & 58.3 & 57.8 & 68.5
 & 88.3 & 42.8 & 36.4 & 34.7 & 22.9 & 51.2 \\

 \oursrow \ours{GenesisPi-9B}
 & \snd{63.3} & 59.2 & 63.9 & 60.1 & 72.1
 & \snd{90.1} & \snd{46.5} & \snd{40.7} & 38.6 & \snd{26.1} & \snd{56.1} \\

 \oursrow \ours{GenesisPi-27B}
 & \best{65.2} & \best{65.1} & 68.6 & \snd{63.5} & \best{76.4}
 & \best{91.3} & \best{51.3} & \best{45.2} & \best{43.5} & \best{29.8} & \best{60.0} \\
 \bottomrule
 \end{tabular}%
 }
\end{table*}

\begin{table*}[t]
 \centering
 \caption{
 Spatial understanding and reasoning results on
 10 benchmarks.
 \best{Bold} marks the best result in each column and
 \snd{underline} marks the runner-up.
 The base model is listed for reference and excluded from the ranking.
 }
 \label{tab:embqa}
 \footnotesize
 \setlength{\tabcolsep}{5.5pt}
 \renewcommand{\arraystretch}{1.05}
 \resizebox{\linewidth}{!}{%
 \begin{tabular}{@{}l*{10}{c}@{\hspace{7pt}}|@{\hspace{7pt}}c@{}}
 \toprule
Model
 & BLINK $\uparrow$
 & \shortstack{CV-\\Bench $\uparrow$}
 & 3DSRBench $\uparrow$
 & \shortstack{EmbSpatial-\\Bench $\uparrow$}
 & MindCube $\uparrow$
 & \shortstack{MMSI-\\Bench $\uparrow$}
 & \shortstack{RoboSpatial-\\Home $\uparrow$}
 & SAT $\uparrow$
 & \shortstack{VSI-\\Bench $\uparrow$}
 & \shortstack{ViewSpatial-\\Bench $\uparrow$}
 & \textbf{Avg.} $\uparrow$ \\
 \midrule

 \multicolumn{12}{l}{\grouphead{Closed-Source Models}} \\
 \midrule

 Gemini 3.6 Flash (minimal thinking)
 & \best{89.2} & 90.0 & \best{67.7} & \snd{84.7} & 77.1 & 52.8
 & 71.0 & 88.7 & 51.8 & 56.6 & 73.0 \\

 GPT 6 Astra (low thinking)
 & 80.6 & 84.9 & 62.3 & 79.8 & 78.8 & \best{57.9}
 & 73.7 & \best{96.7} & 59.8 & 54.2 & 72.9 \\

 Claude Opus 5 (adaptive, low thinking)
 & 85.5 & 87.8 & 63.3 & 81.1 & 66.7 & 44.1
 & 72.0 & 88.7 & 21.3 & 49.8 & 66.0 \\

 \midrule
 \multicolumn{12}{l}{\grouphead{Open-Source Models}} \\
 \midrule

 Hy-Emb.-VLM-1.0 30A3B (thinking)
 & 86.1 & 89.3 & 62.1 & 80.5 & 65.4 & 39.0
 & 71.2 & 81.3 & 55.7 & 52.4 & 68.3 \\

 RynnBrain 1.1 9B
 & 84.8 & 88.1 & 59.0 & 81.9 & 82.1 & 46.0
 & 70.4 & 78.0 & 65.9 & 56.4 & 71.3 \\

 RoboBrain 2.5 8B
 & 80.4 & 88.0 & 54.7 & 77.9 & 30.4 & 29.4
 & 67.3 & 65.3 & 43.9 & 39.3 & 57.7 \\

 MiMo Embodied 7B (thinking)
 & 69.5 & 89.4 & 53.2 & 77.0 & 31.3 & 31.8
 & 60.1 & 76.0 & 45.0 & 39.7 & 57.3 \\

 Cosmos3 Nano 8B+8B
 & 80.6 & 88.3 & 53.5 & 82.1 & 39.2 & 35.7
 & 66.4 & 69.3 & 50.4 & 55.0 & 62.0 \\

 PhysBrain 1.5 8B
 & 87.9 & 90.0 & 63.0 & 81.8 & 86.2 & 41.0
 & 73.9 & 79.3 & 61.9 & \snd{62.5} & 72.8 \\

 \midrule
 \multicolumn{12}{l}{\grouphead{Base Model Reference}} \\
 \midrule

 Qwen3.5-4B
 & 29.5 & 88.3 & 43.3 & 77.4 & 47.3 & 32.5
 & 45.1 & 60.0 & 50.1 & 40.3 & 51.4 \\

 \midrule
 \multicolumn{12}{l}{\grouphead{Ours}} \\
 \midrule

 \oursrow \ours{GenesisPi-4B}
 & 83.3 & 84.8 & 59.3 & 82.9 & 90.6 & 47.6
 & 73.7 & 83.6 & 69.3 & 58.6 & 73.4 \\

 \oursrow \ours{GenesisPi-9B}
 & 85.5 & \snd{91.1} & 62.1 & 83.6 & \snd{92.4} & 49.8
 & \snd{76.4} & 86.5 & \snd{70.5} & 59.3 & \snd{75.7} \\

 \oursrow \ours{GenesisPi-27B}
 & \snd{88.2} & \best{93.8} & \snd{66.0} & \best{85.5} & \best{94.8} & \snd{55.6}
 & \best{78.6} & \snd{89.8} & \best{73.9} & \best{63.9} & \best{79.0} \\

 \bottomrule
 \end{tabular}%
 }
\end{table*}

\begin{table*}[t]
 \centering
 \caption{
Results on egocentric interaction and navigation.
(a) Task planning, embodied reasoning, and trajectory prediction;
external results follow PhysBrain 1.5~\citep{physbrain}, and VABench-V.-Trace
reports $100-\mathrm{NRMSE}$. (b) Navigation SR (\%) on VLN-CE R2R, RxR, and HM3D-OVON.
\best{Bold} marks the best and \snd{underline} the runner-up.
 }
 \label{tab:ego_navigation}
 \footnotesize
 \setlength{\tabcolsep}{5.5pt}
 \renewcommand{\arraystretch}{1.02}
 \resizebox{\linewidth}{!}{%
 \begin{tabular}{@{}lcccccc@{\hspace{7pt}}||@{\hspace{7pt}}lccc@{}}
 \toprule
\multicolumn{7}{c@{\hspace{7pt}}||@{\hspace{7pt}}}{
 \textbf{(a) Egocentric Interaction and Reasoning}
 }
 & \multicolumn{4}{c}{
 \textbf{(b) Navigation}
 } \\
 \midrule

Model
 & \shortstack{EgoPlan-\\Bench2 $\uparrow$}
 & ERQA $\uparrow$
 & \shortstack{ERQA-\\PLUS $\uparrow$}
 & RoboVQA $\uparrow$
 & VLABench $\uparrow$
 & \shortstack{VABench-\\V.-Trace $\uparrow$}
 & Model
 & \shortstack{R2R\\SR $\uparrow$}
 & \shortstack{RxR\\SR $\uparrow$}
 & \shortstack{OVON\\SR $\uparrow$} \\
 \midrule

 GPT 6 Astra
 & \snd{69.3} & \best{75.8} & \best{86.1} & 37.0 & 66.3 & \snd{91.6}
 & Qwen-RobotNav
 & 58.4 & 45.7 & 29.6 \\

 Hy-Emb.-VLM-1.0 30A3B
 & 47.5 & 56.3 & 82.2 & 41.2 & 50.9 & 87.5
 & Hy-Emb.-VLM-1.0 30A3B
 & 48.1 & 51.0 & 33.9 \\

 RynnBrain 1.1 9B
 & 37.0 & 46.5 & 83.6 & 60.9 & 42.4 & 86.6
 & RynnBrain 1.1
 & 61.2 & 49.3 & 32.4 \\

 PhysBrain 1.5 8B
 & 62.1 & 52.8 & 85.2 & 61.5 & \best{76.4} & 89.8
 & PhysBrain 1.5 8B
 & 24.3 & 18.6 & \snd{39.6} \\
 \midrule

 \oursrow \ours{GenesisPi-4B}
 & 61.8 & 48.0 & 83.2 & 60.3 & 66.5 & 86.7
 & \ours{GenesisPi-4B}
 & 56.3 & 55.9 & 34.4 \\

 \oursrow \ours{GenesisPi-9B}
 & 66.3 & 53.5 & 84.7 & \snd{63.1} & 68.3 & 90.9
 & \ours{GenesisPi-9B}
 & \snd{61.3} & \snd{58.0} & 37.7 \\

 \oursrow \ours{GenesisPi-27B}
 & \best{69.4} & \snd{60.7} & \snd{85.6} & \best{66.7} & \snd{70.7} & \best{92.6}
 & \ours{GenesisPi-27B}
 & \best{62.5} & \best{61.2} & \best{42.1} \\
 \bottomrule
 \end{tabular}%
 }
\end{table*}

\begin{table*}[t]
 \centering
 \caption{
 Ablation studies on GenesisPi-4B.
 (a) Attention and decoding configurations after SFT, without posttraining:
 autoregressive coordinate generation versus PBA with parallel coordinate prediction.
 (b) Posttraining strategies initialized from the supervised PBA checkpoint;
 Spatial MOPD reports the final 4B model.
 (c) SFT-only training with different fractions of the supervised training data.
 ScanRefer reports accuracy at IoU 0.25, RefCOCO at IoU 0.5,
 RefSpatial denotes RefSpatial-Bench micro-F1.
 Time denotes reported generation time in milliseconds under matched evaluation settings.
 The 100\% setting in (c) corresponds to the SFT baseline in (b).
 \best{Bold} marks the best and \snd{underline} the runner-up.
 }
 \label{tab:ablation}
 \footnotesize
 \setlength{\tabcolsep}{5.5pt}
 \renewcommand{\arraystretch}{1.02}
 \resizebox{\linewidth}{!}{%
 \begin{tabular}{
 @{}lccc
 @{\hspace{9pt}}lccc
 @{\hspace{9pt}}lccc@{}
 }
 \toprule
\multicolumn{4}{c}{\textbf{(a) Attention and Decoding}}
 & \multicolumn{4}{c}{\textbf{(b) Posttraining}}
 & \multicolumn{4}{c}{\textbf{(c) Data Scaling}} \\
 \cmidrule(lr){1-4}
 \cmidrule(lr){5-8}
 \cmidrule(lr){9-12}

Configuration
 & ScanRefer $\uparrow$
 & RefSpatial $\uparrow$
 & Time $\downarrow$
 & Strategy
 & RefCOCO $\uparrow$
 & CV-Bench $\uparrow$
 & MindCube $\uparrow$
 & Data
 & RefCOCO $\uparrow$
 & CV-Bench $\uparrow$
 & MindCube $\uparrow$ \\
 \midrule

 Autoregressive
 & 38.4 & 42.8 & 320ms
 & SFT baseline
 & 78.3 & 73.9 & 81.3
 & 12.5\%
 & 72.6 & 68.0 & 68.4 \\

 Linear-only PBA
 & 40.6 & 44.7 & 290ms
 & Mix RL
 & \snd{85.8} & \snd{81.7} & \snd{89.2}
 & 25\%
 & 73.7 & 70.7 & 72.9 \\

 Full-only PBA
 & \snd{41.5} & \snd{46.3} & \snd{210ms}
 & MOPD
 & 81.4 & 76.1 & 87.6
 & 50\%
 & \snd{75.4} & \snd{71.6} & \snd{78.5} \\

 \oursrow \ours{All-layer PBA}
 & \best{42.8} & \best{49.8} & \best{110ms}
 & \ours{Spatial MOPD}
 & \best{88.3} & \best{84.8} & \best{90.6}
 & \textbf{100\%}
 & \best{78.3} & \best{73.9} & \best{81.3} \\
 \bottomrule
 \end{tabular}%
 }
\end{table*}

\subsection{Implementation Details}
\label{sec:implementation}

We evaluate GenesisPi at three model scales: 4B, 9B, and 27B.
For the 4B model, we initialize from a grounding-adapted
Qwen3.5-4B checkpoint and jointly fine-tune the language model,
visual encoder, and multimodal aligner using Megatron.
Supervised training runs for one epoch with a global batch
size of 32, a learning rate of $1\times10^{-5}$ decayed to
$1\times10^{-6}$, and a warm-up fraction of 5\%.
We enable sequence packing with a maximum sequence length of
16,384 and allow up to 1,024 visual tokens per image.
The supervised training data contain 9.31M samples and 13.95B tokens from
75 public source sets across the four task families
(Appendix~\ref{app:data}). The 9B and 27B models follow the same
recipe; distributed-training settings are given in
Appendix~\ref{app:training}.
All benchmarks follow their official evaluation protocols
(Appendix~\ref{app:protocols}).

\subsection{Visual Grounding Primitives}
\label{sec:visual_grounding}

We evaluate point, 2D box, and 3D box prediction on PixMo-Points~\citep{molmo},
RefSpatial-Bench~\citep{roborefer}, Where2Place~\citep{robopoint},
RefCOCO~\citep{refcoco}, ScanRefer~\citep{scanrefer},
Multi3DRef~\citep{multi3drefer}, and SUN RGB-D~\citep{sunrgbd}, among others (Table~\ref{tab:grounding}).

Performance improves with model size on all ten reported metrics:
GenesisPi-27B reaches 91.3 on RefCOCO, 51.3 on ScanRefer, and 45.2 on
Multi3DRef, against 88.3, 42.8, and 36.4 for GenesisPi-4B.

\subsection{Spatial Understanding and Reasoning}
\label{sec:embqa}

We evaluate GenesisPi on 10 spatial understanding and reasoning
benchmarks~\citep{blink,cambrian,threedsrbench,embspatial,mindcube,mmsibench,robospatial,sat,vsibench,viewspatial}
in Table~\ref{tab:embqa}, against proprietary
models~\citep{gpt6astra,gemini36flash,claudeopus5}, open embodied
models~\citep{hyembodied,rynnbrain,robobrain,mimoembodied,cosmos3,physbrain},
and the Qwen3.5 base model~\citep{qwen35}.
GenesisPi-27B averages 79.0 across the ten benchmarks, exceeding GPT 6 Astra
by 6.1 points, and achieves the highest reported scores on CV-Bench,
EmbSpatial-Bench, MindCube, VSI-Bench, and ViewSpatial-Bench. All three scales surpass the
evaluated GPT 6 Astra configuration on average.

\subsection{Egocentric Interaction and Navigation}
\label{sec:ego}

\paragraph{Egocentric interaction and embodied reasoning.}
Table~\ref{tab:ego_navigation}(a) reports EgoPlan-Bench2~\citep{egoplanbench2}, ERQA~\citep{geminirobotics},
ERQA-PLUS, RoboVQA~\citep{robovqa}, VLABench~\citep{vlabench}, and VABench-V.-Trace, GenesisPi-27B improves over GenesisPi-9B on all six benchmarks, with the largest
gain of 7.2 points on ERQA, and leads the compared models
on EgoPlan-Bench2, RoboVQA, and VABench-V.-Trace. Gaps remain on
ERQA and ERQA-PLUS relative to GPT 6 Astra and on VLABench relative
to PhysBrain 1.5. Egocentric training examples are shown in
Figure~\ref{fig:qual_ego} of Appendix~\ref{app:data:construction}.

\paragraph{Navigation.}
We evaluate on VLN-CE~\citep{vlnce} R2R~\citep{r2r}, RxR~\citep{rxr}, and HM3D-OVON~\citep{hm3dovon}, using success
rate (SR) to measure task completion. As shown in
Table~\ref{tab:ego_navigation}(b), GenesisPi-27B achieves 62.5\%, 61.2\%,
and 42.1\%, improving over GenesisPi-4B on all three benchmarks.
Navigation examples with instructions and action sequences appear in
Figure~\ref{fig:qual_navigation} of Appendix~\ref{app:data:construction}.

\subsection{Ablation Studies}
\label{sec:ablation}

\paragraph{Attention and decoding configurations after supervised fine-tuning.}
Table~\ref{tab:ablation}(a) compares token-by-token autoregressive
(AR) coordinate generation with PBA applied to full-attention layers
only, gated linear-attention layers only, or both. All configurations
share the 4B initialization, supervised data, and schedule, without
posttraining. All three variants use masked coordinate inputs and parallel
coordinate prediction, whereas AR predicts coordinates sequentially,
so the AR row reflects both attention visibility and decoding.
AR reaches 38.4 on ScanRefer and 42.8 on RefSpatial-Bench.
All-layer PBA reaches 42.8 and 49.8, improving over AR by 4.4 and 7.0
points. Each partial variant also improves over AR, and combining
both layer types gives the best scores: all-layer PBA exceeds full-only
PBA, which corresponds to mask editing alone, by 1.3 and 3.5 points,
and linear-only PBA by 2.2 and 5.1 points. Bidirectional access
within gated linear-attention layers therefore contributes beyond
what the full-attention mask provides.
Under matched evaluation settings, generation times are
320, 290, 210, and 110 ms for AR, linear-only PBA, full-only PBA,
and all-layer PBA, respectively, a $2.9\times$ reduction from AR to
all-layer PBA. Measurement scope is described in
Appendix~\ref{app:protocols:runtime}.

\paragraph{Posttraining from a supervised PBA checkpoint.}
Table~\ref{tab:ablation}(b) uses the supervised PBA checkpoint as
the SFT baseline and as the initialization for full-data mixed-task
GRPO (Mix RL), standard MOPD, and Spatial MOPD. The two distillation
variants share task teachers, sampling proportions, and rollout budget.
Standard MOPD directly performs multi-task
on-policy distillation, whereas Spatial MOPD first introduces visual
grounding primitive knowledge warm-up.
Spatial MOPD achieves the highest scores on all three benchmarks:
88.3 on RefCOCO, 84.8 on CV-Bench, and 90.6 on MindCube.
These are the final GenesisPi-4B results reported in
Tables~\ref{tab:grounding} and~\ref{tab:embqa}.
Relative to standard MOPD, Spatial MOPD improves the three scores
by 6.9, 8.7, and 3.0 points, respectively; relative to SFT, the gains
are 10.0, 10.9, and 9.3 points. Mix RL also improves over SFT on
all three benchmarks and is the strongest alternative in this comparison.
Spatial MOPD exceeds Mix RL by 2.5, 3.1, and 1.4 points, respectively.
Since standard MOPD and Spatial MOPD share teachers, sampling
proportions, and rollout budget, the 6.9, 8.7, and 3.0 point gap
reflects adding the primitive warm-up stage before distillation. Teacher reward trajectories,
student--teacher alignment curves, and plot provenance are provided
in Appendix~\ref{app:training_curves}.

\paragraph{Supervised data scale without posttraining.}
Table~\ref{tab:ablation}(c) evaluates GenesisPi-4B using 12.5\%,
25\%, 50\%, and 100\% of the supervised training data,
without subsequent reinforcement learning or distillation.
Nested subsets preserve task-family proportions, with all other
settings fixed. All three metrics improve monotonically, by 5.7,
5.9, and 12.9 points from 12.5\% to 100\%.

\section{Conclusion}
\label{sec:conclusion}

Mask editing reaches only the full-attention layers of hybrid backbones. PBA closes this gap with an exact, parameter-free primitive-end readout in Gated DeltaNet layers, enabling single-step parallel prediction of each primitive that is both faster and more accurate than autoregressive coordinate decoding. Spatial MOPD merges task-specialized teachers into one GenesisPi student through a grounding warm-up followed by on-policy distillation; on the 4B model, the warm-up adds 6.9, 8.7, and 3.0 points on RefCOCO, CV-Bench, and MindCube over direct multi-teacher distillation. Because PBA only rewrites queries and adds a correction, it applies to other scalar-gated delta-rule hybrids with an unmodified kernel.

\clearpage
{\small
\bibliographystyle{ieeenat_fullname}
\bibliography{main}

@inproceedings{blip2,
  title={{BLIP-2}: Bootstrapping Language-Image Pre-training with Frozen Image Encoders and Large Language Models},
  author={Li, Junnan and Li, Dongxu and Savarese, Silvio and Hoi, Steven},
  booktitle={International Conference on Machine Learning (ICML)},
  year={2023}
}

@inproceedings{llava,
  title={Visual Instruction Tuning},
  author={Liu, Haotian and Li, Chunyuan and Wu, Qingyang and Lee, Yong Jae},
  booktitle={Advances in Neural Information Processing Systems (NeurIPS)},
  year={2023}
}

@article{qwenvl,
  title={{Qwen-VL}: A Versatile Vision-Language Model for Understanding, Localization, Text Reading, and Beyond},
  author={Bai, Jinze and Bai, Shuai and Yang, Shusheng and Wang, Shijie and Tan, Sinan and Wang, Peng and Lin, Junyang and Zhou, Chang and Zhou, Jingren},
  journal={arXiv preprint},
  year={2023}
}

@article{shikra,
  title={{Shikra}: Unleashing Multimodal {LLM}'s Referential Dialogue Magic},
  author={Chen, Keqin and Zhang, Zhao and Zeng, Weili and Zhang, Richong and Zhu, Feng and Zhao, Rui},
  journal={arXiv preprint},
  year={2023}
}

@inproceedings{pink,
  title={{Pink}: Unveiling the Power of Referential Comprehension for Multi-modal {LLMs}},
  author={Xuan, Shiyu and Guo, Qingpei and Yang, Ming and Zhang, Shiliang},
  booktitle={IEEE/CVF Conference on Computer Vision and Pattern Recognition (CVPR)},
  year={2024}
}

@inproceedings{ferret,
  title={{Ferret}: Refer and Ground Anything Anywhere at Any Granularity},
  author={You, Haoxuan and Zhang, Haotian and Gan, Zhe and Du, Xianzhi and Zhang, Bowen and Wang, Zirui and Cao, Liangliang and Chang, Shih-Fu and Yang, Yinfei},
  booktitle={International Conference on Learning Representations (ICLR)},
  year={2024}
}

@inproceedings{lisa,
  title={{LISA}: Reasoning Segmentation via Large Language Model},
  author={Lai, Xin and Tian, Zhuotao and Chen, Yukang and Li, Yanwei and Yuan, Yuhui and Liu, Shu and Jia, Jiaya},
  booktitle={IEEE/CVF Conference on Computer Vision and Pattern Recognition (CVPR)},
  year={2024}
}

@inproceedings{glamm,
  title={{GLaMM}: Pixel Grounding Large Multimodal Model},
  author={Rasheed, Hanoona and Maaz, Muhammad and Shaji, Sahal and Shaker, Abdelrahman and Khan, Salman and Cholakkal, Hisham and Anwer, Rao Muhammad and Xing, Eric and Yang, Ming-Hsuan and Khan, Fahad Shahbaz},
  booktitle={IEEE/CVF Conference on Computer Vision and Pattern Recognition (CVPR)},
  year={2024}
}

@inproceedings{spatialvlm,
  title={{SpatialVLM}: Endowing Vision-Language Models with Spatial Reasoning Capabilities},
  author={Chen, Boyuan and Xu, Zhuo and Kirmani, Sean and Ichter, Brian and Sadigh, Dorsa and Guibas, Leonidas and Xia, Fei},
  booktitle={IEEE/CVF Conference on Computer Vision and Pattern Recognition (CVPR)},
  year={2024}
}

@inproceedings{spatialrgpt,
  title={{SpatialRGPT}: Grounded Spatial Reasoning in Vision-Language Models},
  author={Cheng, An-Chieh and Yin, Hongxu and Fu, Yang and Guo, Qiushan and Yang, Ruihan and Kautz, Jan and Wang, Xiaolong and Liu, Sifei},
  booktitle={Advances in Neural Information Processing Systems (NeurIPS)},
  year={2024}
}

@inproceedings{threedllm,
  title={{3D-LLM}: Injecting the 3D World into Large Language Models},
  author={Hong, Yining and Zhen, Haoyu and Chen, Peihao and Zheng, Shuhong and Du, Yilun and Chen, Zhenfang and Gan, Chuang},
  booktitle={Advances in Neural Information Processing Systems (NeurIPS)},
  year={2023}
}

@inproceedings{leo,
  title={An Embodied Generalist Agent in 3D World},
  author={Huang, Jiangyong and Yong, Silong and Ma, Xiaojian and Linghu, Xiongkun and Li, Puhao and Wang, Yan and Li, Qing and Zhu, Song-Chun and Jia, Baoxiong and Huang, Siyuan},
  booktitle={International Conference on Machine Learning (ICML)},
  year={2024}
}

@inproceedings{gateddeltanet,
  title={Gated Delta Networks: Improving Mamba2 with Delta Rule},
  author={Yang, Songlin and Kautz, Jan and Hatamizadeh, Ali},
  booktitle={International Conference on Learning Representations (ICLR)},
  year={2025}
}

@inproceedings{mamba,
  title={{Mamba}: Linear-Time Sequence Modeling with Selective State Spaces},
  author={Gu, Albert and Dao, Tri},
  booktitle={Conference on Language Modeling (COLM)},
  year={2024}
}

@inproceedings{rt2,
  title={{RT-2}: Vision-Language-Action Models Transfer Web Knowledge to Robotic Control},
  author={Brohan, Anthony and others},
  booktitle={Conference on Robot Learning (CoRL)},
  year={2023}
}

@inproceedings{openvla,
  title={{OpenVLA}: An Open-Source Vision-Language-Action Model},
  author={Kim, Moo Jin and Pertsch, Karl and Karamcheti, Siddharth and Xiao, Ted and Balakrishna, Ashwin and Nair, Suraj and Rafailov, Rafael and Foster, Ethan and Lam, Grace and Sanketi, Pannag and others},
  booktitle={Conference on Robot Learning (CoRL)},
  year={2024}
}

@article{locany,
  title={LocateAnything: Fast and High-Quality Vision-Language Grounding with Parallel Box Decoding},
  author={Wang, Shihao and Liu, Shilong and Kuang, Yuanguo and Wei, Xinyu and Liu, Yangzhou and Li, Zhiqi and Man, Yunze and Chen, Guo and Tao, Andrew and Liu, Guilin and Kautz, Jan and Zhang, Lei and Yu, Zhiding},
  journal={arXiv preprint arXiv:2605.27365},
  year={2026}
}

@inproceedings{adablock,
  title={{AdaBlock-dLLM}: Semantic-Aware Diffusion {LLM} Inference via Adaptive Block Size},
  author={Lu, Guanxi and Chen, Hao Mark and Karashima, Yuto and Wang, Zhican and Fujiki, Daichi and Fan, Hongxiang},
  booktitle={International Conference on Learning Representations (ICLR)},
  year={2026}
}

@article{sanavideo2,
  title={SANA-Video 2.0: Hybrid Linear Attention with Attention Residuals for Efficient Video Generation},
  author={Chen, Junsong and Yu, Jincheng and Li, Yitong and Ye, Tian and Wu, Zhangjie and Wang, Zian and Xue, Shuchen and Zhou, Daquan and Liu, Haozhe and Xin, Jingyu and Zhao, Yuyang and Luo, Ping and Han, Song and Xie, Enze},
  journal={arXiv preprint arXiv:2607.21553},
  year={2026}
}

@article{robobrain,
  title={RoboBrain 2.5: Depth in Sight, Time in Mind},
  author={Tan, Huajie and Zhou, Enshen and Li, Zhiyu and Xu, Yijie and Ji, Yuheng and Chen, Xiansheng and Chi, Cheng and Wang, Pengwei and Huang, Tiejun and Zhang, Shanghang and others},
  journal={arXiv preprint arXiv:2601.14352},
  year={2026}
}

@article{rynnbrain,
  title={RynnBrain 1.1: Towards More Capable and Generalizable Embodied Foundation Model},
  author={Li, Kehan and Hou, Bohan and Zhu, Minghao and Zhang, Tianyi and Cheng, Zesen and Wang, Zhikai and Leng, Sicong and Li, Xin and Lin, Xiao and Yao, Biying and Zeng, Minghua and Liu, Jiangpin and Dang, Ronghao and Guo, Jiayan},
  journal={arXiv preprint arXiv:2607.17977},
  year={2026}
}

@article{shao2024deepseekmath,
  title={DeepSeekMath: Pushing the Limits of Mathematical Reasoning in Open Language Models},
  author={Shao, Zhihong and Wang, Peiyi and Zhu, Qihao and Xu, Runxin and Song, Junxiao and Bi, Xiao and Zhang, Haowei and Zhang, Mingchuan and Li, YK and Wu, Y and Guo, Daya},
  journal={arXiv preprint arXiv:2402.03300},
  year={2024}
}

@inproceedings{agarwal2024gkd,
  title={On-Policy Distillation of Language Models: Learning from Self-Generated Mistakes},
  author={Agarwal, Rishabh and Vieillard, Nino and Zhou, Yongchao and Stanczyk, Piotr and Ramos, Sabela and Geist, Matthieu and Bachem, Olivier},
  booktitle={International Conference on Learning Representations (ICLR)},
  year={2024}
}

@article{physbrain,
  title={{PhysBrain 1.5}: From Vision-Language Models to Physical Foundation Models},
  author={{DeepCybo Team}},
  journal={arXiv preprint arXiv:2609.14973},
  year={2026}
}

@article{hyembodied,
  title={{Hy-Embodied-VLM-1.0}: Efficient Physical-World Agents},
  author={{Tencent Hunyuan Team}},
  journal={arXiv preprint arXiv:2607.12894},
  year={2026}
}

@article{mimoembodied,
  title={{MiMo-Embodied}: {X-Embodied} Foundation Model Technical Report},
  author={Hao, Xiaoshuai and others},
  journal={arXiv preprint arXiv:2511.16518},
  year={2025}
}

@article{cosmos3,
  title={{Cosmos 3}: Omnimodal World Models for Physical {AI}},
  author={{NVIDIA}},
  journal={arXiv preprint arXiv:2606.02800},
  year={2026}
}

@article{qwenrobotnav,
  title={{Qwen-RobotNav} Technical Report: A Scalable Navigation Model Designed for an Agentic Navigation System},
  author={{Qwen Team}},
  journal={arXiv preprint arXiv:2606.18112},
  year={2026}
}

@misc{gpt6astra,
  title={{GPT-6 Astra} System Card},
  author={{OpenAI}},
  year={2026},
  howpublished={\url{https://deploymentsafety.openai.com/gpt-6-astra}}
}

@misc{gemini36flash,
  title={{Gemini 3.6 Flash} Model Card},
  author={{Google DeepMind}},
  year={2026},
  howpublished={\url{https://deepmind.google/models/model-cards/gemini-3-6-flash/}}
}

@misc{claudeopus5,
  title={{Claude Opus 5} System Card},
  author={{Anthropic}},
  year={2026},
  howpublished={\url{https://www.anthropic.com/claude-opus-5}}
}

@article{groundanything,
  title={{GroundAnything}: Reconciling Parallel Decoding with Precise Visual Grounding at Flash Speed},
  author={Yu, Qize and Fan, Lianrui and Ping, Bowen and Ding, Xini and Song, Zetian and Niu, Junbo and Wang, Kaixuan and Chen, Tianxing and Chen, Yue and He, Minghua and Wang, Yuran and Huang, Jie and Zhang, Haojun and Chen, Min and Li, Hao and Song, Wenxuan and Wu, Ruihai and Liu, Xianming and Liu, Shilong and Zhou, Shuchang and Luo, Ping and Huang, Shiyu},
  journal={arXiv preprint arXiv:2609.39600},
  year={2026},
  url={https://arxiv.org/abs/2609.39600}
}

@article{vflash,
  title={{VFlash}: Fast, Accurate Visual Planning via Flash Primitive Decoding},
  author={Chou, Yu-Cheng and Wang, Shihao and Huang, Jin and Huang, Chi-Pin and Yang, Chiao-An and Fan, Xianzhe and Wang, Jing and Li, Zhiqi and Kuang, Yuanguo and Zheng, Ruijie and Bjorck, Johan and Liu, Sifei and Su, Hang and Badki, Abhishek and Zhang, Lei and Yuille, Alan and Fan, Linxi and Kautz, Jan and Yu, Zhiding},
  journal={arXiv preprint arXiv:2611.08449},
  year={2026},
  url={https://arxiv.org/abs/2611.08449}
}

@misc{qwen35,
  title={{Qwen3.5}: Towards Native Multimodal Agents},
  author={{Qwen Team}},
  month={February},
  year={2026},
  url={https://qwen.ai/blog?id=qwen3.5}
}

@article{kimi_linear,
  title={{Kimi Linear}: An Expressive, Efficient Attention Architecture},
  author={{Kimi Team} and Zhang, Yu and Lin, Zongyu and Yao, Xingcheng and Hu, Jiaxi and Meng, Fanqing and Liu, Chengyin and Men, Xin and Yang, Songlin and others},
  journal={arXiv preprint arXiv:2510.26692},
  year={2025},
  url={https://arxiv.org/abs/2510.26692}
}

@inproceedings{maskpredict,
  title={Mask-Predict: Parallel Decoding of Conditional Masked Language Models},
  author={Ghazvininejad, Marjan and Levy, Omer and Liu, Yinhan and Zettlemoyer, Luke},
  booktitle={Conference on Empirical Methods in Natural Language Processing (EMNLP)},
  year={2019}
}

@inproceedings{mdlm,
  title={Simple and Effective Masked Diffusion Language Models},
  author={Sahoo, Subham Sekhar and Arriola, Marianne and Schiff, Yair and Gokaslan, Aaron and Marroquin, Edgar and Chiu, Justin T and Rush, Alexander and Kuleshov, Volodymyr},
  booktitle={Advances in Neural Information Processing Systems (NeurIPS)},
  year={2024}
}

@inproceedings{speculative,
  title={Fast Inference from Transformers via Speculative Decoding},
  author={Leviathan, Yaniv and Kalman, Matan and Matias, Yossi},
  booktitle={International Conference on Machine Learning (ICML)},
  year={2023}
}

@inproceedings{pix2seq,
  title={{Pix2seq}: A Language Modeling Framework for Object Detection},
  author={Chen, Ting and Saxena, Saurabh and Li, Lala and Fleet, David J. and Hinton, Geoffrey},
  booktitle={International Conference on Learning Representations (ICLR)},
  year={2022}
}

@article{kosmos2,
  title={{Kosmos-2}: Grounding Multimodal Large Language Models to the World},
  author={Peng, Zhiliang and Wang, Wenhui and Dong, Li and Hao, Yaru and Huang, Shaohan and Ma, Shuming and Wei, Furu},
  journal={arXiv preprint arXiv:2306.14824},
  year={2023}
}

@article{minigptv2,
  title={{MiniGPT-v2}: Large Language Model as a Unified Interface for Vision-Language Multi-Task Learning},
  author={Chen, Jun and Zhu, Deyao and Shen, Xiaoqian and Li, Xiang and Liu, Zechun and Zhang, Pengchuan and Krishnamoorthi, Raghuraman and Chandra, Vikas and Xiong, Yunyang and Elhoseiny, Mohamed},
  journal={arXiv preprint arXiv:2310.09478},
  year={2023}
}

@article{qwen25vl,
  title={{Qwen2.5-VL} Technical Report},
  author={Bai, Shuai and Chen, Keqin and Liu, Xuejing and Wang, Jialin and Ge, Wenbin and others},
  journal={arXiv preprint arXiv:2502.13923},
  year={2025}
}

@inproceedings{molmo,
  title={Molmo and {PixMo}: Open Weights and Open Data for State-of-the-Art Vision-Language Models},
  author={Deitke, Matt and Clark, Christopher and Lee, Sangho and Tripathi, Rohun and Yang, Yue and others},
  booktitle={IEEE/CVF Conference on Computer Vision and Pattern Recognition (CVPR)},
  year={2025}
}

@inproceedings{robopoint,
  title={{RoboPoint}: A Vision-Language Model for Spatial Affordance Prediction for Robotics},
  author={Yuan, Wentao and Duan, Jiafei and Blukis, Valts and Pumacay, Wilbert and Krishna, Ranjay and Murali, Adithyavairavan and Mousavian, Arsalan and Fox, Dieter},
  booktitle={Conference on Robot Learning (CoRL)},
  year={2024}
}

@inproceedings{roborefer,
  title={{RoboRefer}: Towards Spatial Referring with Reasoning in Vision-Language Models for Robotics},
  author={Zhou, Enshen and An, Jingkun and Chi, Cheng and Han, Yi and Rong, Shanyu and Zhang, Chi and Wang, Pengwei and Wang, Zhongyuan and Huang, Tiejun and Sheng, Lu and Zhang, Shanghang},
  booktitle={Advances in Neural Information Processing Systems (NeurIPS)},
  year={2025}
}

@inproceedings{nat,
  title={Non-Autoregressive Neural Machine Translation},
  author={Gu, Jiatao and Bradbury, James and Xiong, Caiming and Li, Victor O.K. and Socher, Richard},
  booktitle={International Conference on Learning Representations (ICLR)},
  year={2018}
}

@inproceedings{medusa,
  title={{Medusa}: Simple {LLM} Inference Acceleration Framework with Multiple Decoding Heads},
  author={Cai, Tianle and Li, Yuhong and Geng, Zhengyang and Peng, Hongwu and Lee, Jason D. and Chen, Deming and Dao, Tri},
  booktitle={International Conference on Machine Learning (ICML)},
  year={2024}
}

@article{llada,
  title={Large Language Diffusion Models},
  author={Nie, Shen and Zhu, Fengqi and You, Zebin and Zhang, Xiaolu and Ou, Jingyang and Hu, Jun and Zhou, Jun and Lin, Yankai and Wen, Ji-Rong and Li, Chongxuan},
  journal={arXiv preprint arXiv:2502.09992},
  year={2025}
}

@inproceedings{blockdiffusion,
  title={Block Diffusion: Interpolating Between Autoregressive and Diffusion Language Models},
  author={Arriola, Marianne and Gokaslan, Aaron and Chiu, Justin T. and Yang, Zhihan and Qi, Zhixuan and Han, Jiaqi and Sahoo, Subham Sekhar and Kuleshov, Volodymyr},
  booktitle={International Conference on Learning Representations (ICLR)},
  year={2025}
}

@inproceedings{lineartransformer,
  title={Transformers are {RNNs}: Fast Autoregressive Transformers with Linear Attention},
  author={Katharopoulos, Angelos and Vyas, Apoorv and Pappas, Nikolaos and Fleuret, Fran{\c{c}}ois},
  booktitle={International Conference on Machine Learning (ICML)},
  year={2020}
}

@inproceedings{gla,
  title={Gated Linear Attention Transformers with Hardware-Efficient Training},
  author={Yang, Songlin and Wang, Bailin and Shen, Yikang and Panda, Rameswar and Kim, Yoon},
  booktitle={International Conference on Machine Learning (ICML)},
  year={2024}
}

@inproceedings{deltanet,
  title={Parallelizing Linear Transformers with the Delta Rule over Sequence Length},
  author={Yang, Songlin and Wang, Bailin and Zhang, Yu and Shen, Yikang and Kim, Yoon},
  booktitle={Advances in Neural Information Processing Systems (NeurIPS)},
  year={2024}
}

@inproceedings{mamba2,
  title={Transformers are {SSMs}: Generalized Models and Efficient Algorithms Through Structured State Space Duality},
  author={Dao, Tri and Gu, Albert},
  booktitle={International Conference on Machine Learning (ICML)},
  year={2024}
}

@article{jamba,
  title={{Jamba}: A Hybrid Transformer-Mamba Language Model},
  author={Lieber, Opher and Lenz, Barak and Bata, Hofit and Cohen, Gal and Osin, Jhonathan and others},
  journal={arXiv preprint arXiv:2403.19887},
  year={2024}
}

@article{minimax01,
  title={{MiniMax-01}: Scaling Foundation Models with Lightning Attention},
  author={{MiniMax}},
  journal={arXiv preprint arXiv:2501.08313},
  year={2025}
}

@article{hinton2015kd,
  title={Distilling the Knowledge in a Neural Network},
  author={Hinton, Geoffrey and Vinyals, Oriol and Dean, Jeff},
  journal={arXiv preprint arXiv:1503.02531},
  year={2015}
}

@inproceedings{minillm,
  title={{MiniLLM}: Knowledge Distillation of Large Language Models},
  author={Gu, Yuxian and Dong, Li and Wei, Furu and Huang, Minlie},
  booktitle={International Conference on Learning Representations (ICLR)},
  year={2024}
}

@article{ppo,
  title={Proximal Policy Optimization Algorithms},
  author={Schulman, John and Wolski, Filip and Dhariwal, Prafulla and Radford, Alec and Klimov, Oleg},
  journal={arXiv preprint arXiv:1707.06347},
  year={2017}
}

@article{deepseekr1,
  title={{DeepSeek-R1}: Incentivizing Reasoning Capability in {LLMs} via Reinforcement Learning},
  author={{DeepSeek-AI}},
  journal={arXiv preprint arXiv:2501.12948},
  year={2025}
}

@inproceedings{refcoco,
  title={Modeling Context in Referring Expressions},
  author={Yu, Licheng and Poirson, Patrick and Yang, Shan and Berg, Alexander C. and Berg, Tamara L.},
  booktitle={European Conference on Computer Vision (ECCV)},
  year={2016}
}

@inproceedings{scanrefer,
  title={{ScanRefer}: {3D} Object Localization in {RGB-D} Scans Using Natural Language},
  author={Chen, Dave Zhenyu and Chang, Angel X. and Nie{\ss}ner, Matthias},
  booktitle={European Conference on Computer Vision (ECCV)},
  year={2020}
}

@inproceedings{multi3drefer,
  title={{Multi3DRefer}: Grounding Text Description to Multiple {3D} Objects},
  author={Zhang, Yiming and Gong, ZeMing and Chang, Angel X.},
  booktitle={IEEE/CVF International Conference on Computer Vision (ICCV)},
  year={2023}
}

@inproceedings{sunrgbd,
  title={{SUN RGB-D}: A {RGB-D} Scene Understanding Benchmark Suite},
  author={Song, Shuran and Lichtenberg, Samuel P. and Xiao, Jianxiong},
  booktitle={IEEE/CVF Conference on Computer Vision and Pattern Recognition (CVPR)},
  year={2015}
}

@inproceedings{blink,
  title={{BLINK}: Multimodal Large Language Models Can See but Not Perceive},
  author={Fu, Xingyu and Hu, Yushi and Li, Bangzheng and Feng, Yu and Wang, Haoyu and Lin, Xudong and Roth, Dan and Smith, Noah A. and Ma, Wei-Chiu and Krishna, Ranjay},
  booktitle={European Conference on Computer Vision (ECCV)},
  year={2024}
}

@inproceedings{cambrian,
  title={{Cambrian-1}: A Fully Open, Vision-Centric Exploration of Multimodal {LLMs}},
  author={Tong, Shengbang and Brown, Ellis and Wu, Penghao and Woo, Sanghyun and others},
  booktitle={Advances in Neural Information Processing Systems (NeurIPS)},
  year={2024}
}

@inproceedings{threedsrbench,
  title={{3DSRBench}: A Comprehensive {3D} Spatial Reasoning Benchmark},
  author={Ma, Wufei and Chen, Haoyu and Zhang, Guofeng and Chou, Yu-Cheng and Chen, Jieneng and de Melo, Celso and Yuille, Alan},
  booktitle={IEEE/CVF International Conference on Computer Vision (ICCV)},
  year={2025}
}

@inproceedings{embspatial,
  title={{EmbSpatial-Bench}: Benchmarking Spatial Understanding for Embodied Tasks with Large Vision-Language Models},
  author={Du, Mengfei and Wu, Binhao and Li, Zejun and Huang, Xuanjing and Wei, Zhongyu},
  booktitle={Annual Meeting of the Association for Computational Linguistics (ACL)},
  year={2024}
}

@article{mindcube,
  title={{MindCube}: Spatial Mental Modeling from Limited Views},
  author={Wang, Qineng and Yin, Baiqiao and Zhang, Pingyue and Zhang, Jianshu and Wang, Kangrui and Wang, Zihan and Zhang, Jieyu and Chandrasegaran, Keshigeyan and Liu, Han and Krishna, Ranjay and Xie, Saining and Wu, Jiajun and Fei-Fei, Li and Li, Manling},
  journal={arXiv preprint arXiv:2506.21458},
  year={2025}
}

@inproceedings{mmsibench,
  title={{MMSI-Bench}: A Benchmark for Multi-Image Spatial Intelligence},
  author={Yang, Sihan and Xu, Runsen and Xie, Yiman and Yang, Sizhe and Li, Mo and Lin, Jingli and Zhu, Chenming and Chen, Xiaochen and Duan, Haodong and Yue, Xiangyu and Lin, Dahua and Wang, Tai and Pang, Jiangmiao},
  booktitle={International Conference on Learning Representations (ICLR)},
  year={2026}
}

@inproceedings{robospatial,
  title={{RoboSpatial}: Teaching Spatial Understanding to {2D} and {3D} Vision-Language Models for Robotics},
  author={Song, Chan Hee and Blukis, Valts and Tremblay, Jonathan and Tyree, Stephen and Su, Yu and Birchfield, Stan},
  booktitle={IEEE/CVF Conference on Computer Vision and Pattern Recognition (CVPR)},
  year={2025}
}

@inproceedings{sat,
  title={{SAT}: Dynamic Spatial Aptitude Training for Multimodal Language Models},
  author={Ray, Arijit and Duan, Jiafei and Brown, Ellis and Tan, Reuben and Bashkirova, Dina and Hendrix, Rose and Ehsani, Kiana and Kembhavi, Aniruddha and Plummer, Bryan A. and Krishna, Ranjay and Zeng, Kuo-Hao and Saenko, Kate},
  booktitle={Conference on Language Modeling (COLM)},
  year={2025}
}

@inproceedings{vsibench,
  title={Thinking in Space: How Multimodal Large Language Models See, Remember, and Recall Spaces},
  author={Yang, Jihan and Yang, Shusheng and Gupta, Anjali W. and Han, Rilyn and Fei-Fei, Li and Xie, Saining},
  booktitle={IEEE/CVF Conference on Computer Vision and Pattern Recognition (CVPR)},
  year={2025}
}

@article{viewspatial,
  title={{ViewSpatial-Bench}: Evaluating Multi-perspective Spatial Localization in Vision-Language Models},
  author={Li, Dingming and Li, Hongxing and Wang, Zixuan and Yan, Yuchen and Zhang, Hang and Chen, Siqi and Hou, Guiyang and Jiang, Shengpei and Zhang, Wenqiao and Shen, Yongliang and Lu, Weiming and Zhuang, Yueting},
  journal={arXiv preprint arXiv:2505.21500},
  year={2025}
}

@article{egoplanbench2,
  title={{EgoPlan-Bench2}: A Benchmark for Multimodal Large Language Model Planning in Real-World Scenarios},
  author={Qiu, Lu and Chen, Yi and Ge, Yuying and Ge, Yixiao and Shan, Ying and Liu, Xihui},
  journal={arXiv preprint arXiv:2412.04447},
  year={2024}
}

@article{geminirobotics,
  title={Gemini Robotics: Bringing {AI} into the Physical World},
  author={{Gemini Robotics Team}},
  journal={arXiv preprint arXiv:2503.20020},
  year={2025}
}

@inproceedings{robovqa,
  title={{RoboVQA}: Multimodal Long-Horizon Reasoning for Robotics},
  author={Sermanet, Pierre and Ding, Tianli and Zhao, Jeffrey and Xia, Fei and others},
  booktitle={IEEE International Conference on Robotics and Automation (ICRA)},
  year={2024}
}

@inproceedings{vlabench,
  title={{VLABench}: A Large-Scale Benchmark for Language-Conditioned Robotics Manipulation with Long-Horizon Reasoning Tasks},
  author={Zhang, Shiduo and Xu, Zhe and Liu, Peiju and Yu, Xiaopeng and Li, Yuan and Gao, Qinghui and Fei, Zhaoye and Yin, Zhangyue and Wu, Zuxuan and Jiang, Yu-Gang and Qiu, Xipeng},
  booktitle={IEEE/CVF International Conference on Computer Vision (ICCV)},
  year={2025}
}

@inproceedings{r2r,
  title={Vision-and-Language Navigation: Interpreting Visually-Grounded Navigation Instructions in Real Environments},
  author={Anderson, Peter and Wu, Qi and Teney, Damien and Bruce, Jake and Johnson, Mark and S{\"u}nderhauf, Niko and Reid, Ian and Gould, Stephen and van den Hengel, Anton},
  booktitle={IEEE/CVF Conference on Computer Vision and Pattern Recognition (CVPR)},
  year={2018}
}

@inproceedings{vlnce,
  title={Beyond the Nav-Graph: Vision-and-Language Navigation in Continuous Environments},
  author={Krantz, Jacob and Wijmans, Erik and Majumdar, Arjun and Batra, Dhruv and Lee, Stefan},
  booktitle={European Conference on Computer Vision (ECCV)},
  year={2020}
}

@inproceedings{rxr,
  title={Room-Across-Room: Multilingual Vision-and-Language Navigation with Dense Spatiotemporal Grounding},
  author={Ku, Alexander and Anderson, Peter and Patel, Roma and Ie, Eugene and Baldridge, Jason},
  booktitle={Conference on Empirical Methods in Natural Language Processing (EMNLP)},
  year={2020}
}

@inproceedings{hm3dovon,
  title={{HM3D-OVON}: A Dataset and Benchmark for Open-Vocabulary Object Goal Navigation},
  author={Yokoyama, Naoki and Ramrakhya, Ram and Das, Abhishek and Batra, Dhruv and Ha, Sehoon},
  booktitle={IEEE/RSJ International Conference on Intelligent Robots and Systems (IROS)},
  year={2024}
}

@article{erqaplus,
  title={{ERQA-Plus}: A Diagnostic Benchmark for Reasoning in Embodied {AI}},
  author={Yang, Hong and Fernando, Basura},
  journal={arXiv preprint arXiv:2606.17639},
  year={2026}
}

@inproceedings{roboafford,
  title={{RoboAfford}: A Dataset and Benchmark for Enhancing Object and Spatial Affordance Learning in Robot Manipulation},
  author={Tang, Yingbo and Zhang, Lingfeng and Zhang, Shuyi and Zhao, Yinuo and Hao, Xiaoshuai},
  booktitle={Proceedings of the 33rd ACM International Conference on Multimedia},
  pages={12706--12713},
  year={2025}
}

@inproceedings{vabench,
  title={From Seeing to Doing: Bridging Reasoning and Decision for Robotic Manipulation},
  author={Yuan, Yifu and Cui, Haiqin and Chen, Yibin and Dong, Zibin and Ni, Fei and Kou, Longxin and Liu, Jinyi and Li, Pengyi and Zheng, Yan and Hao, Jianye},
  booktitle={International Conference on Learning Representations (ICLR)},
  year={2026}
}

@misc{wilddet3d,
  title={{WildDet3D}: Scaling Promptable {3D} Detection in the Wild},
  author={Huang, Weikai and Zhang, Jieyu and Li, Sijun and Duan, Jiafei and Cheng, Yunqian and Cho, Jaemin and Wallingford, Matthew and Soraki, Rustin and Kim, Chris Dongjoo and Liu, Shuo and others},
  year={2026}
}

@inproceedings{yang2026focus,
  title={{FOCUS}: Unified vision-language modeling for interactive editing driven by referential segmentation},
  author={Yang, Fan and Zhu, Yousong and Li, Xin and Zhan, Yufei and Zhao, Hongyin and Zheng, Shurong and Wang, Yaowei and Tang, Ming and Wang, Jinqiao},
  booktitle={Advances in Neural Information Processing Systems},
  volume={38},
  pages={33408--33437},
  year={2025}
}

@article{yang2026tracevision,
  title={{TraceVision}: Trajectory-Aware Vision-Language Model for Human-Like Spatial Understanding},
  author={Yang, Fan and Zheng, Shurong and Zhao, Hongyin and Zhan, Yufei and Li, Xin and Zhu, Yousong and Zhao, Chaoyang and Tang, Ming and Wang, Jinqiao},
  journal={arXiv preprint arXiv:2602.19768},
  year={2026}
}

@article{yang2026seg,
  title={{Seg-LLaVA}: Empowering pixel-level understanding with large vision language model},
  author={Yang, Fan and Zhu, Yousong and Zhan, Yufei and Zhao, Hongyin and Li, Xin and Wang, Yaowei and Tang, Ming and Ning, Xin and Wang, Jinqiao},
  journal={Pattern Recognition},
  pages={113560},
  year={2026},
  publisher={Elsevier}
}

@inproceedings{yang2026genesis,
  title={{Genesis}: Visual Augmentation Primitives for Multimodal Chain-of-Thought Reasoning},
  author={Yang, Fan and Chen, Lifeng and Wang, Yipu and Wang, Han and Chen, Feilong and Chen, Zhiyang and Ma, Yidong and Zhao, Chaoyang and Jiang, Hanqi and Chen, Yibo and others},
  booktitle={Proceedings of the 2026 Conference on Empirical Methods in Natural Language Processing},
  pages={53310--53328},
  year={2026}
}

@article{wang2025towards,
  title={Towards cross-view point correspondence in vision-language models},
  author={Wang, Yipu and Ji, Yuheng and Liu, Yuyang and Zhou, Enshen and Yang, Ziqiang and Tian, Yuxuan and Qin, Ziheng and Liu, Yue and Tan, Huajie and Chi, Cheng and others},
  journal={arXiv preprint arXiv:2512.04686},
  year={2025}
}

@article{chen2023xllm,
  title={{X-LLM}: Bootstrapping Advanced Large Language Models by Treating Multi-Modalities as Foreign Languages},
  author={Chen, Feilong and Han, Minglun and Zhao, Haozhi and Zhang, Qingyang and Shi, Jing and Xu, Shuang and Xu, Bo},
  journal={arXiv preprint arXiv:2305.04160},
  year={2023},
  doi={10.48550/arXiv.2305.04160},
  url={https://arxiv.org/abs/2305.04160}
}

@inproceedings{chen2021gog,
  title={{GoG}: Relation-aware Graph-over-Graph Network for Visual Dialog},
  author={Chen, Feilong and Chen, Xiuyi and Meng, Fandong and Li, Peng and Zhou, Jie},
  booktitle={Findings of the Association for Computational Linguistics: ACL-IJCNLP 2021},
  pages={230--243},
  year={2021},
  publisher={Association for Computational Linguistics},
  doi={10.18653/v1/2021.findings-acl.20},
  url={https://aclanthology.org/2021.findings-acl.20/}
}

@inproceedings{chen2021learningground,
  title={Learning to Ground Visual Objects for Visual Dialog},
  author={Chen, Feilong and Chen, Xiuyi and Xu, Can and Jiang, Daxin},
  booktitle={Findings of the Association for Computational Linguistics: EMNLP 2021},
  pages={1081--1091},
  year={2021},
  publisher={Association for Computational Linguistics},
  doi={10.18653/v1/2021.findings-emnlp.93},
  url={https://aclanthology.org/2021.findings-emnlp.93/}
}
}
\clearpage
\label{page:supplement}
\setcounter{page}{1}
\renewcommand{\thepage}{S\arabic{page}}
\maketitlesupplementary
\appendix
\etocdepthtag.toc{mtappendix}
\newcommand{\appcite}[1]{\citep{#1}}
\newcommand{\appMainPBASection}{\ref{sec:pba}}

This supplement follows the appendix references in the submitted main paper. Appendix~\ref{app:repr} defines the representation; Appendices~\ref{app:data} and~\ref{app:training} give data and training settings. Appendix~\ref{app:mopd} covers distillation and training diagnostics; Appendix~\ref{app:protocols} gives evaluation and timing protocols. Appendices~\ref{app:pba} and~\ref{app:decoding} detail PBA and decoding, Appendix~\ref{app:ablation} presents ablation settings and analyses, and Appendix~\ref{app:examples} provides visual examples.

{\small\hypersetup{linkcolor=black}
\etocsettagdepth{mtmain}{none}
\etocsettagdepth{mtappendix}{subsection}
\etocsettocstyle{\vspace{6pt}\noindent{\large\textbf{Contents}}\par\vspace{3pt}\hrule\vspace{5pt}}{\vspace{3pt}\hrule\vspace{8pt}}
\etocsetstyle{section}{}{\vspace{3pt}}{\noindent\textbf{\etocthenumber\kern1em\etocname}\hfill\textbf{\etocpage}\par}{}
\etocsetstyle{subsection}{}{}{\noindent\hspace{1.2em}\etocthenumber\kern1em\etocname~\dotfill~\etocpage\par}{}
\tableofcontents
}

\section{Primitive Representation}
\label{app:repr}

This appendix describes the primitive representation.

\subsection{Primitive Types and Control Tags}
\label{app:blocks}
A 2D box is written as \texttt{<bbox2d>}, followed by four coordinate tokens and \texttt{</bbox2d>}. Other primitives follow the same format, with the first token specifying the type and coordinate layout. For trajectories, the length comes from the preceding waypoint count or a task-prescribed count, such as the eight-waypoint evaluation prompt in Appendix~\ref{app:protocols:inference}. Thus the coordinate layout is known before the group is predicted. Table~\ref{tab:blocks} lists the supported types.

\begin{table}[h]
\centering
\caption{\textbf{Primitive types.} Each primitive is wrapped in paired control tags; $m_\sigma$ is its coordinate count. Coordinates use the shifted readouts in Appendix~\ref{app:pba:train}; the closing tag is handled by causal continuation after replay during generation. Trajectory length $2N$ is determined before prediction.}
\label{tab:blocks}
\footnotesize
\setlength{\tabcolsep}{4pt}
\begin{tabular}{@{}llll@{}}
\toprule
Primitive & Begins with & Parameters & $m_\sigma$ \\
\midrule
Keypoint & \texttt{<point>} & $(x,y)$ & 2 \\
2D box & \texttt{<bbox2d>} & $(x_1,y_1,x_2,y_2)$ & 4 \\
3D box & \texttt{<bbox3d>} & $(x,y,z,w,h,l,r_1,r_2,r_3)$ & 9 \\
Grasp & \texttt{<grasp pose>} & $(x,y,\theta)$ & 3 \\
Trajectory & \texttt{<trajectory>} & $(x_1,y_1,\ldots,x_N,y_N)$ & $2N$ \\
\bottomrule
\end{tabular}
\end{table}

\subsection{Coordinate Vocabulary}
\label{app:training:vocab}
All models extend the base Qwen3.5 tokenizer (248{,}077 entries) offline. The first block adds 1{,}015 entries: the 1{,}001 coordinate tokens \texttt{<0>}--\texttt{<1000>}, the PBA mask token \texttt{<text\_mask>}, and legacy grounding tags. The tags in Table~\ref{tab:blocks} are appended after this block. Coordinate IDs are contiguous and shared across scales. New input-embedding and output-projection rows are initialized to the mean of the existing rows; existing rows are copied unchanged. This preserves their parameters, rather than the probabilities after softmax over the expanded vocabulary.

\subsection{Coordinate Normalization}
\label{app:repr:norm}
2D coordinates of points, boxes, and trajectories are integers in $[0,1000]$ on both image axes. Grasp poses use a contact point $(x,y)$ and the gripper angle $\theta\in[0^\circ,180^\circ]$ mapped linearly to $[0,1000]$. Trajectories emit the waypoint count $N$ before \texttt{<trajectory>}, followed by $2N$ coordinate tokens. This holds for MolmoAct-Trace, whose answers carry a \texttt{num\_points} field.

The 3D detection training prompt expresses boxes in the first input frame's camera coordinates. Referring evaluation may instead select a frame explicitly; its output-frame convention is specified in Appendix~\ref{app:protocols:3d}. The nine parameters are center $(x,y,z)$ and size $(w,h,l)$ in meters, and Euler angles $(r_1,r_2,r_3)=(\mathrm{yaw},\mathrm{roll},\mathrm{pitch})$ in radians. Each parameter is mapped linearly from a fixed range to $[0,1000]$ and clipped at the endpoints. The ranges are set from 28{,}670 training boxes with a small margin: $x\in[-9,9]$, $y\in[-5,3]$, $z\in[-5,9]$, $w\in[0,5]$, $h,l\in[0,6]$, $r_1,r_3\in[-\pi,\pi]$, and $r_2\in[-\pi/2,\pi/2]$. Evaluation inverts the same mapping; the grounding reward uses circular distance for its angle-bin terms.

Numeric mentions in ordinary text and user-provided coordinates remain visible. Masking applies to assistant-side structured coordinate spans, including those inside grounded reasoning, and not to arbitrary numeric strings. These spans use the training alignment of Appendix~\ref{app:pba:train} and decoding procedure of Appendix~\ref{app:decoding}.

Figure~\ref{fig:task_overview} illustrates how these representations are used across tasks; annotated training examples are shown separately in Appendix~\ref{app:examples}.
\section{Supervised Training Data}
\label{app:data}

This appendix describes the supervised training data and shows examples of every task family. All four task families (visual grounding primitives, spatial question answering, egocentric interaction, and navigation) are stored in the unified language-and-primitive representation of Appendix~\ref{app:repr}.

\subsection{Data Composition}
\label{app:data:composition}
\begin{figure*}[t]
\centering
\includegraphics[width=0.99\linewidth]{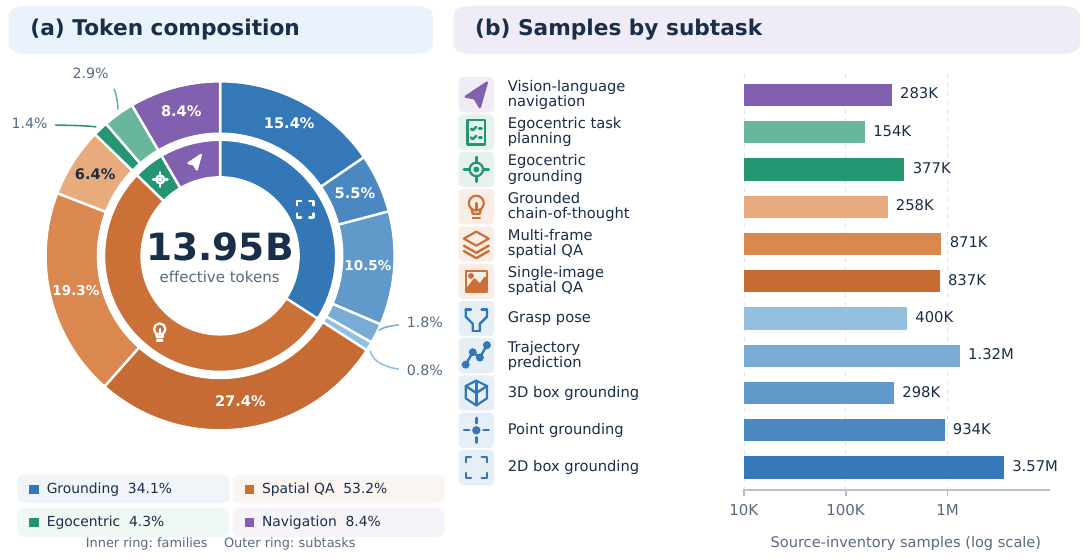}
\caption{\textbf{Composition of the 13.95B-token supervised training data.} \caphead{famgrd}{(a) Token composition:} the inner ring gives the token share of each task family and the outer ring splits each family into its subtasks. Outer-ring percentages are shares of all effective tokens; the key below lists family totals. \caphead{famnav}{(b) Samples by subtask:} number of samples per subtask on a logarithmic scale, colored as in (a). Grounding contributes the most samples, whereas spatial QA contributes the most tokens because of its multi-frame inputs.}
\label{fig:corpus}
\end{figure*}

Table~\ref{tab:data_corpus} and Figure~\ref{fig:corpus} summarize the supervised-data inventory: 75 source sets, 9.31M samples, and 13.95B tokens. The four task families also define the teachers of Spatial MOPD (Appendix~\ref{app:mopd}). Each converted example is assigned to one family according to its intended training capability. Examples of all task families are provided in Appendix~\ref{app:examples}.

\paragraph{Counting convention.} The source-level statistics file records 9{,}306{,}251 sample rows, 7{,}466 overlength samples (0.08\%), and 13{,}949{,}703{,}196 effective tokens across the 75 sets. Token counts include instruction, response, and visual tokens with the extended coordinate vocabulary; effective-token counts exclude samples exceeding the 16{,}384-token length limit. PixMo-Points and OpenImages V6 use fixed 35\% and 5\% subsets, respectively. Table entries are rounded independently. These inventory statistics describe the prepared sources; run-level packing and training times are reported separately in Appendix~\ref{app:training:sft}.

\begin{table*}[t]
\centering
\caption{\textbf{Supervised-data inventory by task family.} \caphead{famgrd}{Visual grounding primitives,} \caphead{famqa}{spatial reasoning QA,} \caphead{famego}{egocentric interaction,} and \caphead{famnav}{navigation} also define the GRPO teacher families. Each row lists source sets for one subtask; RefCOCO/+/g counts as three sets. Samples are source-inventory counts and tokens are effective-token counts, including visual tokens, under the convention in Appendix~\ref{app:data:composition}. Family rows give token totals and use the colors of Fig.~\ref{fig:corpus}.}
\label{tab:data_corpus}
\footnotesize
\setlength{\tabcolsep}{4pt}
\renewcommand{\arraystretch}{1.1}
\begin{tabularx}{\linewidth}{@{}
  >{\raggedright\arraybackslash}p{0.205\linewidth}
  >{\raggedright\arraybackslash}X
  r r@{}}
\toprule
Subtask & Sources & Samples & Tokens \\
\midrule
\multicolumn{3}{@{}l}{\textcolor{famgrd}{\textbf{\textit{Visual grounding primitives}}}} & \textit{4.76B} \\
\quad 2D box grounding
& COCO, V3Det, OpenImages V6$^{\dagger}$, PACO, EgoObjects, BDD100K, nuImages, MOT17/20Det, OWDOD, RefCOCO/+/g, gRefCOCO, RoboAfford~\appcite{roboafford}, HumanParts, HumanRef \newline \footnotesize(17 sets)
& 3.57M & 2.15B \\
\quad Point grounding
& PixMo-Points$^{\dagger}$, CoSyn-Point \newline \footnotesize(2 sets)
& 0.93M & 0.76B \\
\quad 3D box grounding
& ScanNet det/desc/temporal, WildDet3D~\appcite{wilddet3d} \newline \footnotesize(4 sets)
& 0.30M & 1.47B \\
\quad Trajectory prediction
& MolmoAct-Trace \newline \footnotesize(1 set)
& 1.32M & 0.26B \\
\quad Grasp pose
& Grasp-Anything++ \newline \footnotesize(1 set)
& 0.40M & 0.12B \\
\midrule
\multicolumn{3}{@{}l}{\textcolor{famqa}{\textbf{\textit{Spatial reasoning QA}}}} & \textit{7.43B} \\
\quad Single-image spatial QA
& VSI, MindCube, ScanNet-QA, EmbSpatial, LLaVA-Hound, SenseNova-SI, Spatial-MLLM, ViCA \newline \footnotesize(20 sets)
& 0.84M & 3.83B \\
\quad Multi-frame spatial QA
& SenseNova-12f, SPAR-12f \newline \footnotesize(11 sets)
& 0.87M & 2.70B \\
\quad Grounded chain-of-thought
& Mixed-150k, Norm-200k, SenseNova-CoT, Nav-CoT, ViCA-CoT \newline \footnotesize(5 sets)
& 0.26M & 0.90B \\
\midrule
\multicolumn{3}{@{}l}{\textcolor{famego}{\textbf{\textit{Egocentric interaction}}}} & \textit{0.60B} \\
\quad Egocentric task planning
& ShareRobot-Planning \newline \footnotesize(1 set)
& 0.15M & 0.41B \\
\quad Egocentric grounding
& FSD-Robot spatial/traj, FSD-COCO, RoboPoint, ShareRobot affordance/trajectory, RefSpatial \newline \footnotesize(7 sets)
& 0.38M & 0.19B \\
\midrule
\multicolumn{3}{@{}l}{\textcolor{famnav}{\textbf{\textit{Navigation}}}} & \textit{1.18B} \\
\quad Vision-language navigation
& StreamVLN-92K, DAgger-v2-RxR, DAgger-iter2/3, ScaleVLN, EnvDrop \newline \footnotesize(6 sets)
& 0.28M & 1.18B \\
\midrule
\textbf{Total} & 75 source sets & \textbf{9.31M} & \textbf{13.95B} \\
\bottomrule
\end{tabularx}
\par\vspace{2pt}
\raggedright\footnotesize $^{\dagger}$Fixed sampled subsets: PixMo-Points 35\%, OpenImages V6 5\%.
\end{table*}

\begin{figure*}[t]
\centering
\includegraphics[width=0.99\linewidth]{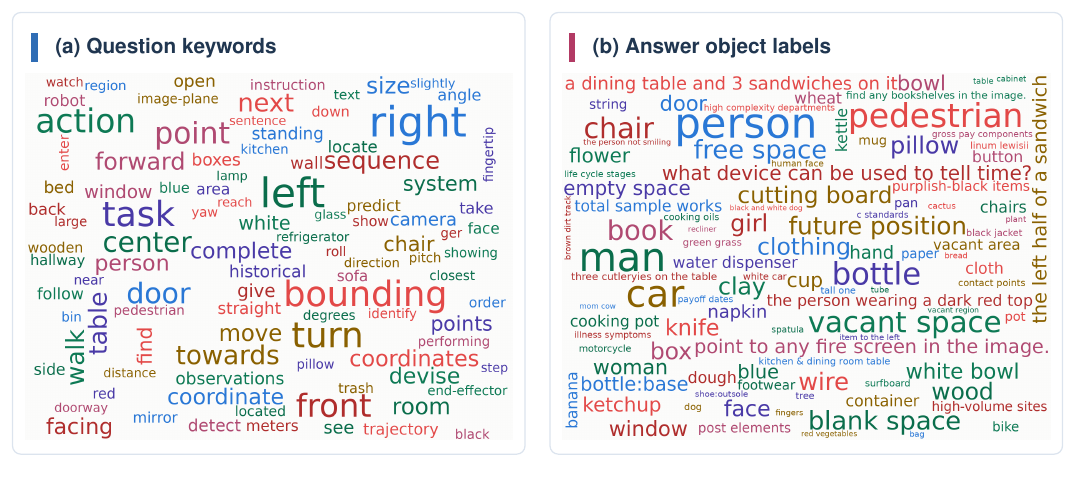}
\caption{\textbf{Word clouds of the supervised training data.} \caphead{gpblue}{(a) Question keywords} from the user side of every source set, with formatting boilerplate and stop words removed. \caphead{gppink}{(b) Answer object labels} from assistant answers; each source contributes its top-15 labels normalized to its most frequent label, so detection-scale sources do not dominate. Word area is proportional to frequency.}
\label{fig:clouds}
\end{figure*}
\begin{figure*}[t]
\centering
\includegraphics[width=\linewidth]{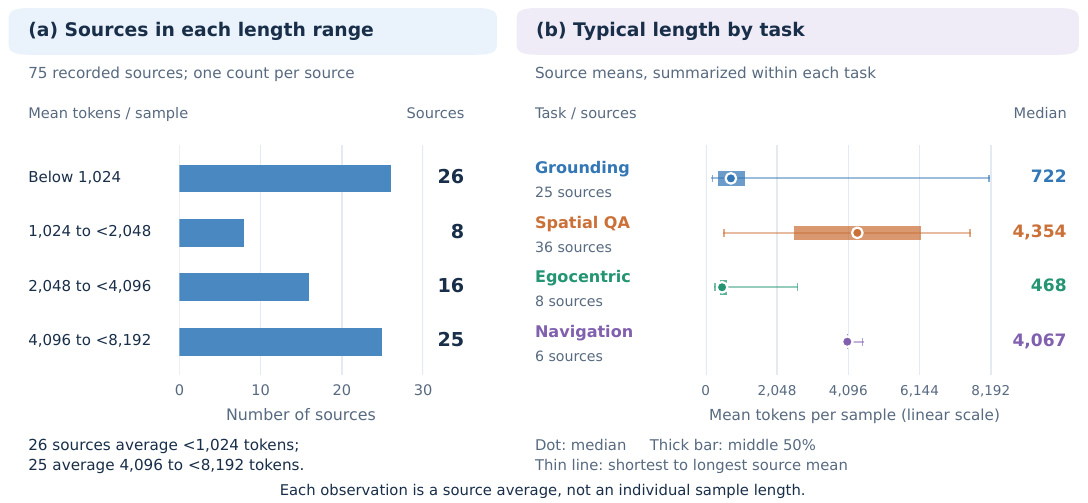}
\caption{\textbf{Reading the source-length inventory.} (a) Number of recorded source entries in four explicit ranges of mean effective tokens per retained sample; ranges include the lower boundary and exclude the upper boundary. (b) Four task-family summaries on a linear token axis. Dots and printed values show the median source mean, thick bars span the middle 50\% (25th--75th percentiles), and thin lines span the minimum to maximum. Quartiles use linear interpolation and each source entry has equal weight. These ranges are descriptive, not confidence intervals. Tokens include visual inputs; this is neither a per-sample length distribution nor a training-throughput measurement.}
\label{fig:inventory_analysis}
\end{figure*}

\paragraph{Variation across data sources.}
Figure~\ref{fig:inventory_analysis} summarizes the 75 entries in the source inventory. For each entry, the mean length is its effective-token count divided by its retained sample count (source rows minus overlength samples). Each entry receives equal weight, including separately recorded shards of a dataset. Means range from approximately 195 to 8{,}140 tokens. Of the 75 entries, 26 average fewer than 1{,}024 tokens per sample, and 25 average between 4{,}096 and 8{,}192 tokens. The median source mean is approximately 722 tokens for grounding, 4{,}354 for spatial QA, 468 for egocentric tasks, and 4{,}067 for navigation. These summaries describe differences between sources; they do not determine the length distribution of individual samples.

\subsection{Construction Details}
\label{app:data:construction}

\paragraph{Grounding primitives.}
Detection and referring sources are converted to the primitive formats and normalization of Appendix~\ref{app:repr}. Multi-frame 3D sources are reframed to at most 12 frames per sample: frames referenced by the question are always kept, and the remaining slots are filled by uniform sampling, so that long multi-frame samples fit the packing length.

\paragraph{Spatial question answering.} Single-image and multi-frame spatial questions ask about distances, relative positions, viewpoint changes, and the order in which objects appear. Multi-frame samples from SenseNova and SPAR keep up to 12 frames; Fig.~\ref{fig:qual_multiframe} shows three frames per sample with the question above and the annotated answer below.

\paragraph{Egocentric interaction.} Egocentric samples localize where a person or robot will act next (next-interaction points and boxes, fingertip trajectories), include egocentric grounding in robot views (spatial, affordance, and placement points and trajectories), and ask for step-by-step task plans, all expressed with the same primitives as grounding (Fig.~\ref{fig:qual_ego}).

\subsection{Grounded Chain-of-Thought}
\label{app:data:cot}
Mixed-150k, Norm-200k, SenseNova-CoT, Nav-CoT, and ViCA-CoT (257{,}729 samples, 0.90B tokens) are built in two sequential stages: an initial CoT draft is generated and reviewed first, and spatial coordinates are then added as grounding annotations to selected drafts. We distinguish the initial CoT draft from the resulting grounded CoT used for training. Table~\ref{tab:cot_stats} gives the counts. Mixed-150k is a mixed set of questions from ViCA-322K, SPAR-7M, Spatial-MLLM, EmbSpatial, and MindCube; Norm-200k is drawn from more than 20 subsets of the supervised mixture, excluding images already used elsewhere in the CoT sets.
\emph{Step 1, CoT generation and review.} For each question, Qwen3.8-Flash receives the images, the question, and the annotated answer, and writes the observation and reasoning that lead to that answer, with a category-specific instruction for each of eight question categories. Drafts that leak meta-instructions or fall outside a length range are regenerated up to twice. A judge model, RynnBrain-1.1-122B-A10B, sees the same images and flags drafts that are unreasonable, hallucinate content, or omit required steps; flagged drafts are regenerated once with the judge's feedback. The answer sentence is appended programmatically, so the final answer always equals the annotation.
\emph{Step 2, coordinate augmentation.} After the initial reasoning has been generated and reviewed, selected drafts are augmented with spatial primitives. For the 73{,}617 single-image samples of Mixed-150k, Norm-200k, and SenseNova-CoT, Qwen3.7-Plus localizes one to four question-relevant objects. A rewriting pass (Qwen3.7-Plus, Qwen3.6-Plus, and Qwen3.5-397B-A17B in rotation) organizes the response into analysis, localization, and reasoning steps, referring to the localized objects through \texttt{<bbox2d>} or \texttt{<point>} primitives. The inserted coordinates provide visual references for the already generated reasoning. Coordinate-bearing passages in the final training examples therefore reflect this subsequent grounding stage, rather than the initial CoT drafting stage. The annotated final answer is appended separately. Quality checks require references to remain within the localized object set, coordinates to remain consistent with the localization output, and the rewrite to exclude the final answer sentence. When the answer object is localized, its box must achieve IoU of at least $0.5$ against the annotation. Rewrites that fail these checks fall back to the Step-1 reasoning. Nav-CoT and ViCA-CoT retain the Step-1 reasoning without added primitives. Figure~\ref{fig:qual_cot_dialogue} shows the final coordinate-augmented training examples, rather than the initial CoT drafts.

\begin{table}[h]
\centering
\caption{\textbf{Grounded chain-of-thought statistics.} \emph{Pass} and \emph{Retry} count Step-1 drafts accepted by the judge directly or after one feedback regeneration; \emph{Final} is the number of training samples (multi-turn sets are merged into dialogues). \emph{Grounded} counts samples whose reasoning contains primitives after Step 2.}
\label{tab:cot_stats}
\footnotesize
\setlength{\tabcolsep}{3pt}
\begin{tabular}{@{}lrrrr@{}}
\toprule
Set & Pass & Retry & Final & Grounded \\
\midrule
Mixed-150k & 117{,}503 & 5{,}708 & 123{,}100 & 22{,}246 \\
Norm-200k & 75{,}758 & 2{,}038 & 77{,}796 & 42{,}508 \\
SenseNova-CoT & 40{,}541 & 6{,}296 & 46{,}837 & 6{,}853 \\
Nav-CoT$^{*}$ & 66{,}311 & 1{,}054 & 9{,}010 & 0 \\
ViCA-CoT$^{*}$ & 6{,}344 & 341 & 986 & 0 \\
\midrule
Total & & & 257{,}729 & 71{,}607 \\
\bottomrule
\end{tabular}
\par\vspace{2pt}
\raggedright\footnotesize $^{*}$Pass/Retry count dialogue turns, merged into multi-turn samples.
\end{table}

For Mixed-150k, the recorded final set contains 111 fewer samples than Pass plus Retry. These are separate draft-acceptance and final-set counts; the table does not attribute this difference to a particular filtering step.

Of the 73{,}617 samples considered in Step 2, 2{,}010 keep the Step-1 reasoning: 1{,}383 judged unsuitable for grounding, 459 localization or rewriting failures, 108 below the IoU threshold, 54 with coordinate drift, and 6 containing the answer sentence.

\subsection{Navigation Data}
Vision-language navigation samples are multi-turn dialogues built from Habitat episodes. The system prompt defines the discrete action space (turn left or right by $15^\circ$, move forward by $25$\,cm, stop); the first user turn gives the instruction and the current egocentric frame, each later user turn adds a new frame, and every assistant turn is the next action sequence written with arrow symbols, for example $\uparrow\uparrow\uparrow\uparrow$. The supervised target is therefore the annotated action sequence of each step, the same output format used in closed-loop evaluation (Appendix~\ref{app:protocols:nav}). Figure~\ref{fig:qual_navigation} shows three observations per episode with the instruction above and the annotated action sequence below.

\subsection{Quality Control}
Every conversion is audited automatically. The audit checks container pairing, that the inner layer of every container consists solely of coordinate tokens, that no sample crosses a packing boundary mid-primitive, and that instruction-side prefill templates match the answer format. Projections used to derive 3D supervision from motion-capture or annotated 2D data are verified by enrichment tests, for example checking that projected contact points concentrate in the annotated interaction intervals rather than uniformly over time.

\FloatBarrier
\section{Training Configuration}
\label{app:training}

This appendix lists the supervised fine-tuning setup; the Spatial MOPD configuration is in Appendix~\ref{app:training:mopd}.

\subsection{Initialization}
\label{app:training:init}
All scales start from the public Qwen3.5 checkpoint of the corresponding size with the vocabulary extension in Appendix~\ref{app:training:vocab}. Here, ``grounding-adapted'' denotes this interface extension: original weights are copied unchanged, and new embedding and output rows are initialized to the mean of the existing rows. There is no additional grounding-training stage before the joint SFT described here. This initialization statement does not characterize the base model's pretraining data.

\subsection{Supervised Fine-Tuning Hyperparameters}
\label{app:training:sft}
Table~\ref{tab:sft_hparams} lists the configured optimizer, schedule, and input limits. The epoch setting is one, and sequence packing uses a maximum length of 16{,}384. Global batch size counts packed sequences, rather than source examples; each packed sequence may contain multiple examples. Table~\ref{tab:sft_parallel} records the per-scale topology and wall-clock times. The supervised corpus comprises 9.31M samples and 13.95B tokens, as reported in the main paper; its composition and counting convention are given in Appendix~\ref{app:data:composition}. Each image contributes at most 1{,}024 visual tokens.

\begin{table}[h]
\centering
\caption{\textbf{Supervised fine-tuning configuration}, shared by the 4B, 9B, and 27B models.}
\label{tab:sft_hparams}
\footnotesize
\setlength{\tabcolsep}{3pt}
\begin{tabularx}{\linewidth}{@{}>{\raggedright\arraybackslash}p{0.40\linewidth}>{\raggedright\arraybackslash}X@{}}
\toprule
Item & Setting \\
\midrule
Initialization & Qwen3.5 with extended vocabulary \\
Learning rate & $1\times10^{-5}$, cosine decay to $1\times10^{-6}$ \\
Warmup fraction & $5\%$ \\
Configured epochs & 1 \\
Sequence packing & 16{,}384, bin packing \\
Optimizer & AdamW, $\beta{=}(0.9,0.95)$ \\
Weight decay / grad clip & 0.1 / 1.0 \\
Precision & BF16, distributed optimizer \\
Visual tokens per image & up to 1{,}024 \\
Random seed & 42 \\
\bottomrule
\end{tabularx}
\end{table}

\begin{table}[h]
\centering
\caption{\textbf{Reported run configuration and training time per scale.} Global batch size counts packed sequences and equals micro-batch $\times$ data-parallel degree $\times$ gradient-accumulation steps.}
\label{tab:sft_parallel}
\footnotesize
\setlength{\tabcolsep}{3pt}
\begin{tabular}{lccc}
\toprule
 & 4B & 9B & 27B \\
\midrule
Nodes & 2 & 4 & 8 \\
Total GPUs & 16 & 32 & 64 \\
Tensor / pipeline parallel & 2 / 2 & 1 / 1 & 2 / 1 \\
Data-parallel degree & 4 & 32 & 32 \\
Micro-batch size & 1 & 1 & 1 \\
Gradient-accumulation steps & 8 & 1 & 2 \\
Sequence parallel & \checkmark & -- & \checkmark \\
Global batch size & 32 & 32 & 64 \\
Wall-clock time & 27.5 h & 27.8 h & 36.0 h \\
\bottomrule
\end{tabular}
\end{table}

\section{Spatial Multi-Teacher On-Policy Distillation}
\label{app:mopd}

This appendix describes Spatial MOPD: supervision positions, teacher training, the two distillation stages, configuration, and training dynamics.

\subsection{Supervision Positions and Contexts}
\label{app:mopd:positions}
\paragraph{Primitive supervision positions $\mathcal G(u)$.}
For a primitive-supervision sample $u$, $\mathcal G(u)$ collects the output positions that predict coordinates, using Eq.~\ref{eq:app_shift}: the position of $B$ and the first $m_\sigma-1$ mask positions. All of these coordinate readouts use PBA with $\mathcal Q_\sigma=\{s_\sigma-1,\ldots,e_\sigma-1\}$, including the opening-tag input row that predicts $c_1$. The context $c_t$ includes the visual input, instruction, permitted preceding context, known opening tag, and entire current mask block; it excludes current ground-truth coordinates, $E$, and later tokens. Teacher and student use identical input tokens, prediction positions, and visibility for each KL term.

\paragraph{Generated positions $\mathcal A(y)$.}
For a student rollout $y\sim\pi_\theta(\cdot\mid u)$, $\mathcal A(y)$ collects its language, control-tag, and coordinate prediction positions. Each coordinate decision is included once, at its actual output position. Replayed opening-tag and coordinate inputs are not counted as new decisions. The closing-tag decision is counted once, using the final-coordinate replay output. Coordinate groups use the masked prediction layout above; subsequent causal prefixes include the selected coordinates written by replay. Both training and inference retain causal visibility outside primitives, as specified in Appendix~\ref{app:pba:train}.

\subsection{Teacher Training with GRPO}
\label{app:mopd:grpo}
Each task teacher $\pi_{\phi_f}$ is initialized from the supervised checkpoint $\pi_{\mathrm{SFT}}$ and trained with GRPO~\appcite{shao2024deepseekmath} on its task family $f$. For an instruction $u \sim \mathcal D_f$, a group of $G$ rollouts $\{y_i\}_{i=1}^{G} \sim \pi_{\phi_f}(\cdot \mid u)$ is collected, and the objective is
\begin{equation}
\begin{aligned}
J(\phi_f)=\mathbb E\Bigg[&\frac1G\sum_{i=1}^G\frac1{|\mathcal A(y_i)|}\sum_{t\in\mathcal A(y_i)}\\
&\min\!\Big(z_{i,t}\hat A_i,\\
&\qquad\mathrm{clip}(z_{i,t},1-\epsilon_-,1+\epsilon_+)\hat A_i\Big)\\
&-\beta D_{\mathrm{KL}}\big(\pi_{\phi_f}\,\Vert\,\pi_{\mathrm{SFT}}\big)\Bigg].
\end{aligned}
\label{eq:app_grpo}
\end{equation}
where $z_{i,t} = \pi_{\phi_f}(y_{i,t} \mid c_{i,t}) / \pi_{\mathrm{old}}(y_{i,t} \mid c_{i,t})$ is the importance ratio to the rollout policy, and the group-relative advantage is
\begin{equation}
\hat A_i
=
\frac{r_i - \operatorname{mean}_j r_j}{\operatorname{std}_j r_j + \delta},
\label{eq:app_grpo_adv}
\end{equation}
with $r_i$ the task-family reward of rollout $y_i$. The reference KL with weight $\beta$ anchors each teacher to the shared supervised initialization, which preserves the common interface across teachers. Rollouts use the procedure in Appendix~\ref{app:decoding}. Log-probability recomputation must reproduce both its masked coordinate queries and its replayed causal contexts for $E$ and later targets; matching the span mask alone is insufficient.

\paragraph{Task-family rewards.}
Every reward combines a format term with a task term. \textbf{Grounding} scores each coordinate in the normalized bin space: a 2D box receives $0.5\,\mathrm{IoU}$ plus $0.5$ times the mean per-coordinate accuracy, and a 3D box weights center, size, and orientation accuracy by $0.5$, $0.25$, and $0.25$, with circular distance for angles; the reward is $0.1\,r^{\mathrm{fmt}}+0.9\,r^{\mathrm{task}}$. \textbf{Spatial question answering} and \textbf{egocentric interaction} are routed by answer type: multiple-choice and yes/no answers use exact matching, numeric answers use the mean relative accuracy of VSI-Bench over thresholds $0.50{:}0.05{:}0.95$, short action phrases and step lists use token F1 and step matching, localization outputs reuse the grounding scores, and only long free-form answers are scored by a Qwen3.5-Plus judge. \textbf{Navigation} uses $0.1\,r^{\mathrm{fmt}}+0.9\,(0.5\,r^{\mathrm{exact}}+0.5\,r^{\mathrm{edit}})$, where $r^{\mathrm{exact}}$ is exact agreement with the reference action chunk and $r^{\mathrm{edit}}$ is a class-weighted edit similarity that weights turns $3.5\times$ and stop $5\times$ relative to forward moves, roughly their inverse frequencies.

\paragraph{Sampling and scoring consistency.}
\label{app:rl}
The policy is autoregressive between groups and factorized within a coordinate group, conditional on its prefix and masked layout. If $c_{\sigma,i}$ denotes the context for coordinate $i$, its group log probability is
\begin{equation}
\log\pi_\theta(\mathbf c_\sigma\mid\mathrm{prefix})
=\sum_{i=1}^{m_\sigma}\log\pi_\theta(c_i\mid c_{\sigma,i}).
\label{eq:app_group_logprob}
\end{equation}
All coordinate terms use the masked PBA outputs, including the recomputed opening-tag output for $c_1$. The closing-tag decision is made on causal continuation after coordinate replay and is counted once in $\mathcal A(y)$. Sampling and log-probability recomputation must preserve the prediction span, alignment, vocabulary support, and generated prefix. Scoring a sampled coordinate group using a token-by-token coordinate history would describe a different policy.

\subsection{Stage 1: Forward-KL Primitive Warm-Up}
\label{app:mopd:stage1}
Stage~1 minimizes
\begin{equation}
\begin{aligned}
\mathcal L_{\mathrm{prim}}(\theta)&=\mathbb E_{u\sim\mathcal D_{\mathrm{prim}}}\Big[\sum_{t\in\mathcal G(u)}\\
& D_{\mathrm{KL}}\big(\pi_{\mathrm{prim}}(\cdot\mid c_t)\,\Vert\,\pi_\theta(\cdot\mid c_t)\big)\Big].
\end{aligned}
\label{eq:app_stage1}
\end{equation}
a forward KL with the frozen grounding teacher $\pi_{\mathrm{prim}}$ as target. This penalizes low student probability on coordinate tokens supported by the teacher. The loss aligns per-position distributions; it does not by itself preserve correlations among coordinates or guarantee geometrically valid joint outputs. Stage~1 uses fixed supervision contexts and no student rollouts. Its role is to initialize coordinate prediction before task-routed on-policy training.

\subsection{Stage 2: On-Policy Reverse-KL Distillation}
\label{app:mopd:stage2}
The ideal on-policy reverse-KL objective is written per task family $f$, with sampling weight $\rho_f$ ($\sum_f\rho_f=1$), as
\begin{equation}
\begin{aligned}
\mathcal L_f(\theta)&=\mathbb E_{\substack{u\sim\mathcal D_f\\y\sim\pi_\theta(\cdot\mid u)}}\Big[\sum_{t\in\mathcal A(y)}\\
& D_{\mathrm{KL}}\big(\pi_\theta(\cdot\mid c_t)\,\Vert\,\pi_{\phi_f}(\cdot\mid c_t)\big)\Big].
\end{aligned}
\label{eq:app_stage2}
\end{equation}
The total objective is $\sum_f\rho_f\mathcal L_f(\theta)$, so each rollout is supervised by exactly one task teacher.

\paragraph{Objective and sampled update.} At a fixed context, the expectation of $\log\pi_\theta(y_t\mid c_t)-\log\pi_{\phi_f}(y_t\mid c_t)$ under $y_t\sim\pi_\theta$ equals reverse KL. On-policy distillation visits student-generated contexts~\appcite{agarwal2024gkd}. The implementation uses sampled log-probability differences with clipping and reference regularization, detailed below. These modifications define a practical surrogate; they are not an exact evaluation or exact gradient of Eq.~\ref{eq:app_stage2}. Coordinate-vocabulary masking already excludes invalid coordinate tokens. Distillation can improve prediction and continuation behavior within the allowed support, but it does not guarantee valid geometry or perfectly formed responses.

\paragraph{Per-sample teacher assignment.}
Each rollout is assigned to the teacher trained for its task family. The weights $\rho_f$ control how often each family is sampled; they do not average teacher distributions for an individual target. A weighted mixture of normalized teacher distributions is itself a valid distribution, but may be less task-specific. Routing preserves a single task-matched target while all families update the same student parameters; it does not eliminate possible interference through those shared parameters.

\paragraph{Role of the Stage 1 warm-up.}
The warm-up transfers grounding supervision before the student generates the contexts used by Stage~2. This provides a task-relevant initialization for subsequent distillation. The scope and budgets of the post-training comparison are specified in Appendix~\ref{app:ablation:post}.

\subsection{Configuration}
\label{app:training:mopd}
Table~\ref{tab:mopd_config} lists the 4B configuration. Standard MOPD uses the same task teachers, family proportions, and total rollout budget as Spatial MOPD, while omitting Stage~1; batch sizes are listed separately. The reported learning rate is $1\times10^{-6}$ and weight decay is $0.1$. Rollout-based training uses temperature $1.0$, a maximum of 2{,}048 response tokens, and ratio-clip bounds $[1-0.2,1+0.28]$. Stage~1 uses the fixed-context objective in Eq.~\ref{eq:app_stage1} and has no rollout budget.

For Stage~2, the sampled divergence signal is
\begin{equation}
\widehat d_t=\log\pi_\theta(y_t\mid c_t)
-\max\!\left\{\log\pi_{\phi_f}(y_t\mid c_t),-10\right\}.
\label{eq:app_sampled_kl}
\end{equation}
Its coefficient is $1.0$, with an additional low-variance reference-KL penalty weighted by $0.02$ to the initialization. The teacher log-probability floor limits extreme penalties and introduces bias relative to the unclipped reverse KL. Together with ratio clipping, this should be distinguished from the ideal distribution-level objective.

\begin{table}[h]
\centering
\caption{\textbf{Post-training configuration at 4B.} Batch is prompts per step $\times$ rollouts per prompt $G$; the budget is the total number of sampled responses. Stage~1 is computed on masked contexts and samples no rollouts.}
\label{tab:mopd_config}
\footnotesize
\setlength{\tabcolsep}{2.5pt}
\begin{tabular}{@{}lccc@{}}
\toprule
Run & Prompts & Batch$\times G$ & Budget \\
\midrule
Teacher, grounding & 20k & $32\times8$ & 160k \\
Teacher, egocentric & 20k & $48\times8$ & 160k \\
Stage 1 (grounding) & 20k & $24$ & -- \\
Stage 2 & 69k$^{*}$ & $80\times4$ & 230k \\
MOPD & 69k$^{*}$ & $64\times4$ & 230k \\
Mix RL & 57k & $64\times8$ & 459k \\
\bottomrule
\end{tabular}
\par\vspace{2pt}
\raggedright\footnotesize $^{*}$20k spatial QA, 20k egocentric, 20k grounding, and 9k navigation prompts, so $\rho_f\approx(0.29,0.29,0.29,0.13)$ for grounding, QA, egocentric, and navigation. Teachers for spatial QA and navigation use the same optimizer settings with their own prompt sets.
\end{table}

\subsection{Training Dynamics}
\label{app:training_curves}

\begin{figure*}[t]
    \centering
    \includegraphics[width=\textwidth]{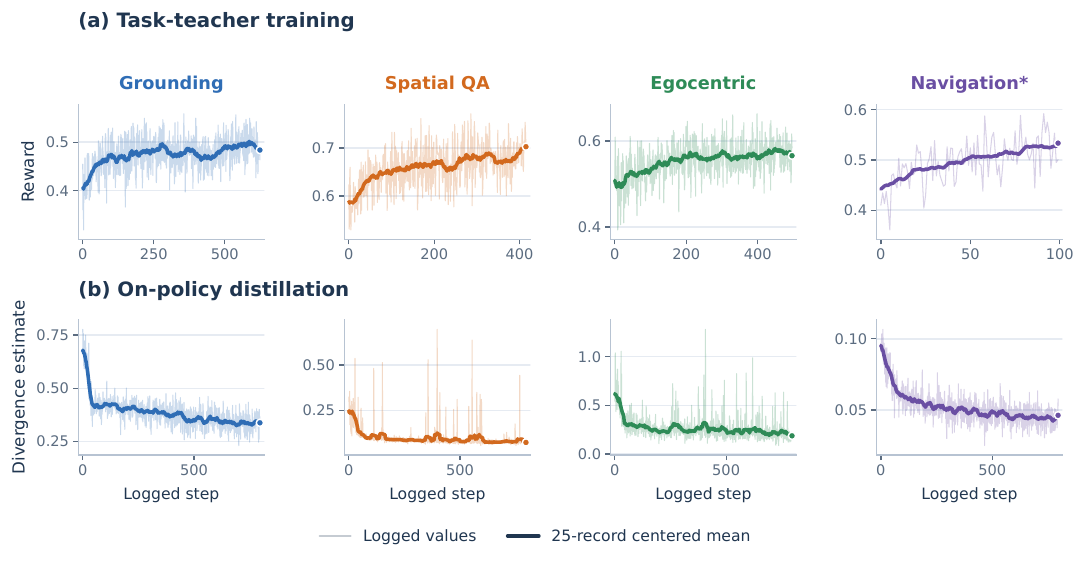}
    \caption{\textbf{Training diagnostics at 4B.} \caphead{gpblue}{(a) Teacher reward} before the KL penalty. \caphead{gppink}{(b) Logged divergence estimates} to the task-routed teachers (\texttt{rkl\_approx}). Light traces show exported scalar values; dark traces show centered moving averages over 25 recorded values, and dots mark their endpoints. \textbf{Navigation teacher ($^{*}$):} the trace is digitized from the archived training screenshot, rather than exported from an event log. Horizontal axes retain the source step indices; each panel has its own vertical scale. Colors follow Table~\ref{tab:data_corpus}.}
    \label{fig:training_dynamics}
\end{figure*}

Figure~\ref{fig:training_dynamics} summarizes teacher rewards and the logged divergence estimates. Reward magnitudes differ by task and should not be compared across panels. Decreasing divergence estimates describe alignment on the sampled training contexts; downstream evaluation is needed to assess retained task performance. CSV exports and plotting provenance accompany the source, including the separate digitized navigation trace. Smoothing is used only for display, and the original step indices are retained.

\section{Evaluation Protocols}
\label{app:protocols}

This appendix gives the evaluation details for visual grounding, spatial reasoning, and egocentric and navigation benchmarks.

\subsection{Benchmarks and Baseline Sources}
\label{app:protocols:alignment}
Evaluation uses the benchmark task definitions and aggregation rules, including RoboAfford~\appcite{roboafford}, VABench~\appcite{vabench}, and ERQA-PLUS~\appcite{erqaplus}, with model-input and decoding settings specified below. Multiple-choice tasks report top-1 accuracy; circular evaluation requires all rotated variants to be correct. Point-grounding micro-F1 and egocentric baseline results are taken from PhysBrain~1.5~\appcite{physbrain}; 3D results on ScanRefer, Multi3DRef, SUN RGB-D, and WildDet3D-Bench~\appcite{wilddet3d} follow RynnBrain~1.1~\appcite{rynnbrain} and PhysBrain~1.5. These are reported baseline values, not a claim that every external model was rerun with identical visual inputs. Closed-source spatial-reasoning models are evaluated through their public APIs under the thinking settings identified in the result table; comparisons refer to those configurations.

\subsection{Runtime Measurement}
\label{app:protocols:runtime}
Generation times use the same hardware, numerical precision, and batch size for the four 4B configurations.

Timing uses one NVIDIA L20X GPU in bfloat16 with batch size 1 and the inputs of the ScanRefer and RefSpatial-Bench evaluations. Reported time is the generation stage of a response, from the first generated token to the end of the response, including masked prediction, cache restoration, causal replay through both attention layer types, and the generation of language and control tags; visual encoding and prefix prefill are excluded.

This is response-generation latency, not isolated attention-kernel time or complete request latency. The three PBA configurations share the same prediction/replay pass structure, so pass count alone does not explain latency differences among them. The reference microbenchmark in Appendix~\ref{app:decoding:cost} has a separate scope: it includes prompt processing and excludes replay, and is not used to derive the response-generation times.

\subsection{Metrics}
\label{app:protocols:metrics}

\paragraph{Point grounding.}
A predicted point is correct if it falls inside at least one ground-truth target region. Predictions and targets are matched one to one, micro-averaged precision $P$ and recall $R$ are computed over the benchmark, and we report $F_1 = 2PR/(P+R)$. An explicit no-object prediction is correct when no valid target exists.

\paragraph{Box grounding.}
RefCOCO reports accuracy at IoU $0.5$. ScanRefer reports accuracy at 3D IoU $0.25$, and Multi3DRef reports F1 at IoU $0.25$. For 3D detection, SUN RGB-D reports AP at IoU $0.15$ and WildDet3D-Bench reports AP$_{\mathrm{3D}}$.

\paragraph{Trajectory prediction.}
VABench-Visual-Trace reports $100-\mathrm{NRMSE}$, where the root-mean-square error between predicted and ground-truth waypoints is normalized per benchmark.

\paragraph{Aggregate scores.}
An average over benchmarks is the unweighted arithmetic mean of the displayed metrics. It is a descriptive summary across tasks, not a pooled per-example accuracy; the component metrics retain their benchmark-specific definitions.

\paragraph{Navigation.}
Success rate (SR) is the fraction of episodes in which the agent stops within the distance threshold of the goal; HM3D-OVON additionally requires reaching an object of the specified open-vocabulary category.

\subsection{3D Grounding Inputs}
\label{app:protocols:3d}
ScanRefer uses 32 posed RGB frames per scene from the evaluation release of VG-LLM; each frame is introduced by a \texttt{Frame-$n$:} prefix and encoded with at most 1{,}024 visual tokens. No camera parameters, depth, or point clouds are given to the model. The model outputs the index of the first frame in which the referred object is clearly visible and a 3D box in that frame's camera coordinate system, \texttt{\{"frame": $n$, "bbox\_\allowbreak{}3d": <bbox3d>$\cdots$</bbox3d>\}}. The box is de-normalized with the mapping of Appendix~\ref{app:repr:norm} and transformed into the axis-aligned scene frame with the dataset's camera intrinsics, camera-to-world pose of frame $n$, and axis-alignment matrix, and IoU is computed between axis-aligned boxes. Multi3DRef uses the same protocol with 8 frames. ScanNet 3D detection uses 4 or 6 frames and a generation budget of 3{,}072 tokens.

\subsection{Navigation Evaluation}
\label{app:protocols:nav}
Navigation is evaluated in closed loop in Habitat on the val-unseen splits of R2R-CE, RxR-CE, and HM3D-OVON, with a single front-view RGB camera. R2R-CE and RxR-CE use the multi-turn format of the navigation training data (Appendix~\ref{app:data:construction}) at $640\times480$: the first turn of a window gives the instruction, up to 8 history frames, and the current view, each later turn adds the new view, and a window spans at most 8 turns before a new one starts. Each answer is a chunk of at most 4 actions from \{forward 25\,cm ($\uparrow$), turn left $15^\circ$ ($\leftarrow$), turn right $15^\circ$ ($\rightarrow$), stop\}, executed in the simulator before the next query. HM3D-OVON uses $720\times640$ frames and $30^\circ$ turns. An episode ends when the model outputs stop, after 500 simulator steps, or by a forced stop after 300 steps or more than 50 consecutive turns (400 steps and 25 turns for HM3D-OVON). Success uses the standard thresholds of 3\,m for R2R-CE and RxR-CE and 1\,m for HM3D-OVON.

\subsection{Inference Settings}
\label{app:protocols:inference}
GenesisPi uses greedy decoding (temperature $0$) with thinking mode disabled in the chat template for all benchmarks. The generation budget is 1{,}024 new tokens, except ScanRefer (512) and ScanNet 3D detection (3{,}072), whose outputs contain one and many 3D boxes. Each task family uses one fixed prompt template, as in the prompt examples of Appendix~\ref{app:repr}. Primitive outputs are parsed from the tags of Table~\ref{tab:blocks} with a regular expression over coordinate tokens and de-normalized with Appendix~\ref{app:repr:norm}; a point outside the image counts as incorrect. Multiple-choice answers are scored by exact matching of the option letter, except CV-Bench-3D, whose free-form answers are matched to options by a Qwen3.5-Plus judge, following the evaluation toolkit used for all models. The VABench-V.-Trace prompt asks for exactly eight waypoints, so the trajectory length at inference does not depend on a \texttt{num\_points} field.
\section{Primitive Bidirectional Attention}
\label{app:pba}

This appendix describes Primitive Bidirectional Attention (PBA). Opening and closing tags are predicted causally, while every coordinate target, including the first, can access the complete masked coordinate block. A tag's prediction position must be distinguished from the input position occupied by that tag: the opening-tag input produces the first coordinate's bidirectional readout. We call the coordinate-input positions of one primitive a \emph{span}.

\subsection{Mask Editing in Hybrid Backbones}
\label{app:hybrid}
Mask-based structured decoding~\appcite{locany} obtains intra-primitive visibility by editing the attention mask. This presumes an attention matrix in every layer. Hybrid backbones interleave Gated DeltaNet layers with full attention, three linear layers per full-attention layer in Qwen3.5~\appcite{qwen35}. A linear-attention layer carries a recurrent state rather than an attention matrix, so intra-primitive visibility cannot be expressed by a mask there and holds in only one layer out of four. Diffusion language models avoid the issue because their attention is bidirectional everywhere, but an autoregressive model cannot follow that route without losing its causal factorization. Visibility must therefore be recovered inside the recurrence, which is what the query rewrite of Appendix~\ref{app:rewrite} does. All layers read span boundaries from one shared list, so full-attention and linear-attention layers agree on where each primitive starts and ends.

\subsection{Unified Span Mask}
\label{app:mask}
\begin{figure*}[t]
\centering
\includegraphics[width=\textwidth]{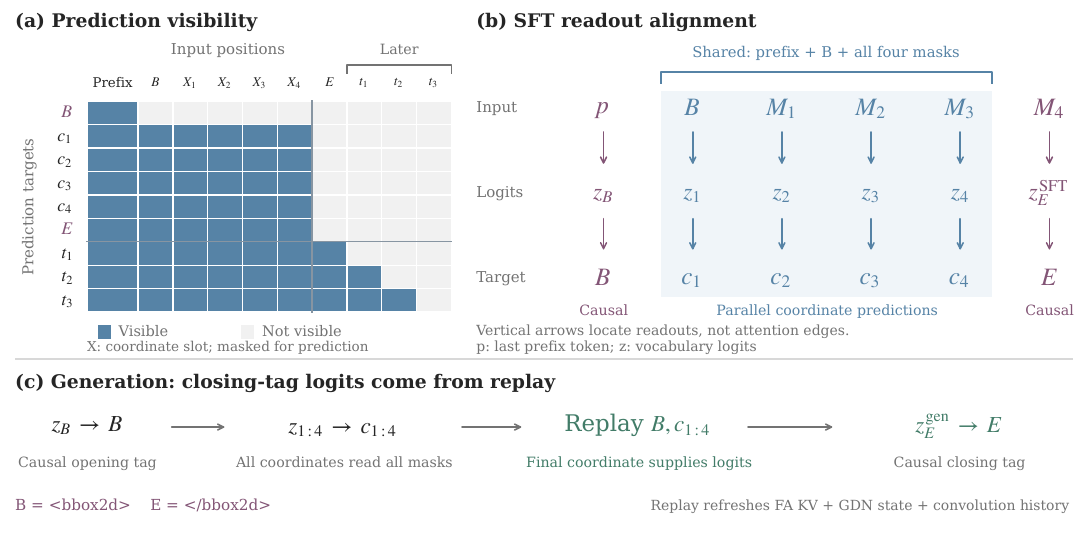}
\caption{\textbf{Prediction-target alignment for a 2D box.} (a) Position-level visibility: rows are prediction targets; columns $X_i$ denote coordinate input slots, masked during coordinate prediction and filled with selected coordinates for generation-time continuation. Coordinate targets and $E$ cannot read input $E$ or later tokens. Subsequent targets $t_1,t_2,t_3$ read through $E,t_1,t_2$, respectively, forming a causal staircase. (b) Arrows indicate next-token readout alignment, not attention edges. The four coordinate readouts are parallel and share the prefix, known $B$, and all masks; both tag predictions are causal. (c) Generation predicts $E$ from the final-coordinate replay output. This schematic specifies visibility, not measured model responses.}
\label{fig:pba_alignment}
\end{figure*}

\paragraph{Prediction-position alignment.} The primitive-end readout in Sec.~\appMainPBASection is applied to the queries that predict coordinate tokens. Attention visibility and mask-token locations therefore use different index ranges under next-token shifting. Let $B=\texttt{<bbox2d>}$ and $E=\texttt{</bbox2d>}$; other primitive types use the same construction. Coordinate inputs occupy $[s_\sigma,e_\sigma]$, with $m_\sigma=e_\sigma-s_\sigma+1$, $B$ at $s_\sigma-1$, and $E$ at $e_\sigma+1$. During prediction these coordinate inputs are masks $M_1,\ldots,M_{m_\sigma}$, not known coordinates. With next-token shifting, the query rows predicting coordinates are
\[
\mathcal Q_\sigma=\{s_\sigma-1,\ldots,e_\sigma-1\}.
\]
The mask-token inputs remain at $[s_\sigma,e_\sigma]$; full-attention visibility modification and Gated DeltaNet query rewriting apply to $\mathcal Q_\sigma$, including the opening-tag input row. Let $a(t)$ identify the packed sample and set $b(q)=e_\sigma$ for $q\in\mathcal Q_\sigma$, and $b(q)=q$ otherwise. Both layer types use
\begin{equation}
M(q,k)=[a(q)=a(k)]\,[k\le b(q)].
\label{eq:mask}
\end{equation}
Equation~\ref{eq:mask} indexes input-query rows, whereas Fig.~\ref{fig:pba_alignment}(a) indexes prediction targets. For a target at position $r$, its query is $q=r-1$, so the displayed visibility is
\[
V(r,k)=M(r-1,k).
\]
The query at $s_\sigma-2$ predicts $B$ from the preceding prefix. Once $B$ is an input, its query at $s_\sigma-1$ predicts $c_1$ and reads $B$ and all coordinate masks. In general, $c_i$ uses query $s_\sigma+i-2$ and reads through $e_\sigma$. No coordinate prediction reads $E$ or later tokens. The query at $e_\sigma$ predicts $E$ causally, without reading input $E$ itself. For ordinary continuation tokens $t_1,t_2,t_3$ after $E$, queries at $e_\sigma+1,e_\sigma+2,e_\sigma+3$ read through $E,t_1,t_2$, respectively. The staircase continues until a new coordinate-prediction block begins. Predicting a tag and using that tag as an input are different operations.

The layout is obtained from each assistant coordinate run together with its immediately preceding opening tag, with query bounds shifted as above. Runs are split at packed-sample boundaries; no read crosses a sample boundary. A later causal position may read a preceding primitive but never a subsequent one.

\subsection{Full-Attention Layers: Exact by Construction}
\label{app:softmax}
For a full attention layer the mask is the semantics, so Eq.~\ref{eq:mask} is applied directly and the readout is exact,
\begin{equation}
O = \mathrm{softmax}\!\left( \frac{Q K^{\top}}{\sqrt{d_k}} + \log M \right) V ,
\label{eq:app_softmax}
\end{equation}
where $\log M(q,k)$ is $0$ for an allowed pair and $-\infty$ otherwise. For fixed layer inputs $Q,K,V$, only query rows in $\mathcal Q_\sigma$ can differ from causal attention. The stock kernel runs once over the sequence, and these coordinate-prediction rows, including the opening-tag input, are recomputed over their permitted prefix and mask block, then written back. This equivalence is local to one layer: later layers may propagate the changed representations to subsequent tokens.

\subsection{Gated DeltaNet Layers: Query Rewrite}
\label{app:rewrite}
This subsection derives the query rewrite used in Gated DeltaNet layers: for any coordinate-prediction query $t\in\mathcal Q_\sigma$, the readout $q_t^\top S_{e_\sigma}$ of the span-end state equals a causal readout of a rewritten query $\tilde q_t$ plus a correction term, with no change to the state recurrence. The gated delta rule carries a state $S_t \in \mathbb{R}^{d_k \times d_v}$,
\begin{equation}
\begin{aligned}
S_t&=A_tS_{t-1}+\beta_t k_t v_t^\top,\\
A_t&=\alpha_t(I-\beta_t k_tk_t^\top),\qquad \alpha_t=e^{g_t}.
\end{aligned}
\label{eq:app_gdn}
\end{equation}
with causal output $o_t = q_t^{\top} S_t / \sqrt{d_k}$. Absorbing the fixed scale into $q_t$ recovers the main paper's notation. For $t\in\mathcal Q_\sigma$ the target is $\tilde{o}_t = q_t^{\top} S_{e_\sigma} / \sqrt{d_k}$, since $S_{e_\sigma}$ has absorbed $B$ and all coordinate masks. Unrolling Eq.~\ref{eq:app_gdn} from $S_t$ to $S_{e_\sigma}$ and contracting with $q_t^{\top}$ gives
\begin{equation}
\begin{aligned}
q_t^\top S_{e_\sigma}
&=\underbrace{q_t^\top(A_{e_\sigma}\cdots A_{t+1})S_t}_{\text{(I) state carry}}\\
&\quad+\underbrace{\sum_{j=t+1}^{e_\sigma}q_t^\top(A_{e_\sigma}\cdots A_{j+1})\beta_j k_jv_j^\top}_{\text{(II) correction}}.
\end{aligned}
\label{eq:app_unroll}
\end{equation}
Each $A_j$ is symmetric because $\alpha_j$ and $\beta_j$ are scalars and $k_j k_j^{\top}$ is symmetric, so $\big( A_{e_\sigma} \cdots A_{t+1} \big)^{\top} = A_{t+1} \cdots A_{e_\sigma}$. Term (I) then transposes into an ordinary causal readout of a rewritten query,
\begin{equation}
\text{(I)} = \tilde{q}_t^{\top} S_t , \qquad \tilde{q}_t = A_{t+1} A_{t+2} \cdots A_{e_\sigma}\, q_t .
\label{eq:app_rewrite}
\end{equation}
The substitution is legal because the query never enters the state recurrence in Eq.~\ref{eq:app_gdn}. Only $k$, $v$, $g$, and $\beta$ build $S$, so replacing queries in $\mathcal Q_\sigma$ changes those outputs and no state within this layer. The same symmetry writes term (II) as a running partial product,
\begin{equation}
\begin{aligned}
\text{(II)} &= \sum_{j=t+1}^{e_\sigma} \beta_j \big( k_j^{\top} \tilde{q}_t^{(j)} \big) v_j^{\top},\\
\tilde{q}_t^{(j)} &= A_{j+1} \cdots A_{e_\sigma}\, q_t .
\end{aligned}
\label{eq:app_corr}
\end{equation}

\paragraph{Algorithm.} For each query position $t\in\mathcal Q_\sigma=\{s_\sigma-1,\ldots,e_\sigma-1\}$, set $r_t \leftarrow q_t$ and the column-vector correction $c_t \leftarrow 0$, then walk $j$ from $e_\sigma$ down to $t+1$,
\begin{equation}
\begin{aligned}
c_t&\mathrel{+}=\beta_j(k_j^\top r_t)v_j,\\
r_t&\leftarrow\alpha_j\big(r_t-\beta_jk_j(k_j^\top r_t)\big)=A_jr_t.
\end{aligned}
\label{eq:app_algo}
\end{equation}
After the loop $r_t = \tilde{q}_t$ and $c_t^\top$ equals term (II). Replace queries only in $\mathcal Q_\sigma$ by $\tilde{q}_t$, leave $k$, $v$, $g$, $\beta$ untouched, run the unmodified chunked delta-rule kernel once over the packed sequence, and add the correction only on those query rows,
\begin{equation}
\tilde{o}_t = \frac{\tilde{q}_t^{\top} S_t + c_t^\top}{\sqrt{d_k}} .
\label{eq:app_final}
\end{equation}
For $t\in\mathcal Q_\sigma$, the loop has $e_\sigma-t$ rank-one updates: at most $m_\sigma$ for the opening-tag input row. Across the $m_\sigma$ coordinate-prediction queries, the explicit rewrite performs $m_\sigma(m_\sigma+1)/2$ such updates, or $O(m_\sigma^2(d_k+d_v))$ work per head. Even a one-coordinate primitive needs one future-write update to let its opening-tag query read its mask. The final-mask row is causal and needs no rewrite. The recurrence still uses one causal state pass.

\paragraph{Scope of the rewrite.} Symmetry is used to write the transformed query as a product of the original $A_j$. For a general affine recurrence, the corresponding update is $r_t\leftarrow A_j^\top r_t$; the correction remains the contraction with the write at $j$. Thus the algebra extends to nonsymmetric transitions, including channel-wise gating~\appcite{kimi_linear}, but their implementation and performance are not evaluated here. All reported experiments use scalar-gated Gated DeltaNet.

\subsection{Preserving the Forward Update Order}
\label{app:reverse}
The target is the state produced by the original forward recurrence at $e_\sigma$. Delta-rule transitions generally do not commute: $A_iA_j\ne A_jA_i$. Adding the output of a separately reversed recurrence to a causal output therefore does not generally recover this target. Equations~\ref{eq:app_unroll}--\ref{eq:app_final} retain the original order of all state transitions and writes, which establishes equality with the primitive-end readout up to floating-point rounding.

\subsection{Numerical Stability}
\label{app:stability}
The forgetting gate satisfies $g_t\le0$, so $\alpha_t\le1$. With unit-norm $k_t$ and $\beta_t\in[0,1]$, the eigenvalues of $I-\beta_tk_tk_t^\top$ are $1$ and $1-\beta_t$. Consequently $\|A_t\|_2\le1$ and $\|\tilde q_t\|_2\le\|q_t\|_2$. This bounds the transformed query; it does not remove floating-point error or bound the complete layer output independently of the values and recurrent state. Numerical checks are given in Appendix~\ref{app:validation}.

\subsection{Training with PBA}
\label{app:pba:train}
\paragraph{Coordinate supervision.} For the masked coordinate-prediction pass, assistant-side coordinate inputs are replaced in place by \texttt{<text\_mask>}; the opening and closing tags, positions, and ground-truth labels remain. Let $p$ be the last prefix token and $z$ a vocabulary-logit vector. The standard next-token alignment is
\begin{equation}
\begin{array}{c|cccccc}
\text{input}&p&B&M_1&\cdots&M_{m_\sigma-1}&M_{m_\sigma}\\
\text{logits}&z_B&z_1&z_2&\cdots&z_{m_\sigma}&z_E^{\mathrm{SFT}}\\
\text{target}&B&c_1&c_2&\cdots&c_{m_\sigma}&E
\end{array}.
\label{eq:app_shift}
\end{equation}
The prefix output $z_B$ is causal. All coordinate logits $z_{1:m_\sigma}$ use $\mathcal Q_\sigma$ and can read every coordinate mask, including $z_1$ at the opening-tag input. The final-mask output $z_E^{\mathrm{SFT}}$ is causal and supervised against the closing tag. Input $E$ is excluded when predicting $B,c_{1:m_\sigma},E$; it becomes visible when predicting $t_1$. Thereafter, each ordinary target $t_j$ reads $E$ and $t_{<j}$, but not its own input or future tokens. Cross-entropy covers supervised assistant targets, including both tags. User-side region hints and quoted coordinates remain visible and unsupervised.

\paragraph{Generation and continuation.} Inference recomputes the opening-tag input together with the masks to predict every coordinate using $\mathcal Q_\sigma$. After coordinate selection, causal replay restores the prefix before $B$ and updates the full-attention KV caches, Gated DeltaNet states, and convolution history using $B,c_1,\ldots,c_{m_\sigma}$. The final coordinate supplies the closing-tag logits. Subsequent text or primitives use the selected coordinates as history. Replay does not predict the coordinates again; Appendix~\ref{app:decoding:proc} gives the procedure.

\subsection{Implementation}
\label{app:impl}
\paragraph{Query normalization.} The implementation normalizes queries and keys before the rewrite, following the backbone convention. The algebraic identity holds for any query; unit-norm keys and bounded gates additionally give the stability bound above. The rewritten query is generally not unit-norm and must not be normalized again, so normalization inside the reused kernel is disabled.

\paragraph{Grouped value heads.} When value heads outnumber query-key heads, each value head has its own state and gates and therefore needs its own $\tilde q_t$. Queries and keys are broadcast to the number of value heads before the rewrite.

\paragraph{Distributed training.}
\label{app:system}
The span layout is computed from the input ids, split at sample boundaries, and attached to each micro-batch, so that activation recomputation in the backward pass uses the same layout as the forward pass. Tensor, sequence, pipeline, and expert parallelism are supported; context parallelism is not, because it shards the sequence while the span indices refer to the full sequence.

\subsection{Short Convolution}
\label{app:conv}
All reported experiments retain the pretrained causal depthwise convolution on the query, key, and value features. PBA changes the state readout, not this local feature extractor. Thus bidirectional access refers to reading the primitive-end state; it does not imply a bidirectional convolution. The convolution history is restored and updated together with the attention caches during causal replay.

\subsection{Validation of the Kernel}
\label{app:validation}
Both paths are checked against independent float64 references. The Gated DeltaNet path, run in bfloat16, is compared with a step-by-step float64 recurrence that reads the state at the span end: the error is 0--1\% of the size of the bidirectional effect, with direction cosine $1.000$, and is below the reference discrepancy of the unmodified causal bfloat16 kernel. The check covers span lengths 1, 2, 4, 8, 16, and 32 and four random seeds. The full-attention path is compared with explicit float64 masked softmax, with reported errors of $2.1\times10^{-3}$ to $5.8\times10^{-3}$. These checks concern layer outputs, not equivalence of full-attention and DeltaNet models. A 32-layer packed-sequence run of length 16{,}384 on 8 GPUs reports no NaNs and the expected kernel call counts. In that setting, enabling PBA increases SFT time by approximately 11\% and memory by approximately 3~GiB.

\paragraph{Qualitative response maps.}
Figures~\ref{fig:dependency_comparison} and~\ref{fig:dependency_primitive_types} show local layer responses above the diagonal within the highlighted coordinate regions. These are layer-response diagnostics, not prediction-target maps; Fig.~\ref{fig:pba_alignment} specifies the target alignment.
\FloatBarrier
\section{Adaptive Parallel Decoding}
\label{app:decoding}

Opening and closing tags are predicted causally, and every coordinate prediction reads the complete masked coordinate block. The next-token alignment is given in Appendix~\ref{app:pba:train}. ``Adaptive'' refers to choosing the coordinate count from the type and waypoint count, not iterative refinement.

\subsection{Decoding Procedure}
\label{app:decoding:proc}
Opening and closing tags are predicted causally. Coordinate targets share the masked-block visibility defined in Appendix~\ref{app:mask}. For $B=\texttt{<bbox2d>}$, $E=\texttt{</bbox2d>}$, the procedure is:
\begin{enumerate}
\item \textbf{Predict the opening tag.} Use the causal prefix logits $z_B$ to select $B$, then determine $m_\sigma$ from its type and the trajectory count if applicable. Save the FA KV cache, GDN state, and convolution history for the prefix \emph{before processing $B$}. The opening-tag prediction cannot read later masks.
\item \textbf{Predict all coordinates.} With temporary caches, process $B,M_1,\ldots,M_{m_\sigma}$ in one PBA call. The query rows $B,M_1,\ldots,M_{m_\sigma-1}$ read through $M_{m_\sigma}$ and produce $z_1,\ldots,z_{m_\sigma}$. In particular, use the newly computed bidirectional output at $B$ for $c_1$, not an earlier causal output. Select all coordinates with coordinate-vocabulary restrictions and no intra-group feedback. No coordinate query can read $E$.
\item \textbf{Replay the selected inputs.} Discard temporary caches, restore the saved prefix before $B$, and causally process $B,c_1,\ldots,c_{m_\sigma}$ as a block. This refreshes both attention cache types and convolution history. It does not resample the opening tag or coordinates.
\item \textbf{Predict the closing tag.} The replay output at $c_{m_\sigma}$ supplies $z_E^{\mathrm{gen}}$. Predict $E$ from this causal distribution, process it, and continue with text or the next primitive. Do not apply the coordinate-only vocabulary restriction to tag logits. The final mask's $z_E^{\mathrm{SFT}}$ is the SFT closing-tag output, not the generation-time closing decision.
\end{enumerate}
After processing $E$, its causal output predicts the first continuation token $t_1$; processing $t_1$ then predicts $t_2$, and so on. Thus later targets read $E$ and earlier continuation tokens, never their own input or future tokens. A new opening tag starts the same procedure again. The same alignment applies to nine-coordinate 3D boxes and other primitive lengths.

\begin{figure*}[t]
\centering
\includegraphics[width=\linewidth]{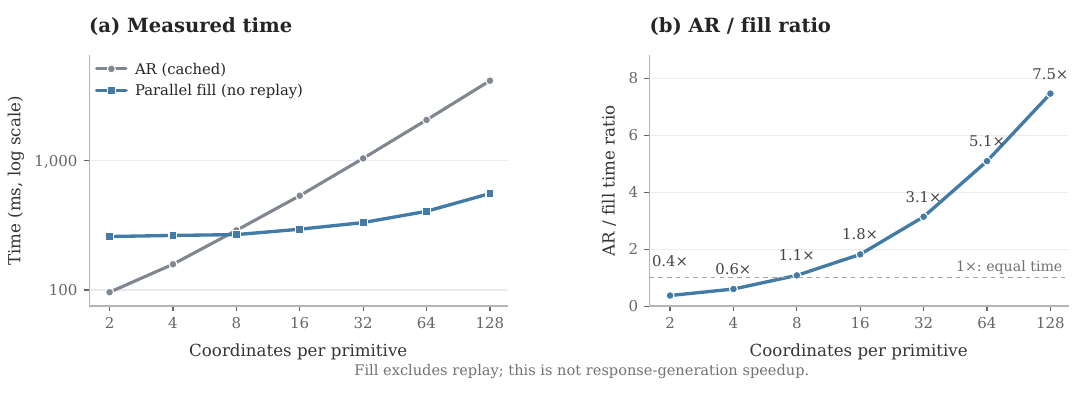}
\caption{\textbf{Reference coordinate-length microbenchmark.} \caphead{gpblue}{(a) Measured time} and \caphead{gppink}{(b) AR/fill time ratio}, using GenesisPi-4B, BF16, batch size 1, and the minimum of five repeats in one run on an NVIDIA L20X. Both paths include the same prompt; AR uses a cache and parallel fill does not. \textbf{Replay is excluded from the fill path.} The dashed line marks equal measured time.}
\label{fig:decoding_cost}
\end{figure*}

\subsection{Decoding Cost}
\label{app:decoding:cost}
\paragraph{Pass-count model.} Let $t_0$ be a fixed pass cost and $c$ a marginal per-position cost. After $B$ has been selected, the explicit procedure above processes $m_\sigma+1$ inputs ($B$ plus the coordinate block) in each of two passes, masked prediction and causal replay. Ignoring the closing-tag input and additional PBA/cache overhead, an AR path processes $B,c_1,\ldots,c_{m_\sigma}$ sequentially, giving
\begin{equation}
\begin{aligned}
T_{\mathrm{AR}}&\approx(m_\sigma+1)(t_0+c),\\
T_{\mathrm{PBA}}^{(0)}&\approx2[t_0+(m_\sigma+1)c].
\end{aligned}
\label{eq:app_latency}
\end{equation}
Both paths include the final-coordinate output supplying the closing-tag logits. The idealized ratio is
\begin{equation}
S_0=\frac{(m_\sigma+1)(t_0+c)}{2[t_0+(m_\sigma+1)c]}.
\label{eq:app_speedup}
\end{equation}
This counts a specified schedule, not measured acceleration. The query rewrite costs $O(m_\sigma^2(d_k+d_v))$ per head; cache restoration, kernels, and other token processing also contribute. With omitted work $H(m_\sigma)$,
\begin{equation}
T_{\mathrm{PBA}}\approx T_{\mathrm{PBA}}^{(0)}+H(m_\sigma).
\label{eq:app_limit}
\end{equation}
No constant-overhead or asymptotic speedup claim follows. The reference measurement below uses a different cache/replay scope and does not measure the complete tag, coordinate-prediction, and replay schedule above.

\paragraph{Reference microbenchmark.} Figure~\ref{fig:decoding_cost} isolates coordinate-length scaling in a separate reference implementation. The input is a fixed prompt of approximately 1{,}000 tokens; only the number of coordinate slots changes from 2 to 128. AR includes prompt prefill and cached single-token steps. Parallel fill uses one uncached forward over the prompt and masks, and excludes replay. The recorded marginal costs are 32.2\,ms per AR position and 2.4\,ms per parallel-fill position (linear fit over $m_\sigma\ge8$ for the latter). The measured time ratio ranges from $0.37$ to $7.46$. These unequal cache/replay scopes make the plot a scaling diagnostic, distinct from complete response generation.

\section{Ablation Details}
\label{app:ablation}

This appendix gives the settings of the ablation studies.

\begin{figure*}[t]
\centering
\includegraphics[width=0.97\linewidth,trim=0 12bp 0 9bp,clip]{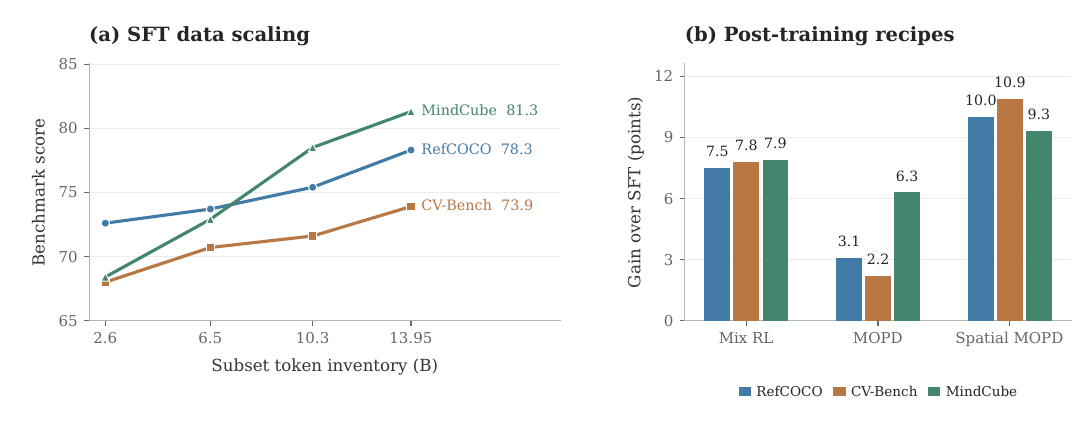}
\caption{\textbf{Analysis of the reported 4B ablations.} (a) SFT benchmark scores at the four reported subset token totals. (b) Score gains over the shared SFT baseline after post-training. Values are replotted from the submitted results; the methods have different training budgets, and error bars are unavailable. Panels use different vertical scales.}
\label{fig:ablation_analysis}
\end{figure*}

\subsection{Attention and Decoding Configurations}
\label{app:ablation:pba}
All four configurations share the 4B initialization, SFT data and step budget, evaluation prompts, and parser; none uses post-training. \textbf{AR} uses visible coordinate histories and sequential decoding. The three \textbf{PBA} variants use masked coordinates and parallel prediction with replay: linear-only rewrites Gated DeltaNet queries, full-only edits full-attention masks, and all-layer applies both. Full-only tests mask editing~\appcite{locany} on this backbone, not the cited method's full pipeline. AR versus PBA compares the combined recipe; comparisons among PBA variants isolate which layer types receive bidirectional readouts.

\subsection{Post-Training Strategies}
\label{app:ablation:post}
All strategies start from the all-layer PBA SFT checkpoint. Mix RL uses four-family GRPO; MOPD uses Stage~2 directly; Spatial MOPD adds grounding warm-up. MOPD and Spatial MOPD share teachers, family proportions, and approximately 230k rollouts, but differ in batch size (Table~\ref{tab:mopd_config}); Spatial MOPD additionally includes grounding warm-up. Mix RL uses approximately 459k rollouts. Teacher preparation is separate. The gains compare complete recipes: they do not isolate warm-up from the different Stage~2 configurations or establish an equal-compute effect of KL direction.

\subsection{Data Scaling Subsets}
\label{app:data:scaling}
The data-scaling ablation uses nested subsets of the training data that preserve the task-family proportions of Table~\ref{tab:data_corpus}. Table~\ref{tab:token_scaling} lists their token counts.
\begin{table}[h]
\centering
\caption{\textbf{Nested data-scaling subsets} used in the data-scaling ablation; each subset preserves the task-family proportions of Table~\ref{tab:data_corpus}.}
\label{tab:token_scaling}
\small
\begin{tabular}{lcccc}
\toprule
Subset & 12.5\% & 25\% & 50\% & 100\% \\
\midrule
Tokens & 2.6B & 6.5B & 10.3B & 13.95B \\
\bottomrule
\end{tabular}
\end{table}

The nominal fractions refer to sample-level subsets, not token fractions. Their reported token totals correspond to approximately 18.6\%, 46.6\%, 73.8\%, and 100\% of the full inventory. The experiment measures performance as the supervised-data budget increases, without subsequent reinforcement learning or distillation.

\subsection{Analysis of Reported Results}
Figure~\ref{fig:ablation_analysis} replots Table~4(b,c) of the main paper. The scaling axis uses token totals, and connecting lines are not a fitted scaling law. Post-training gains compare the budgets in Appendix~\ref{app:ablation:post}. No new runs, uncertainty estimates, or isolated KL-direction effects are established by this visualization.
\newpage
\section{Statements}
\label{app:statements}

\paragraph{Use of large language models.}
\label{app:llm}
Large language models assisted manuscript editing and construction of grounded chain-of-thought training data (Appendix~\ref{app:data:cot}). LLM judges are also used for the reward and answer-matching cases explicitly identified in Appendices~\ref{app:mopd:grpo} and \ref{app:protocols:inference}. Their role is distinguished from the geometric and exact-match metrics described in Appendix~\ref{app:protocols:metrics}.

\paragraph{Reproducibility.}
The primitive representation, PBA derivation and kernel, decoding procedure, Spatial MOPD objectives, training data and hyperparameters, and evaluation protocols are specified in Appendices~\ref{app:repr}--\ref{app:ablation}. All training sources are publicly released datasets used under their original licenses, and all evaluation benchmarks are public. We will release training and evaluation code, model checkpoints, and data conversion scripts upon publication.

\paragraph{Ethics.}
This work uses publicly released datasets and benchmarks and collects no new human or private data. Model predictions may contain errors, and deployed systems should not rely on the model alone for safety-critical decisions.
\section{Visual Examples}
\label{app:examples}
\label{app:repr:examples}
\begin{figure}[H]
\centering
\includegraphics[width=0.82\textwidth,height=0.405\textheight,keepaspectratio]{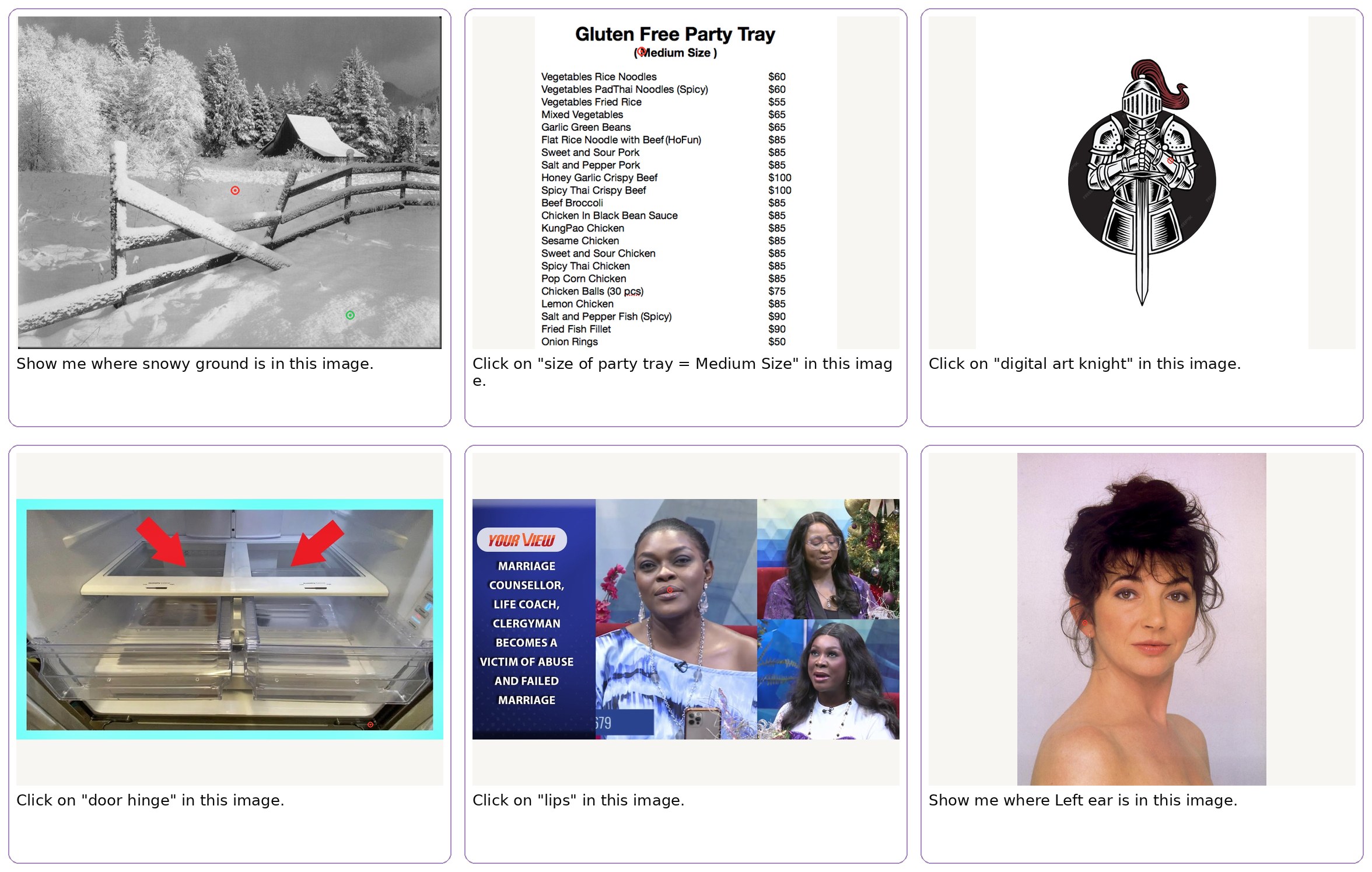}
\caption{\textbf{Point grounding.} Object pointing and counting from PixMo-Points; circles mark ground-truth points.}
\label{fig:qual_point}
\label{fig:prim_point}
\end{figure}

\begin{figure}[H]
\centering
\includegraphics[width=0.82\textwidth,height=0.405\textheight,keepaspectratio]{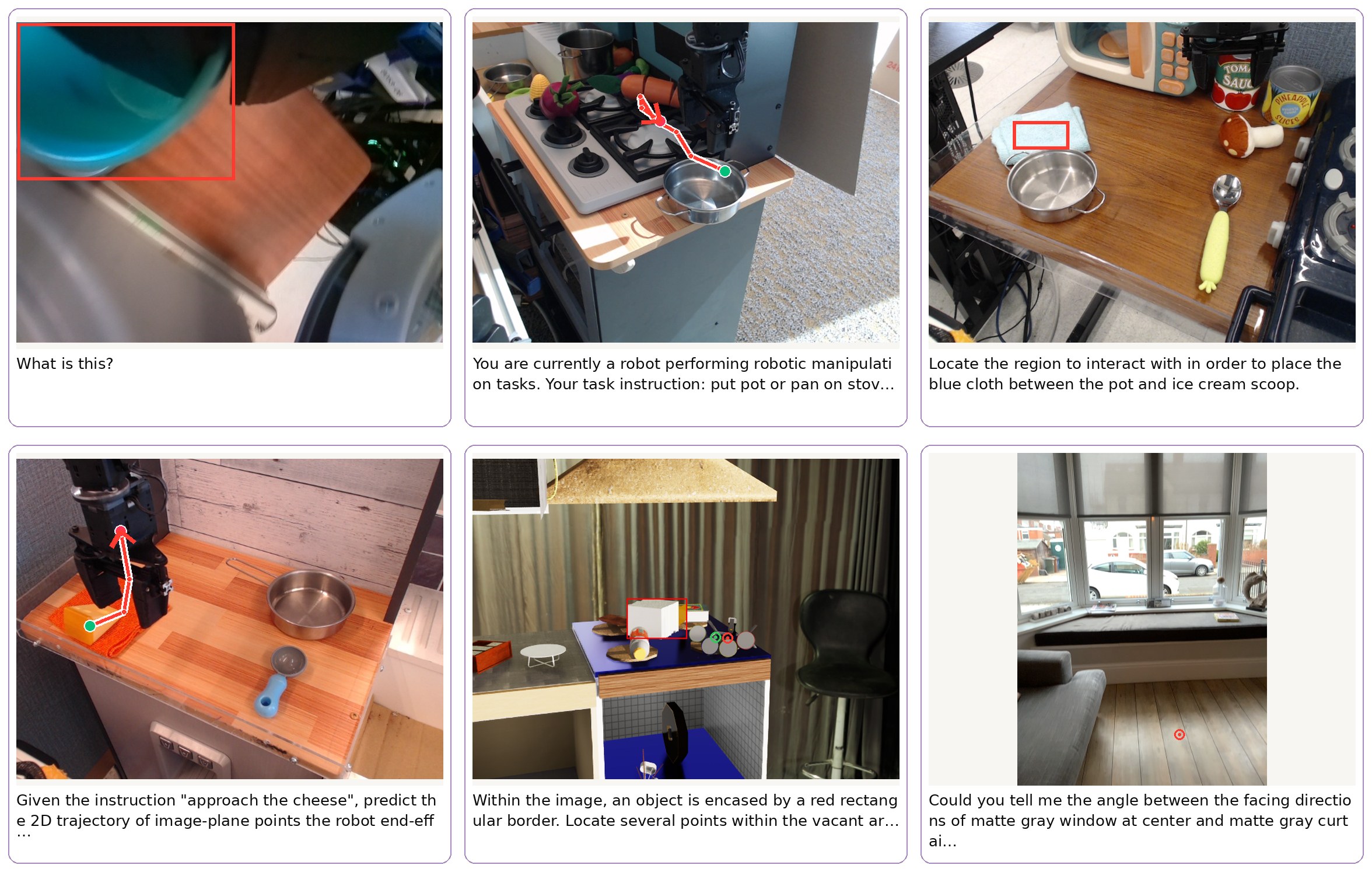}
\caption{\textbf{Robot manipulation.} Spatial, affordance, and placement points and trajectories in robot views; trajectories run from green to red.}
\label{fig:qual_manipulation}
\end{figure}

\begin{figure}[H]
\centering
\includegraphics[width=0.82\textwidth,height=0.405\textheight,keepaspectratio]{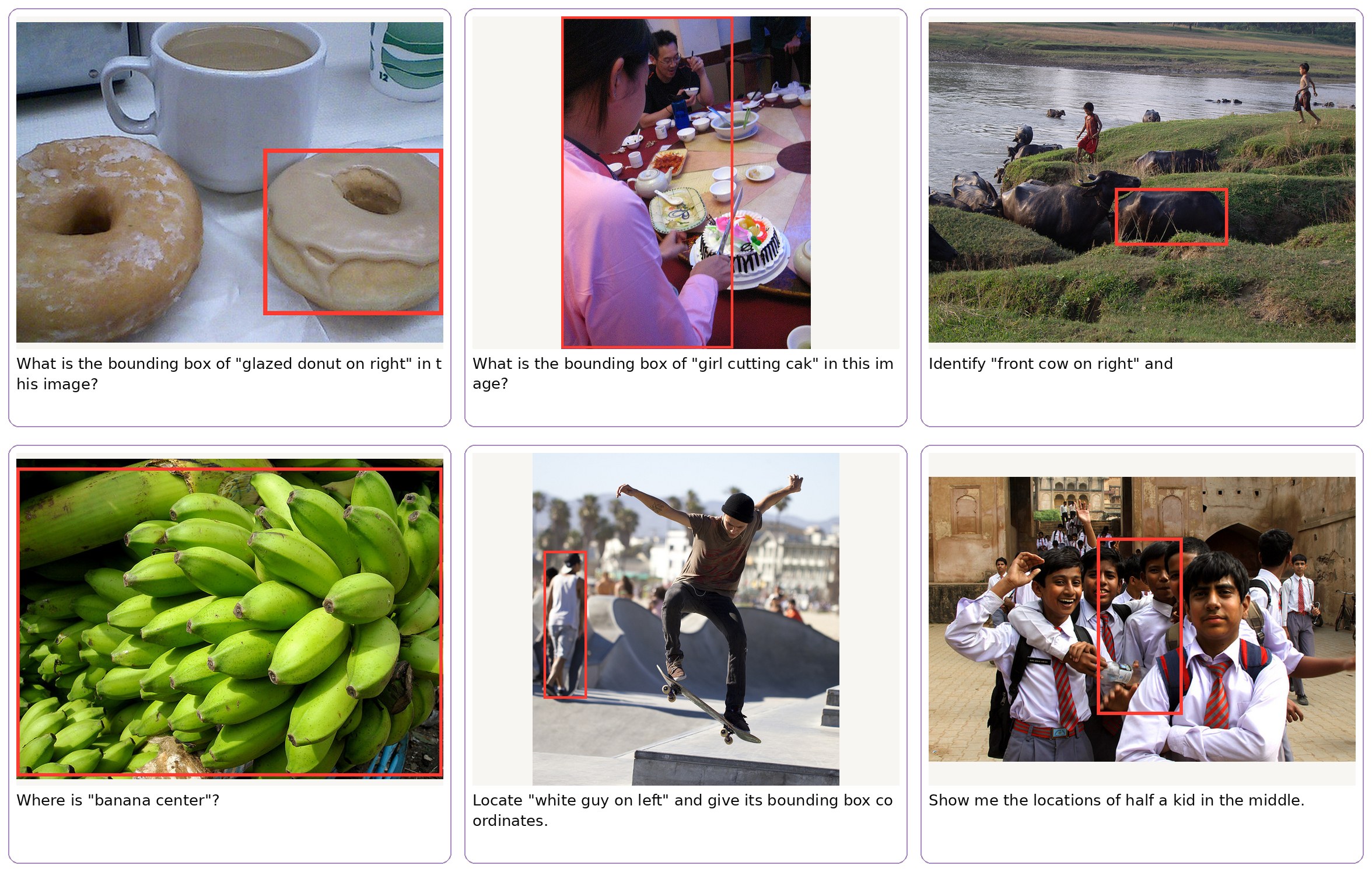}
\caption{\textbf{2D referring expressions.} RefCOCO examples with one box per query; boxes use two opposite corners.}
\label{fig:qual_bbox2d}
\end{figure}

\begin{figure}[H]
\centering
\includegraphics[width=0.82\textwidth,height=0.405\textheight,keepaspectratio]{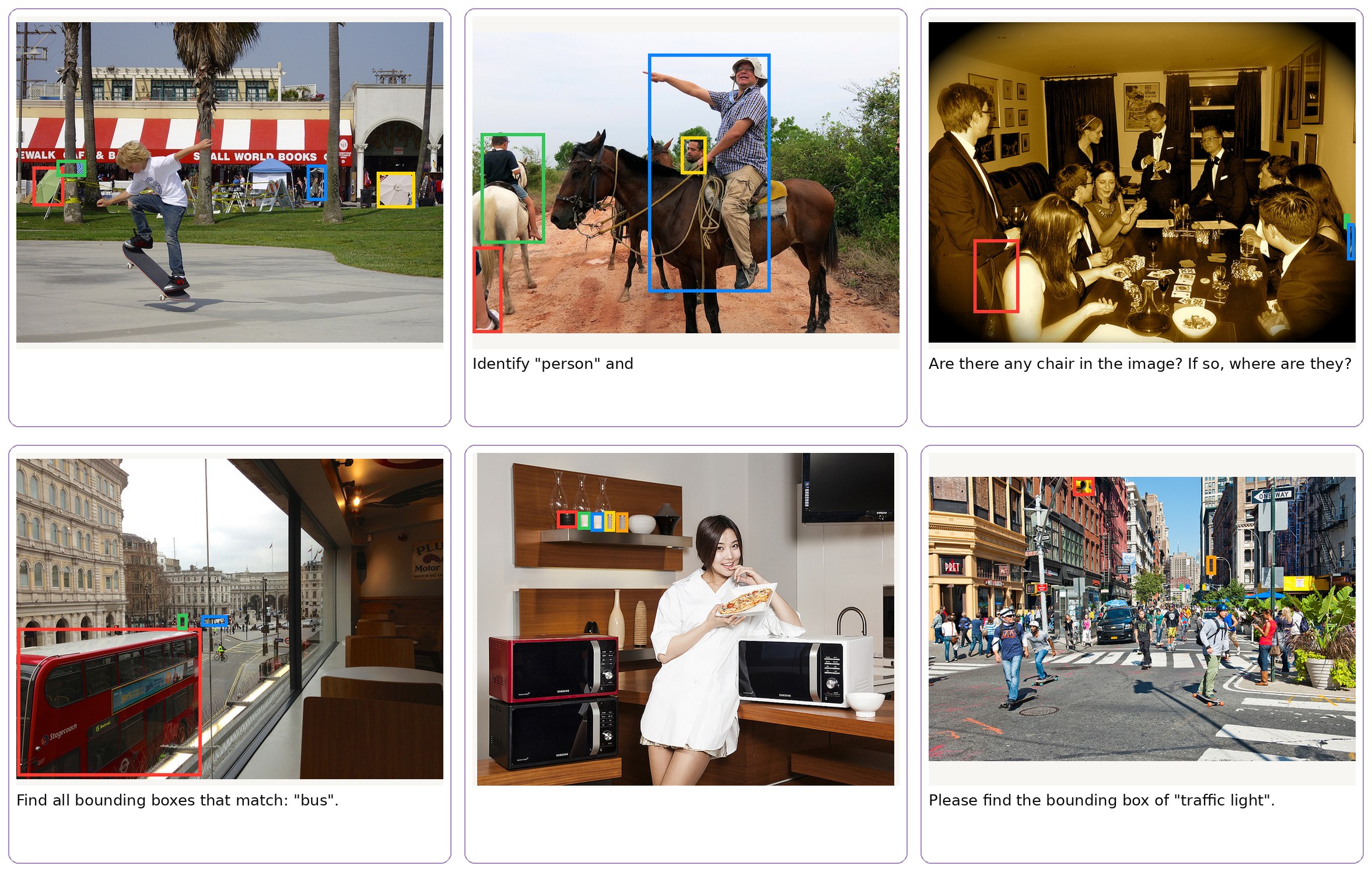}
\caption{\textbf{Multiple 2D boxes.} COCO detection examples with one primitive per object.}
\label{fig:qual_bbox2d_multi}
\end{figure}

\begin{figure}[H]
\centering
\includegraphics[width=0.82\textwidth,height=0.405\textheight,keepaspectratio]{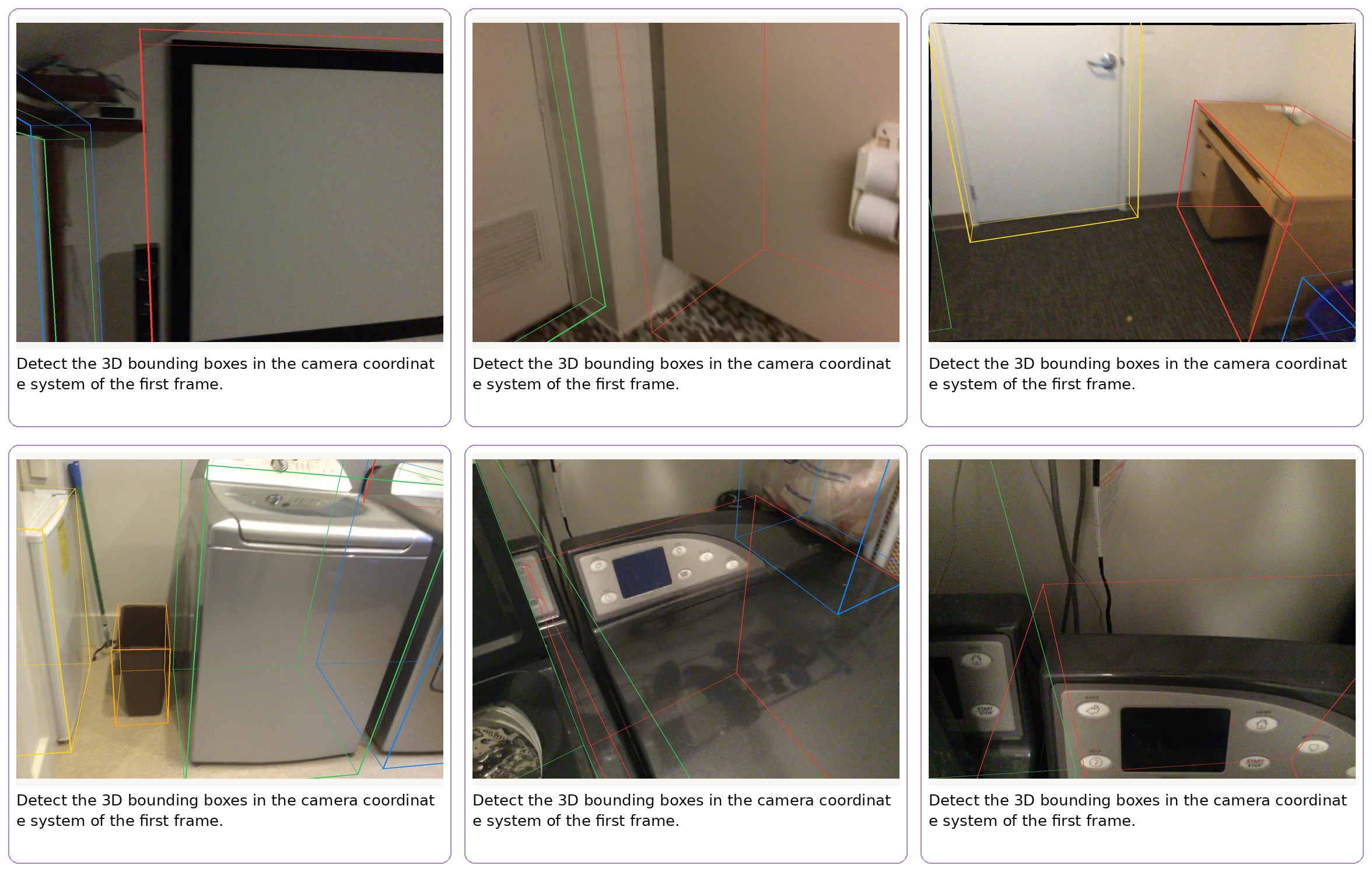}
\caption{\textbf{Indoor 3D boxes.} ScanNet multi-frame examples, projected onto the first frame using camera intrinsics.}
\label{fig:qual_bbox3d}
\end{figure}

\begin{figure}[H]
\centering
\includegraphics[width=0.82\textwidth,height=0.405\textheight,keepaspectratio]{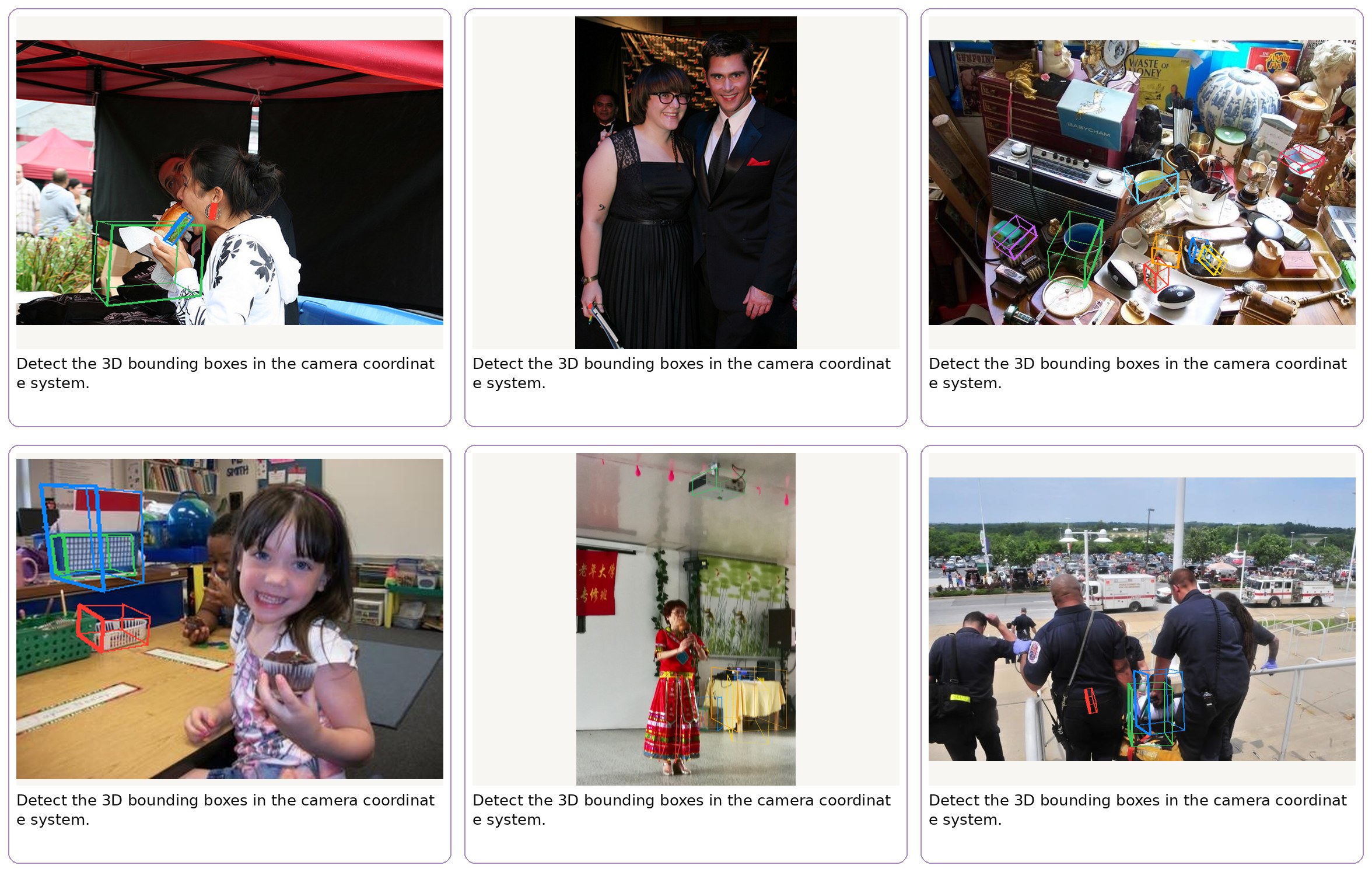}
\caption{\textbf{Open-vocabulary 3D boxes.} Indoor, outdoor, and driving examples from WildDet3D.}
\label{fig:qual_bbox3d_wild}
\end{figure}

\begin{figure}[H]
\centering
\includegraphics[width=0.82\textwidth,height=0.405\textheight,keepaspectratio]{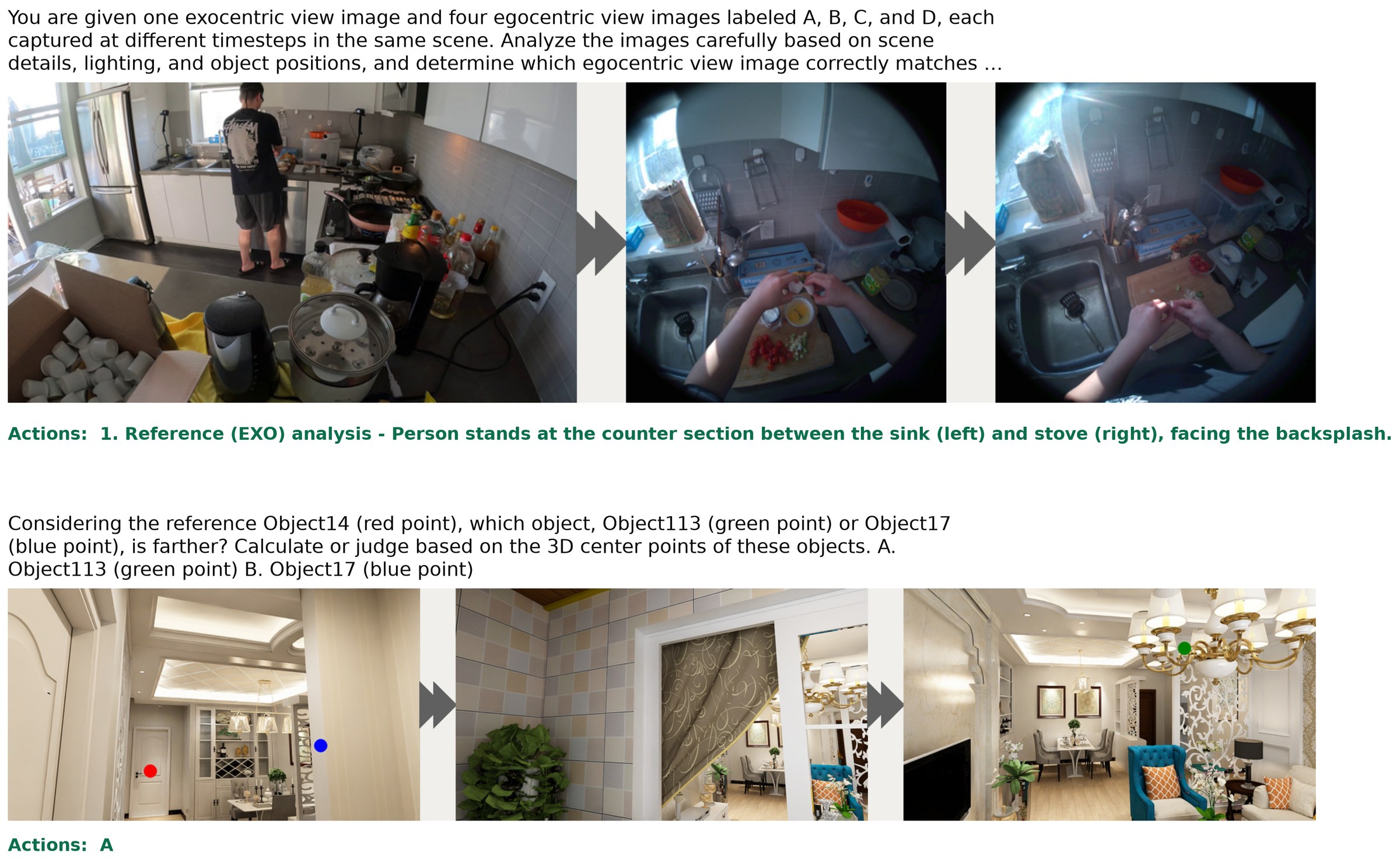}
\caption{\textbf{Multi-frame spatial QA.} SenseNova and SPAR examples; each strip shows three frames, with the question above and answer below.}
\label{fig:qual_multiframe}
\end{figure}

\begin{figure}[H]
\centering
\includegraphics[width=0.82\textwidth,height=0.405\textheight,keepaspectratio]{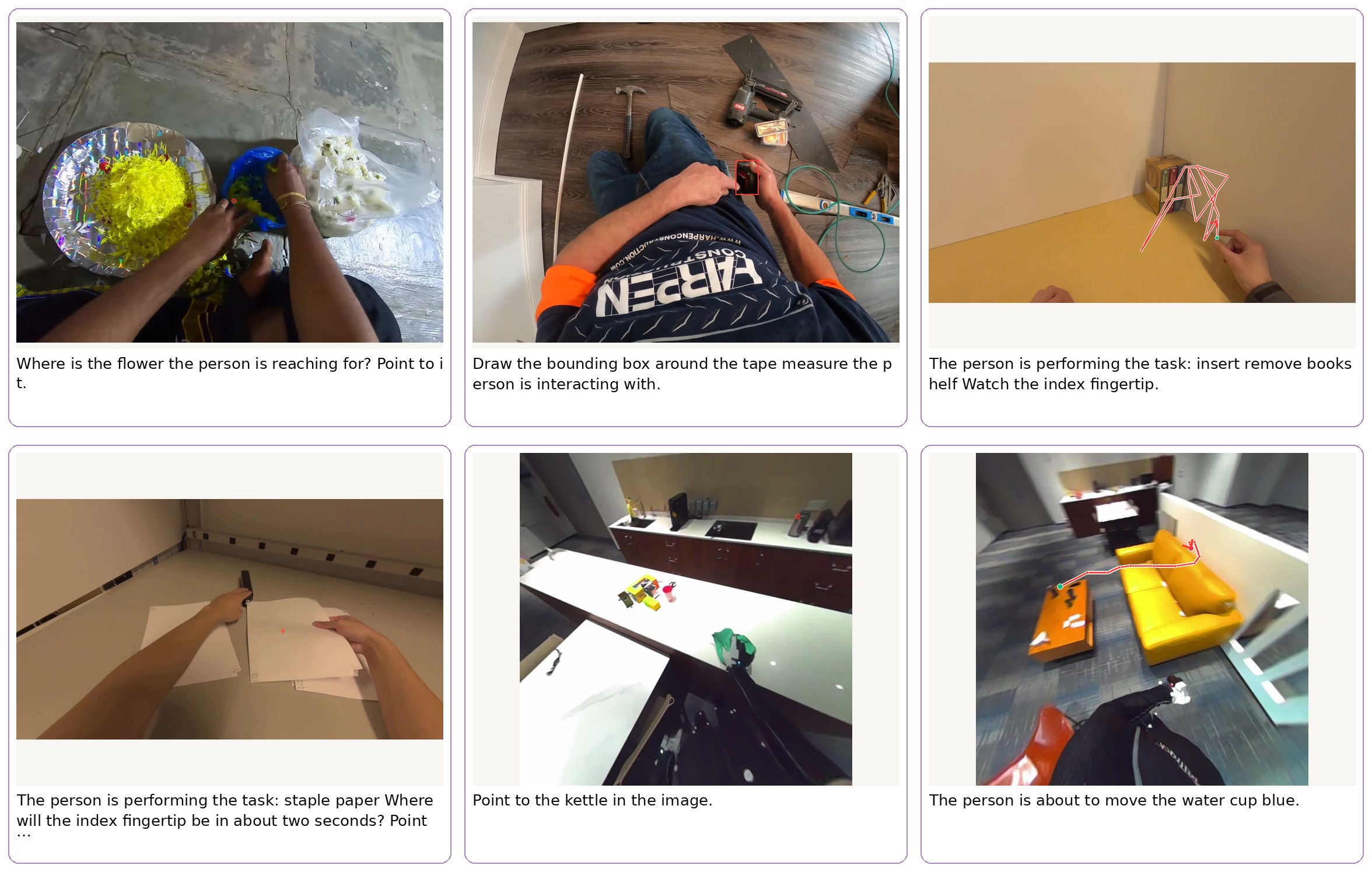}
\caption{\textbf{Egocentric interaction.} Next-interaction points and boxes and fingertip trajectories.}
\label{fig:qual_ego}
\label{fig:qual_qa_ego}
\end{figure}

\begin{figure}[H]
\centering
\includegraphics[width=0.82\textwidth,height=0.385\textheight,keepaspectratio]{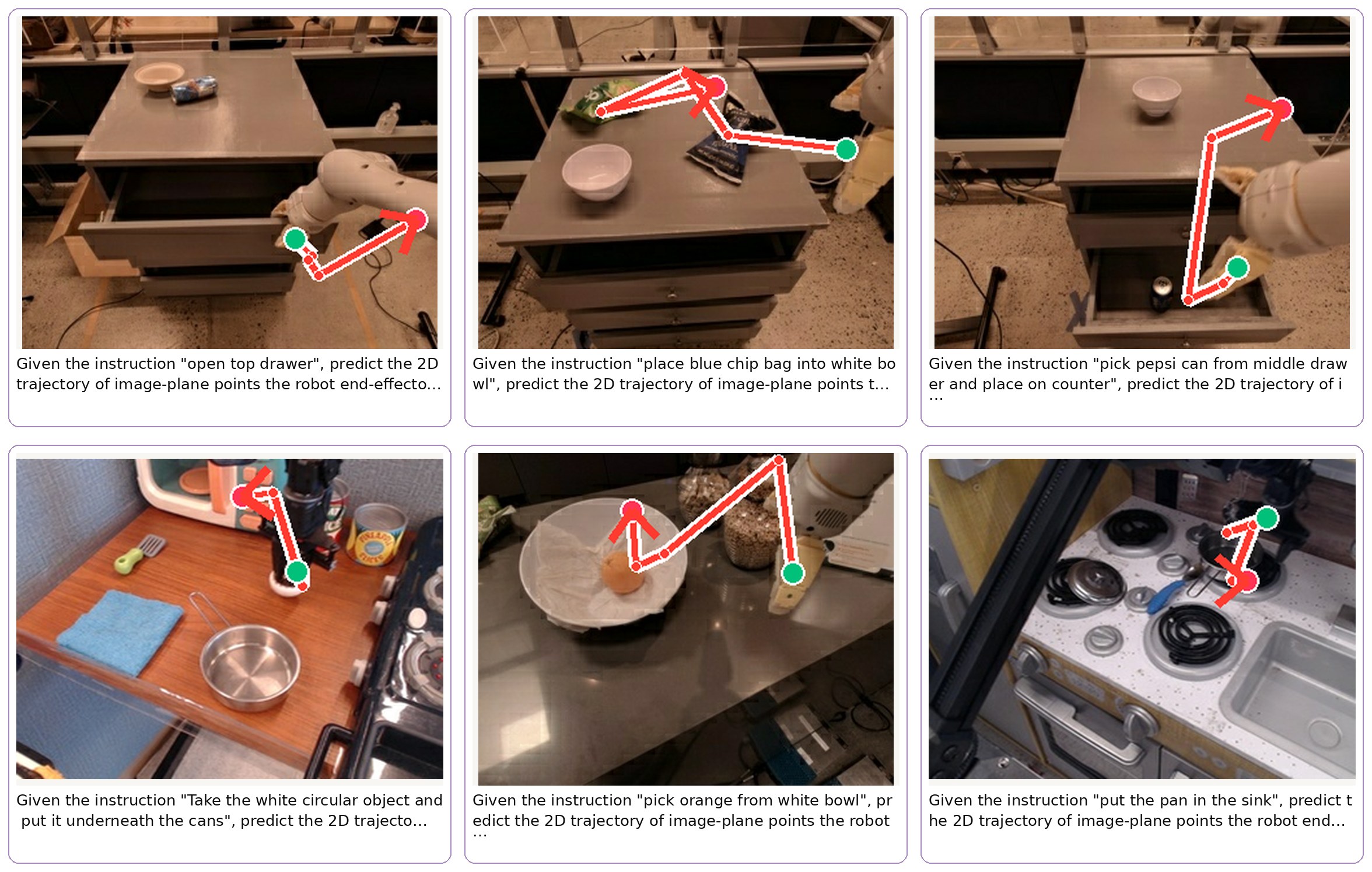}
\par\smallskip
\includegraphics[width=0.82\textwidth,height=0.385\textheight,keepaspectratio]{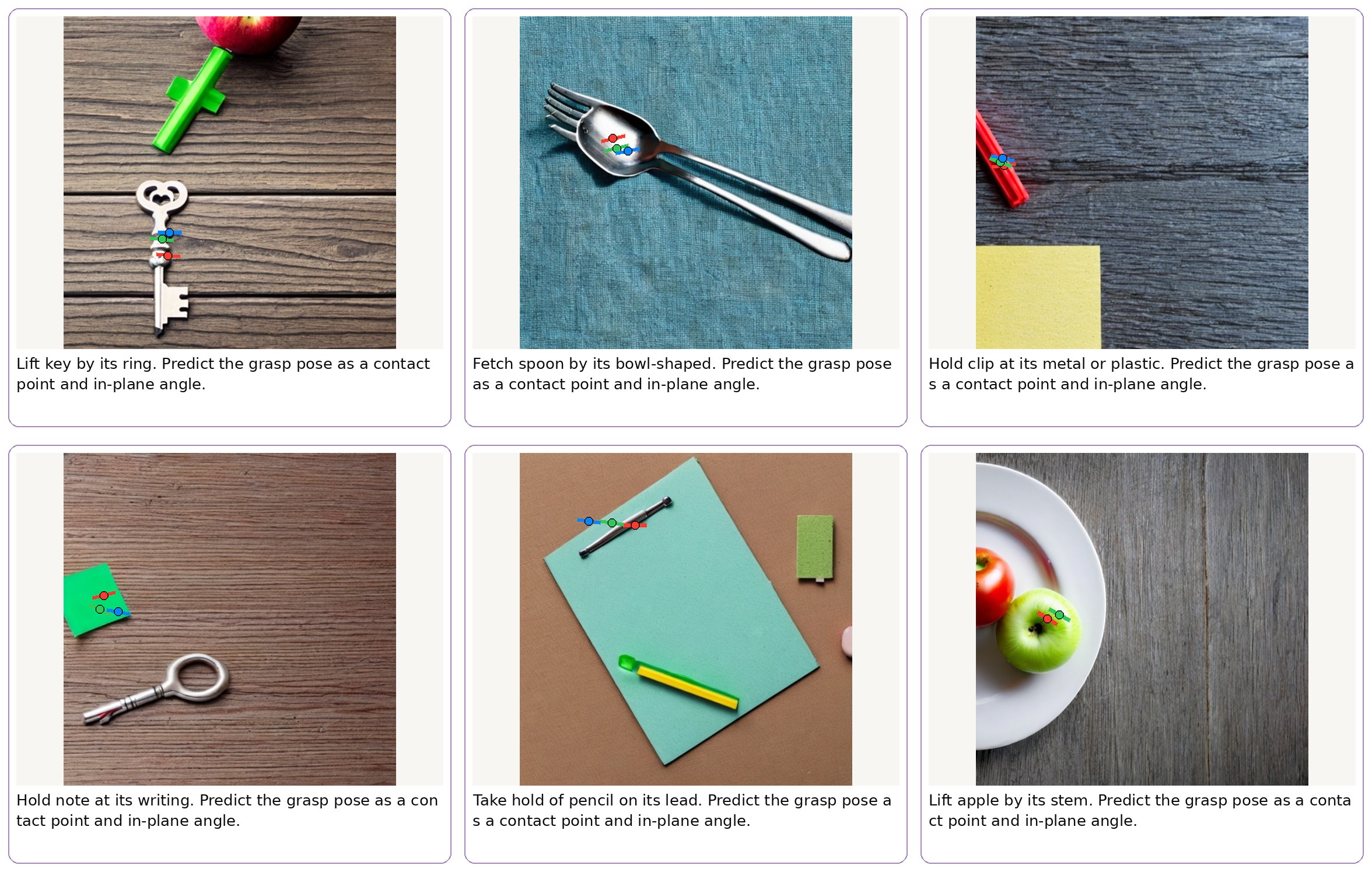}
\caption{\textbf{Trajectories and grasps.} Top: MolmoAct-Trace waypoints from green to red. Bottom: Grasp-Anything++ contact points and gripper orientations.}
\label{fig:qual_trajectory}\label{fig:qual_grasp}\label{fig:prim_traj_grasp}
\end{figure}

\begin{figure}[H]
\centering
\includegraphics[width=0.86\textwidth,height=0.72\textheight,keepaspectratio]{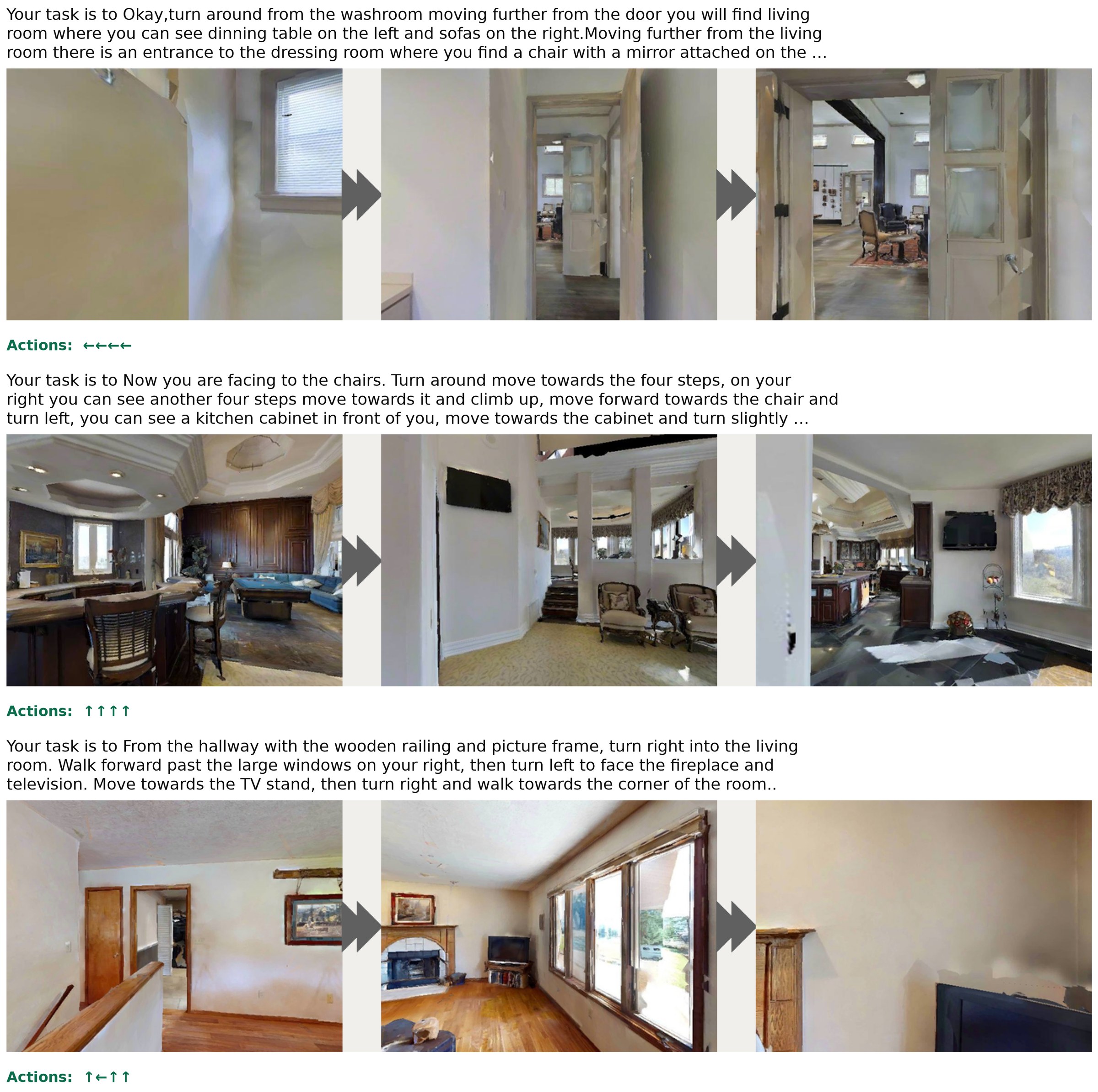}
\caption{\textbf{Navigation.} Three observations along a Habitat episode with the instruction and annotated action sequence.}
\label{fig:qual_navigation}
\end{figure}

\begin{figure}[H]
\centering
\includegraphics[width=0.98\textwidth,height=0.82\textheight,keepaspectratio]{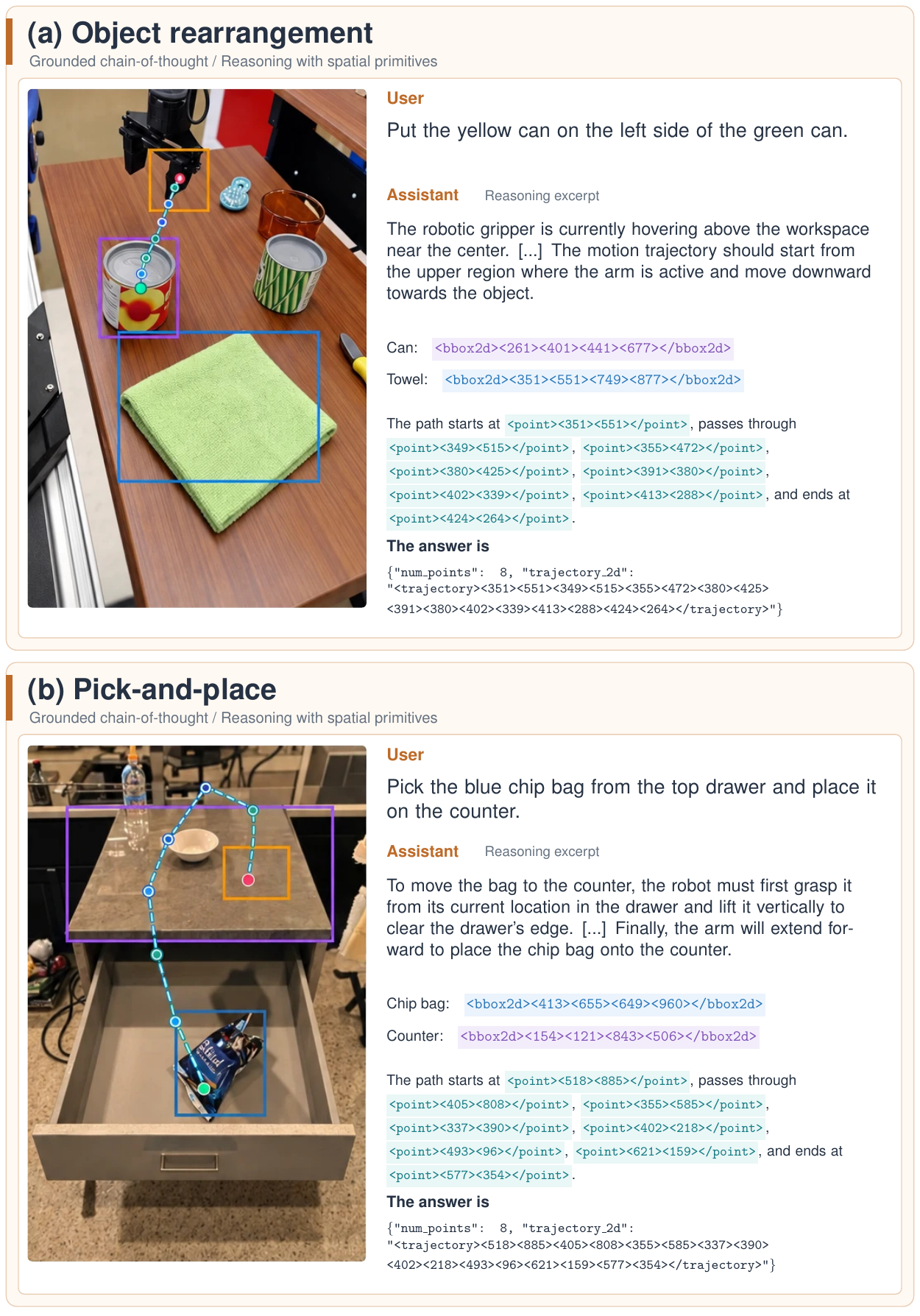}
\caption{\textbf{Coordinate-augmented CoT examples.} CoT drafts are generated and reviewed first; spatial primitives are subsequently inserted as grounding annotations (Appendix~\ref{app:data:cot}). The panels present compact excerpts from the final augmented examples, with grounding annotations and trajectory outputs shown separately for readability. Original observations, overlays, box coordinates, and all eight trajectory waypoints are preserved; ellipses mark omitted reasoning text.}
\label{fig:qual_cot_dialogue}
\label{fig:qual_nav_cot}
\end{figure}

Figures~\ref{fig:qual_point}--\ref{fig:qual_cot_dialogue} are training examples with ground-truth annotations, not model predictions or an evaluation of failure rates. They illustrate the output formats and data construction described in Appendices~\ref{app:repr} and~\ref{app:data}. Figure~\ref{fig:task_overview} separately summarizes task and output layouts using conceptual scene illustrations.

\paragraph{Figure references in the submitted main paper.} The egocentric examples cited there as Figure~15 are Figure~\ref{fig:qual_ego} in this supplement; the navigation examples cited there as Figure~17 are Figure~\ref{fig:qual_navigation} here.

\onecolumn
\raggedbottom

\begin{figure}[H]
\centering
\includegraphics[width=\textwidth]{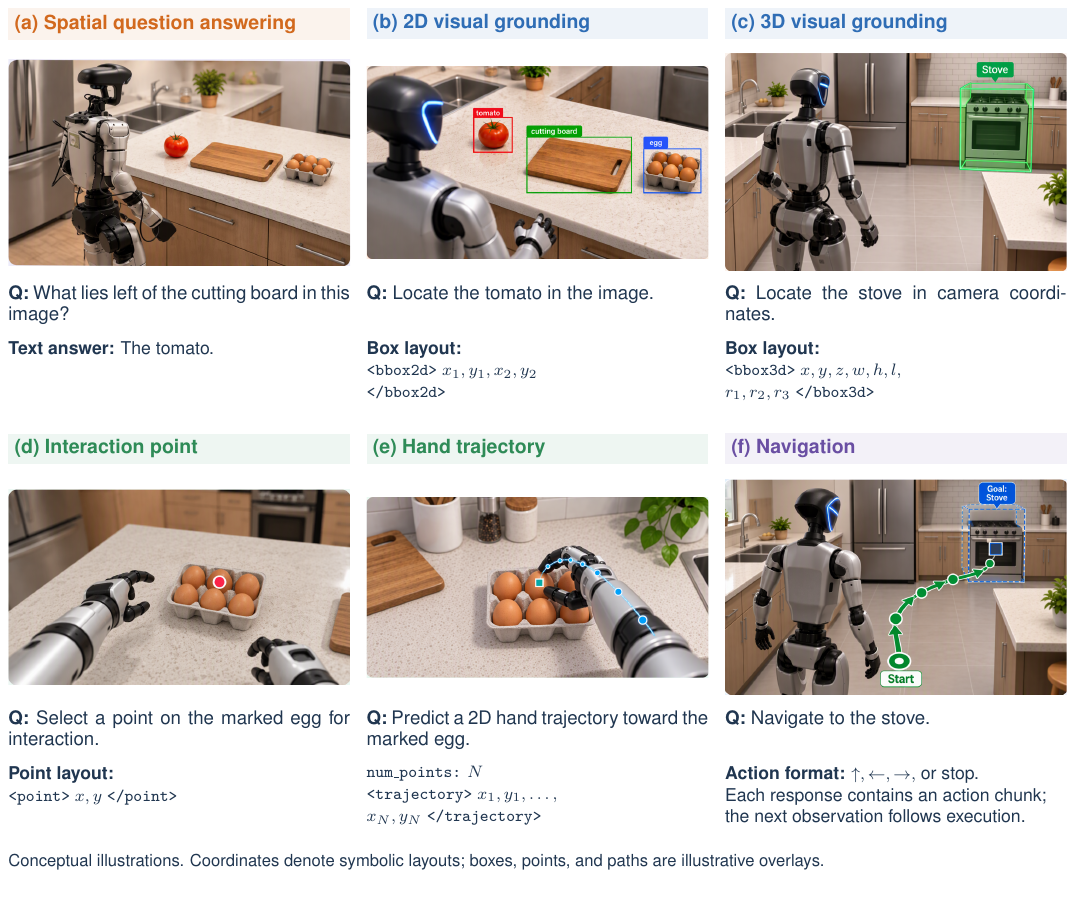}
\caption{\textbf{Illustrative tasks and output layouts.}
The panels connect spatial questions to text answers, object localization to 2D and 3D boxes, and egocentric interaction to points and hand trajectories. Navigation uses discrete action chunks and new observations after execution (Appendix~\ref{app:protocols:nav}); the drawn route illustrates the goal and is not a predicted 2D navigation primitive.
Coordinate symbols denote the layouts in Table~\ref{tab:blocks}, rather than measured values. The 3D layout comprises center, size, and orientation, and a hand trajectory contains $N$ ordered points and $2N$ coordinates. Scalar parameters are encoded using the coordinate vocabulary and mappings in Appendix~\ref{app:repr:norm}.
These are conceptual scene illustrations, not dataset annotations, model predictions, or demonstrations of physical robot execution.}
\label{fig:task_overview}
\end{figure}

\begin{figure}[H]
\centering
\includegraphics[width=\textwidth]{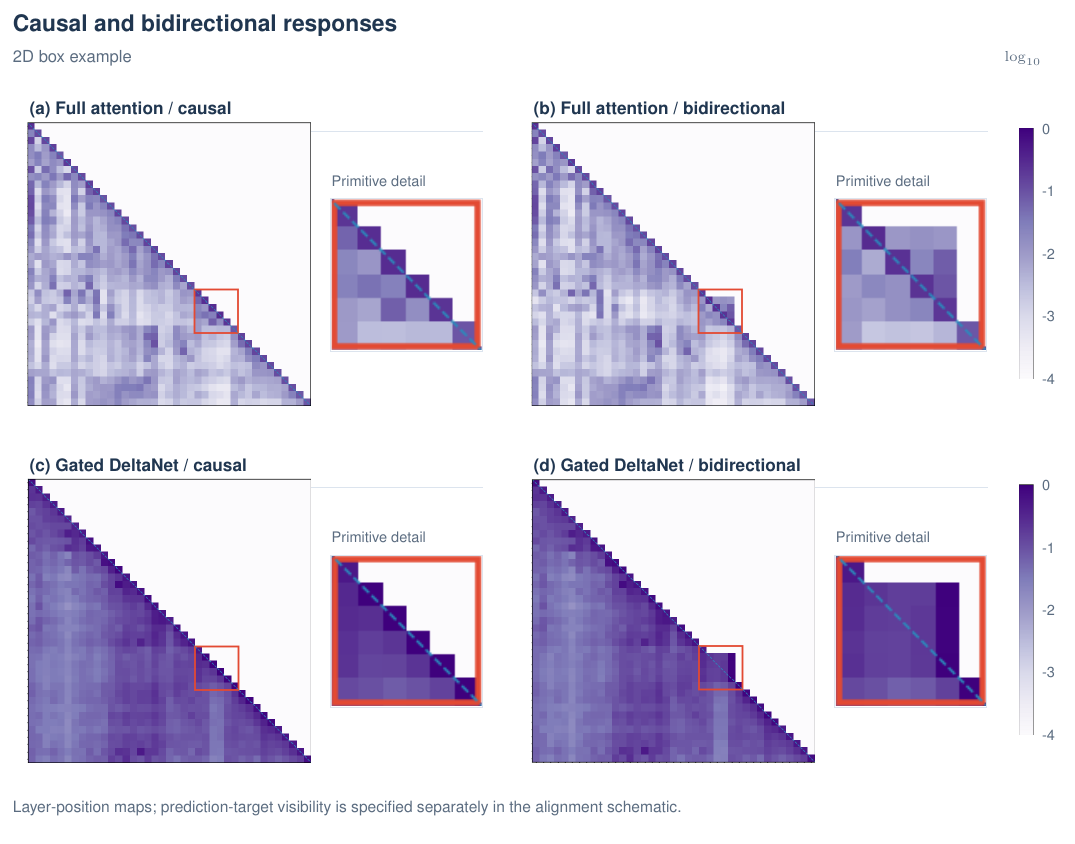}
\caption{\textbf{Qualitative layer-response maps for a 2D box.}
The local panels compare causal and bidirectional settings for full attention and Gated DeltaNet. Each panel pairs the full local map with an enlarged view of its highlighted region. Responses above the diagonal appear inside that region in the bidirectional panels. All rows and columns of the original local maps are retained; dense token strings are omitted for legibility. Axes refer to input and layer-output positions, not vocabulary logits for \texttt{<bbox2d>} or \texttt{</bbox2d>}. These maps illustrate internal interactions; Fig.~\ref{fig:pba_alignment} separately identifies prediction targets and the two closing-tag contexts. Without the raw output-to-target mapping, these maps do not verify the first-coordinate readout, shifted query bounds, or the complete decoding procedure. Colors retain the supplied $\log_{10}$ dependency scale; the lower color limit does not establish exact zero, and absolute magnitudes are not compared across layer types.}
\label{fig:dependency_comparison}
\end{figure}

\begin{figure}[H]
\centering
\includegraphics[width=\textwidth]{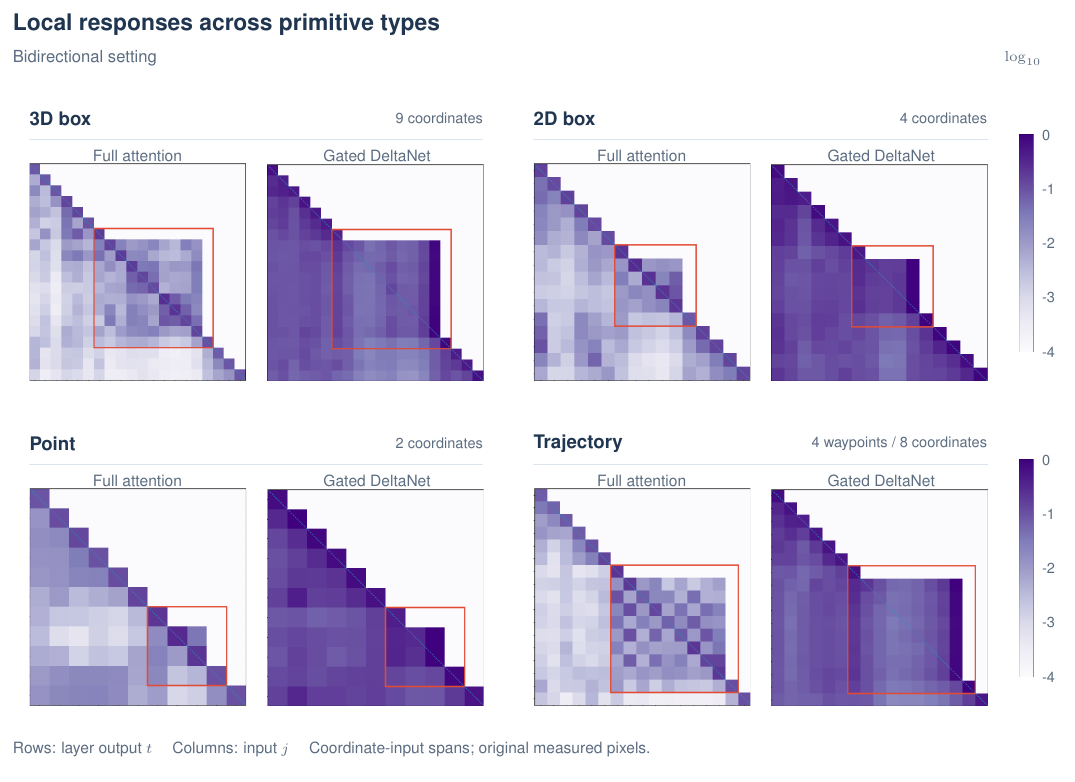}
\caption{\textbf{Local response patterns across primitive types.}
Four illustrative inputs show 3D-box, 2D-box, point, and trajectory regions under the bidirectional setting. Each panel pairs full attention (left) with Gated DeltaNet (right). The trajectory example has four 2D waypoints (eight coordinates); it does not depict the eight-waypoint evaluation prompt. The panels preserve the original local matrices and highlighted regions. As in Fig.~\ref{fig:dependency_comparison}, rows index layer outputs rather than prediction targets, and colors retain the supplied log scale. These examples describe coordinate-region interactions; they are not aggregate statistics, a causal ablation across all four types, or a measure of prediction accuracy.}
\label{fig:dependency_primitive_types}
\end{figure}

\FloatBarrier
\twocolumn
\flushbottom

\end{document}